\documentclass[preprint,12pt]{elsarticle}
\biboptions{sort&compress}

\usepackage[margin=1in]{geometry}
\usepackage{amsmath,amssymb,amsthm}
\usepackage{bm}
\usepackage{graphicx}
\usepackage{float}
\usepackage{algorithm}
\usepackage{algpseudocode}
\usepackage{booktabs}
\usepackage[colorlinks=true,allcolors=black]{hyperref}
\usepackage{xcolor}

\usepackage{placeins}
\journal{arXiv}

\begin{document}
\begin{frontmatter}

\title{
Operator Language Model: a world model of PDEs with the precision of numerical solvers
}

\author[inst1]{Juan Diego Toscano}
\author[inst1]{Qile Jiang}
\author[inst1]{George Em Karniadakis\corref{cor1}}
\cortext[cor1]{Corresponding author: george\_karniadakis@brown.edu}

\affiliation[inst1]{organization={Division of Applied Mathematics, Brown University},
    city={Providence},
    postcode={02912},
    state={RI},
    country={USA}}

\begin{abstract}
Partial differential equations (PDEs) express the laws of nature, which reach us in many forms: written descriptions, sparse measurements, and example solutions. Obtaining PDE solutions from these forms requires experts or large language models (LLMs) to write dedicated code for every problem, a costly and error-prone process. Here we introduce the operator language model (OLM), a world model of PDEs that obtains solutions across 30 families of equations directly from written descriptions, sparse measurements, or a few examples. Trained under a joint-embedding predictive architecture (JEPA), OLM learns an operator latent space that organizes itself by the characteristics of the equations without any labels. Since this space identifies the governing equation of each problem, OLM operates as a predictor-corrector: it returns a fast prediction, which a classical solver then corrects by imposing the identified equation, lowering the error from a few percent to as low as $10^{-11}$. This scheme can be read as a Bayesian update, in which the operator latent space is the prior over PDEs and the solver gives the posterior. As a result, OLM reaches solver precision at a small fraction of the time and cost of frontier LLM agents, identifies the equation even when it changes in time, recovers coupled fields that were never observed, and reconstructs experimental flows, from the wake of a cylinder to the motion of cerebrospinal fluid in the brain of a living mouse. These results suggest that AI for the physical world should embed its equations rather than only describe them, combining the reliability of numerical solvers with the accessibility of written descriptions and measurements.
\end{abstract}

\end{frontmatter}

\section*{Introduction}
Partial differential equations (PDEs) express the laws of nature, from atmospheric circulation to fluid motion in
a living brain~\cite{bauer2015quiet,boster2023artificial}. These laws are embedded in every form of our interaction
with the world. Written descriptions state which equation governs a system. Measurements sample that same system
only at scattered points, often with noise. In either form, prediction and inference rest on the solution of this
equation.

Once the equation is written, experts or, more recently, large language model (LLM) agents~\cite{li2025codepde,liu2025pde,toscano2026graft, jiang2026agenticsciml} can obtain accurate
solutions with numerical~\cite{karniadakis2005spectral}, neural~\cite{raissi2019physics,chen2018neural} or analytical methods~\cite{hopf1950partial,cole1951quasi}. When only
measurements are available, data assimilation~\cite{evensen1994sequential} and physics-informed inference~\cite{raissi2020hidden,toscano2025mr,wu2025fmenets} can reconstruct the system if its
governing equation is at least partially
known. Trained on data,
neural operators return fast predictions, however the results are only approximate and may violate the physical constraints~\cite{lu2021learning,li2020fourier}.
Moreover, each approach must be set up, tailored or trained for every new equation, a slow and error-prone process,
even more so when the inversion is ill-posed. The result is many separate methods, each limited
to one equation and input type. These limitations suggest the need for a single representation of PDEs that holds
their structure and applies to problems in any form.

Recently, foundation
models~\cite{mccabe2023multiple,hao2024dpot,herde2024poseidon,ye2024pdeformer,zhou2025unisolver,liu2024prose,sun2025foundation,mccabe2026walrus,si2026rd}
and in-context
learning~\cite{yang2023context,cao2026vicon,zhang2025probabilistic,chiu2026context,serrano2025zebra,koupai2025enma}
have taken a first step in this direction: pretrained on simulations of many PDEs, they can be adapted to unseen
equations. Yet their predictions are approximate, which can compromise reliability, and each model accepts only the kind
of input it was trained on. Moreover, although internal representations of some models organize by
equation~\cite{mialon2023self,zhou2024masked,qu2026representation,tan2026pde,morel2025disco} and, in particular
cases, can steer predictions~\cite{fear2025physics}, their practical use remains to be
established~\cite{modgil2026readable,gallagher2026goal}.

To address these limitations, we introduce the operator language model (OLM), a world
model~\cite{craik1943nature,ha2018world,lecun2022path} that holds 30 families of PDEs in a common latent space,
allowing it to obtain solutions directly from written descriptions, sparse measurements or a few examples. Trained
under a joint-embedding predictive architecture (JEPA)~\cite{assran2023self,assran2025vjepa}, this operator latent
space organizes itself by the characteristics of the equations without any labels. Since this organization
identifies the equation of each problem, OLM integrates numerical solvers and reaches their precision.

From a written description, LLM agents can now solve PDEs~\cite{li2025codepde,liu2025pde,toscano2026graft}. While
successful, this process is a long loop in text, from interpreting the problem to writing, debugging and refining
code, with a risk of hallucination~\cite{ji2023survey} or drift~\cite{ross2011reduction}. To bypass this loop, OLM
maps the internal representation that an LLM builds of the description directly into its operator latent space.
Since this space is organized by equation, the map identifies the PDE stated in the description. This hybrid
system thus returns the solution within seconds, whereas frontier LLMs deployed as agents take minutes to match
it, at a far higher cost.

In most applications, however, the governing equation is unknown, and the system is observed only through sparse,
noisy measurements. OLM maps these measurements into the same operator latent space. Since several PDEs can explain
such sparse data, this map returns candidate equations with their solutions, whose spread estimates the
uncertainty. Through this map, OLM identifies the equation even when it changes in time and recovers coupled fields
that were never observed. On experiments, it reconstructs the wake of a
cylinder~\cite{sharifi2022benefits} and the motion of cerebrospinal fluid in the brain of a living
mouse~\cite{boster2023artificial} within minutes.

In each of these cases, OLM first returns a fast prediction, which its numerical solver then corrects by imposing
the identified equation. This predictor-corrector scheme can be read as a Bayesian
update~\cite{diaconis1988bayesian,hennig2015probabilistic}, in which the operator latent space is the prior over
PDEs~\cite{meng2022learning}, the input locates the system within it, and the solver gives the posterior. In
practice, hybrid solvers have shown that this combination is effective, using learned predictions for initial
guesses~\cite{eshaghi2026nows,zhou2025neural}, within the iterations~\cite{zhang2024blending,li2025neural} or as
corrections of coarse simulations~\cite{um2020solver,kochkov2021machine}. Whereas these methods start from a known
equation, the operator latent space identifies it, so the two stages connect seamlessly whatever the form of the
problem. The final result thus satisfies the governing equations to the precision of the solver, which gives OLM
its reliability.

These capabilities share one origin: a world model that encodes the PDEs themselves, where language, measurements
and numerical solvers meet.

\begin{figure}[H]
  \centering
  \includegraphics[width=\textwidth]{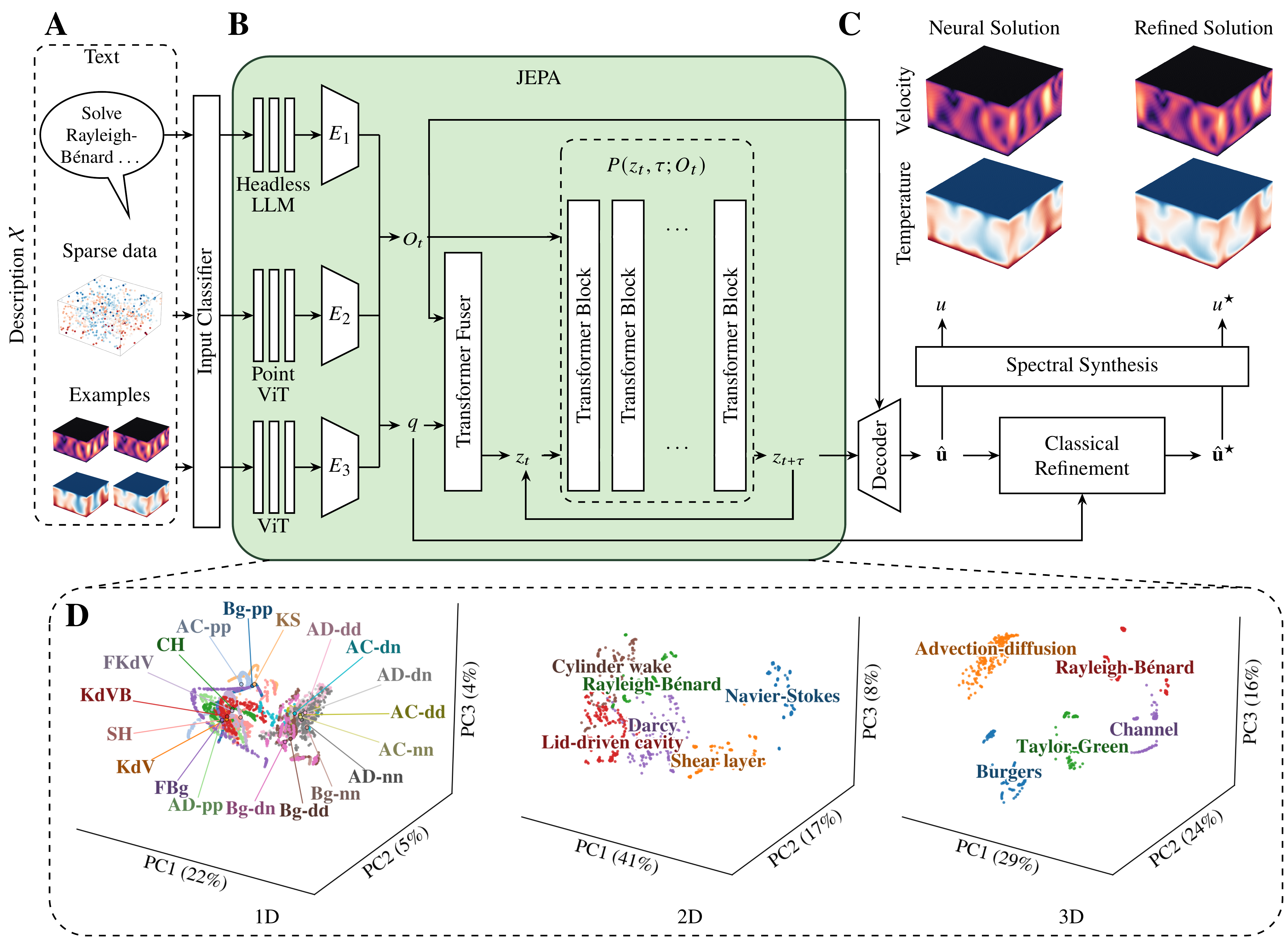}
  \caption{\textbf{OLM framework.} OLM predicts the solutions of partial differential equations (PDEs) from a description of the problem (\textbf{A}), given either as a written statement, sparse measurements or example solutions. An input classifier routes it to the expert of its dimension. (\textbf{B}) Whatever its form, the description is encoded into the same operator latent $O_t$, together with the query $q$. The fuser combines them into the latent state $z_t$, which therefore carries both the operator and the query, and the predictor $P$ advances it in time. The whole process works in spectral space, so the decoder returns the coefficients $\hat{\mathbf{u}}$ of the solution. Spectral synthesis then maps them to the solution $u$ in physical space. (\textbf{C}) The classical refinement imposes the identified equation through a numerical solver, giving the refined coefficients $\hat{\mathbf{u}}^{\star}$. (\textbf{D}) Principal components (PCs) of $O_t$ in each dimension, where each point represents a different problem. Without labels, the operator latent classifies the problems by equation, family and characteristics.}
  \label{fig:framework}
\end{figure}

\section*{Results}
\subsection*{A self-organized operator space}

Partial differential equations (PDEs) describe how physical systems change in space and time, from the convection of
heat in the atmosphere to the flow of fluid around the brain. In particular, a time-dependent PDE defines a solution
operator $\mathcal{G}^{c}$, which advances the state $u(t)$ of the system to a later state $u(t+\tau)$. In practice,
the same problem is expressed in different forms, such as a written statement through which researchers communicate
it, sparse observations recorded by sensors, or example solutions obtained from simulations and experiments. Although
these forms differ, they all describe the same object, the operator $\mathcal{G}^{c}$. Therefore, a world model of
PDEs should represent this operator from every form in which the problem is given.

\begin{figure}[H]
  \centering
  \includegraphics[width=\textwidth]{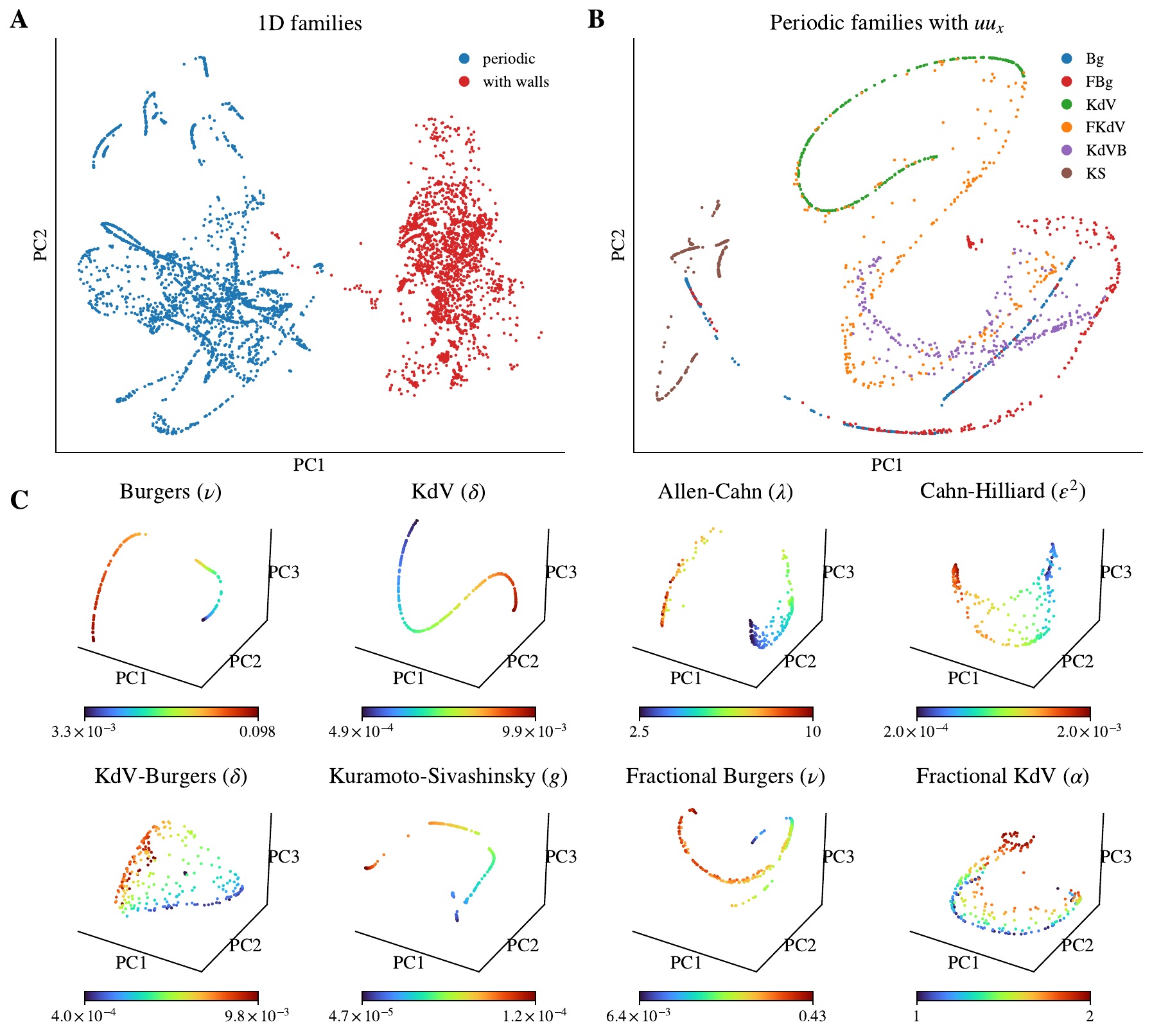}
  \caption{\textbf{The latent space organizes the problems by boundaries, equations and coefficients.} Principal
  components of the latent space of the 1D expert, one point per training operator. (\textbf{A}) The 19 families,
  first two components. The periodic families (blue) separate from those with walls (red). (\textbf{B}) The six
  periodic families with the nonlinearity $uu_x$, first two components. Each fractional family meets its integer-order
  counterpart where the two equations coincide, and KdV-Burgers lies between Burgers and KdV. (\textbf{C}) First three
  components within each family, coloured by a coefficient of the equation. The operators are arranged in sequential
  order of the coefficient. This organization arises naturally, since the representation model is trained in context,
  without any label of the family or the coefficients.}
  \label{fig:latent1d}
\end{figure}

To this end, we introduce the operator language model (OLM), a single model that predicts the solutions of 30
families of PDEs, from 1D to 3D, from written statements, sparse observations or example solutions
(Fig.~\ref{fig:framework}A). In each dimension, OLM encodes all these descriptions into a common operator latent
$O_t$ (the governing equation can change in time), which, like the action of a world model~\cite{ha2018world,assran2025vjepa}, determines how a latent state $z_t$
evolves (Fig.~\ref{fig:framework}B). Specifically, the fuser combines the current state $u(t)$ with $O_t$ into $z_t$,
and the predictor $P$ advances it to $z_{t+\tau}$ in the latent space. A decoder, trained without feedback to the latent space, then returns the
solution,
\begin{equation}
  \mathcal{G}^{\theta}\big(u(t), \tau; \mathcal{X}\big) \approx \mathcal{G}^{c}\big(u(t), \tau\big),
  \label{eq:results-map}
\end{equation}
where $\mathcal{X}$ denotes the description and $\theta$ the trainable parameters of $\mathcal{G}^{\theta}$
(Methods). Notice that the description is the only access of the model to the operator.

We train OLM in context with a JEPA~\cite{lecun2022path,assran2023self}, from example solutions alone. No label of the family or
the coefficients enters this training, so nothing requires $O_t$ to follow the equations. Nevertheless, $O_t$
self-organizes according to the characteristics of the problem (Fig.~\ref{fig:framework}D). In particular, the first
principal component separates the periodic families from those with walls (Figs.~\ref{fig:latent1d}A
and~\ref{fig:latent23d}A,D). Moreover, each family gathers in its own region of the latent space
(Figs.~\ref{fig:latent1d}B and~\ref{fig:latent23d}B,E). In 1D, the latent space shows even more structure, since
equations that share terms lie close to each other. For instance, the fractional families meet their integer-order
counterparts where the two equations coincide, and KdV-Burgers lies between Burgers and KdV
(Fig.~\ref{fig:latent1d}B, \ref{app:problems}).

Within each family, $O_t$ also orders the operators by the coefficients of their equation
(Fig.~\ref{fig:latent1d}C). In 1D, the operators lie on a curve along a coefficient, such as the viscosity $\nu$ of
the Burgers equation or the dispersion $\delta$ of the KdV equation. In 2D and 3D, where the families also vary
discrete settings such as the forcing, $O_t$ forms one cluster per setting, and the coefficient remains ordered within
each cluster (Fig.~\ref{fig:latent23d}C,F). This organization aligns with recent observations on
JEPAs~\cite{balestriero2022contrastive,balestriero2026proving,balestriero2025lejepa}.

\subsection*{In-context prediction across equation families}

To evaluate OLM, we test it on over 1,000 new trajectories. For each family, we analyze 40 new problems, 20 in
distribution (ID) and 20 out of distribution (OD). In each problem, OLM receives five example solutions of an unseen
operator and predicts the solution from a new initial condition. ID operators draw their coefficients, such as the
viscosity or the shape of a body, from the training ranges, whereas OD operators have a coefficient outside these
ranges. OLM predicts these solutions with median errors of 1.9\% for ID operators and 3.4\% for OD operators
(Fig.~\ref{fig:summary-in-context}). These errors are of the same order as those of published models trained or
fine-tuned on a single equation, while OLM predicts all the equations of its dimension with one set of weights
(\ref{app:results-in-context}).

In the operator learning paradigm, models learn the physics only implicitly through the data, so their solutions can
be unphysical~\cite{li2020fourier,lu2021learning}. To address this problem, we exploit the self-organization of the
operator latent $O_t$ described in the previous section (Fig.~\ref{fig:latent1d}). Since $O_t$ is organized by equations
and coefficients, it also identifies the operator of each problem. Consequently, OLM integrates a classical
refinement, which imposes the identified equation through a classical solver, so that the prediction reaches
numerical precision (Fig.~\ref{fig:framework}C, Methods). With this refinement (rOLM), the median errors fall from a few
percent to about $10^{-8}$, below every published value in our comparisons (Fig.~\ref{fig:summary-in-context}; representative
examples in Fig.~\ref{fig:fields-in-context}). In
this way, the accuracy of the solution can be chosen, from a few percent in less than a second with OLM to the
precision of the solver in seconds to minutes with rOLM (Fig.~\ref{fig:resolution}A).

\subsection*{Solving equations from text}

\begin{figure}[H]
  \centering
  \includegraphics[width=\textwidth]{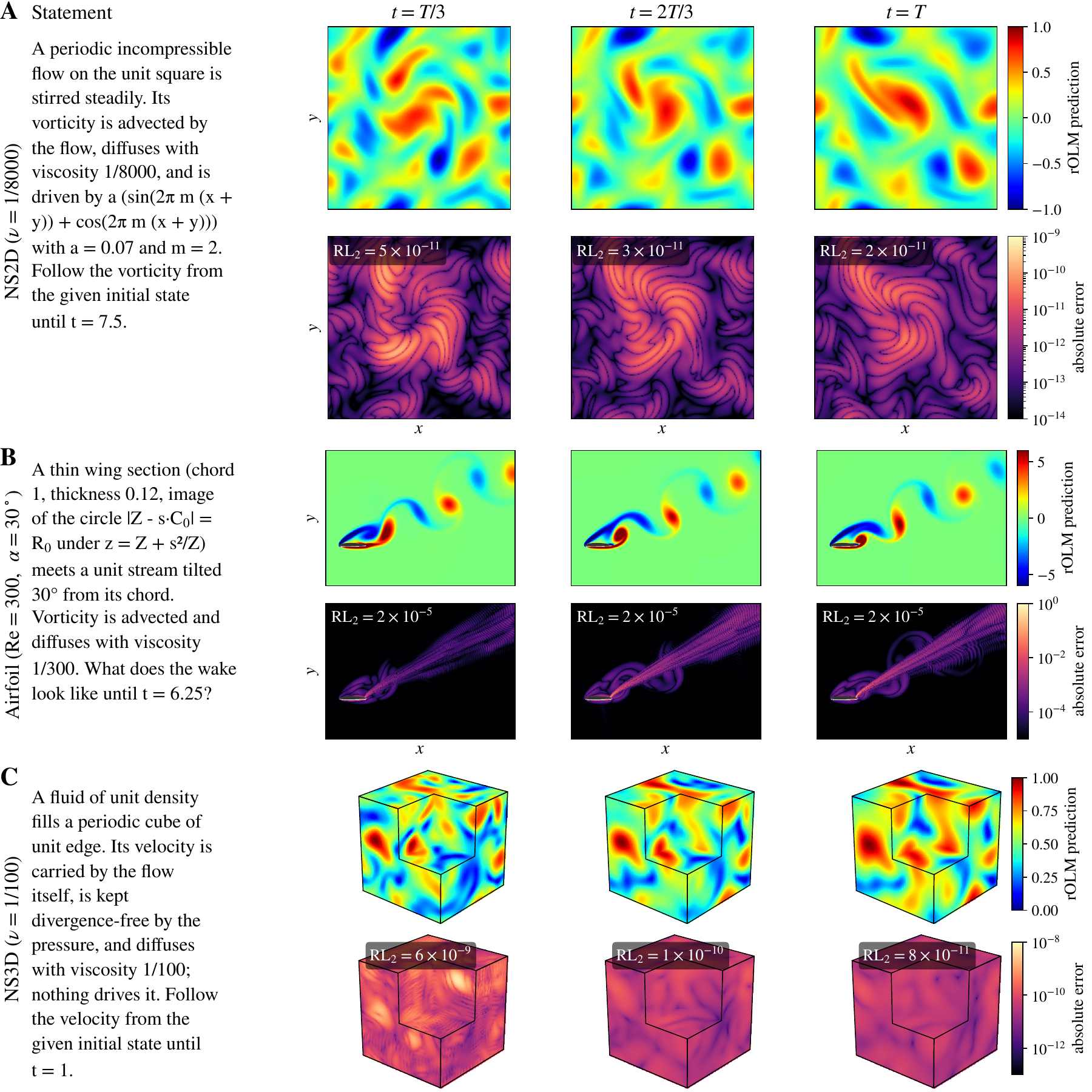}
  \caption{\textbf{From a written statement, OLM reaches the precision of a classical solver.} OLM obtains predictions from written statements in 1D, 2D and 3D, and three representative examples are shown here. The statements express the problems in varied natural language, from plain descriptions to formulas. Every panel shows the statement as given to the model (left) and the solution of OLM with the classical refinement (rOLM) at three times. Below each solution is its absolute error against the reference. (\textbf{A}) Forced 2D Navier-Stokes (NS2D) flow. (\textbf{B}) Flow past an airfoil. (\textbf{C}) 3D Navier-Stokes (NS3D) flow in a periodic cube. The error reaches values as low as $10^{-11}$. $\mathrm{RL}_2$ denotes the relative $L^2$ error of each frame.}
  \label{fig:fields-text}
\end{figure}

LLMs have become increasingly capable in scientific tasks and can now solve PDEs from a written description
\cite{li2025codepde,liu2025pde,toscano2026graft}. While successful, this process takes place entirely in text, which makes it
expensive, time-consuming and prone to hallucination \cite{ji2023survey} and drift \cite{ross2011reduction}. To address this gap, OLM includes a language encoder, which makes it a hybrid language-to-operator model in
which an LLM thinks directly in operator space. Since $O_t$ is organized by families and coefficients
(Fig.~\ref{fig:latent1d}), this encoder performs latent communication between a pretrained transformer,
Qwen3.5-0.8B, and the JEPA transformer of OLM (Fig.~\ref{fig:arch}A, Methods and \ref{app:text-training}). As a result, OLM is a model of 0.8 billion parameters that solves PDEs of 30
families, from 1D to 3D, in real time (Table~\ref{tab:olm-size}). Moreover, since $O_t$ identifies the family, the
classical refinement of OLM brings its prediction to the accuracy of the solver (rOLM, \ref{app:text-to-pde}).

\begin{figure}[H]
  \centering
  \includegraphics[width=\textwidth]{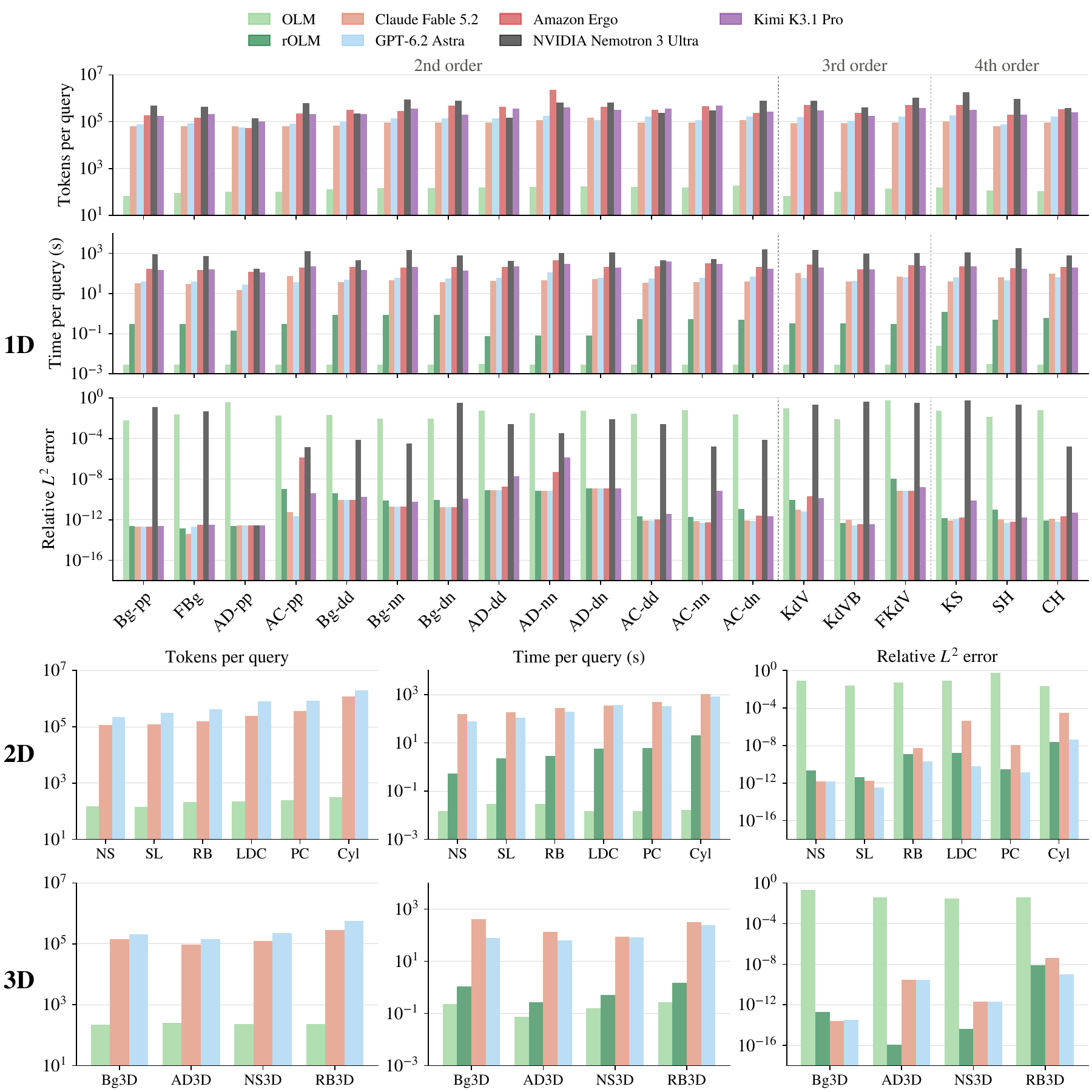}
  \caption{\textbf{OLM reaches the precision of LLM agents with a small fraction of their tokens and time.} OLM, its refined version (rOLM) and LLM agents solve the same 150 written statements, 95 in 1D (top), 30 in 2D and 25 in 3D (bottom). Bars give the median tokens, time and relative $L^2$ error per query over the statements of each family. The time of rOLM includes that of OLM. OLM reads only the statement, a few hundred tokens, against about $10^5$ for the agents, which write, debug and refine their own solvers. OLM and rOLM take at most tens of seconds, whereas the agents take minutes. The refinement brings the error of OLM from a few percent to the precision of the agents, as low as $10^{-16}$.}
  \label{fig:tokens-text}
\end{figure}

To evaluate the performance of OLM, we compare it with five frontier LLMs (GPT-6.2 Astra \cite{openai2026gpt62},
Claude Fable 5.2 \cite{anthropic2026fable52}, Amazon Ergo \cite{amazon2026ergo}, NVIDIA Nemotron 3 Ultra \cite{nvidia2026nemotron3ultra} and Kimi K3.1 Pro \cite{moonshot2026kimik31pro}), deployed as agents with access to computational resources (\ref{app:agents}). Each agent must then solve the same problems as OLM, which are written descriptions with
varied wording and notation, five per family (\ref{app:problems}). The agents are evaluated on 150 problems (95 in 1D,
and 30 in 2D and 25 in 3D for Astra 6.2 and Fable 5.2) by comparing the number of tokens, the time to
obtain the solution and the achieved error. Since OLM does not generate text, it consumes a few hundred tokens per
problem, against about $10^5$ for the agents, which interpret the problem and write, debug and refine their own solver
token by token (Fig.~\ref{fig:tokens-text}). Moreover, communicating through text can
lead to suboptimal solutions and hallucinations. For instance, of the 95 problems in 1D, Nemotron 3 fails on
16, Kimi K3.1 on 9 and Ergo on 1, with errors above 50\% or no solution.

In contrast, since OLM solves the problem through latent communication instead of text, it predicts the solution in
real time ($O(10^{-2})$ to $O(10^{-1})$ s), with median errors between 3\% and 6\% from 1D to 3D. These errors are in the range of
those of Nemotron 3. However, the classical refinement brings this prediction to the precision of the solver,
about $10^{-11}$, in seconds ($O(1)$ s, rOLM). The other agents also reach this precision, but this takes them minutes
per problem ($O(10^2)$ s), since it involves a long cycle of writing, debugging and refining the solver
(Fig.~\ref{fig:tokens-text}).

To further evaluate the performance of OLM, we test it on 1,200 new problems (\ref{app:text-testing}). The first 600 are ID problems with new initial conditions, written with the
training wordings, and the other 600 are OD problems, written with held-out wordings (\ref{app:problems}). In all these problems, only three statements are misread. The median error of OLM grows from
1.3\% in 1D to 4.1\% in 3D for ID problems, and from 7.1\% to 12\% for OD problems (Fig.~\ref{fig:summary-text}).
However, the classical refinement lowers these errors to a level set by the resolution of the solver, so that a finer
resolution gives a lower error at a higher computational cost (Fig.~\ref{fig:resolution}B). At the resolutions used
here, rOLM reaches median errors between $10^{-11}$ and $10^{-6}$ in at most a few seconds ($O(1)$ s,
Figs.~\ref{fig:fields-text} and~\ref{fig:summary-text}).

\subsection*{Inferring and tracking governing equations from sparse data}

\begin{figure}[H]
  \centering
  \includegraphics[width=\textwidth]{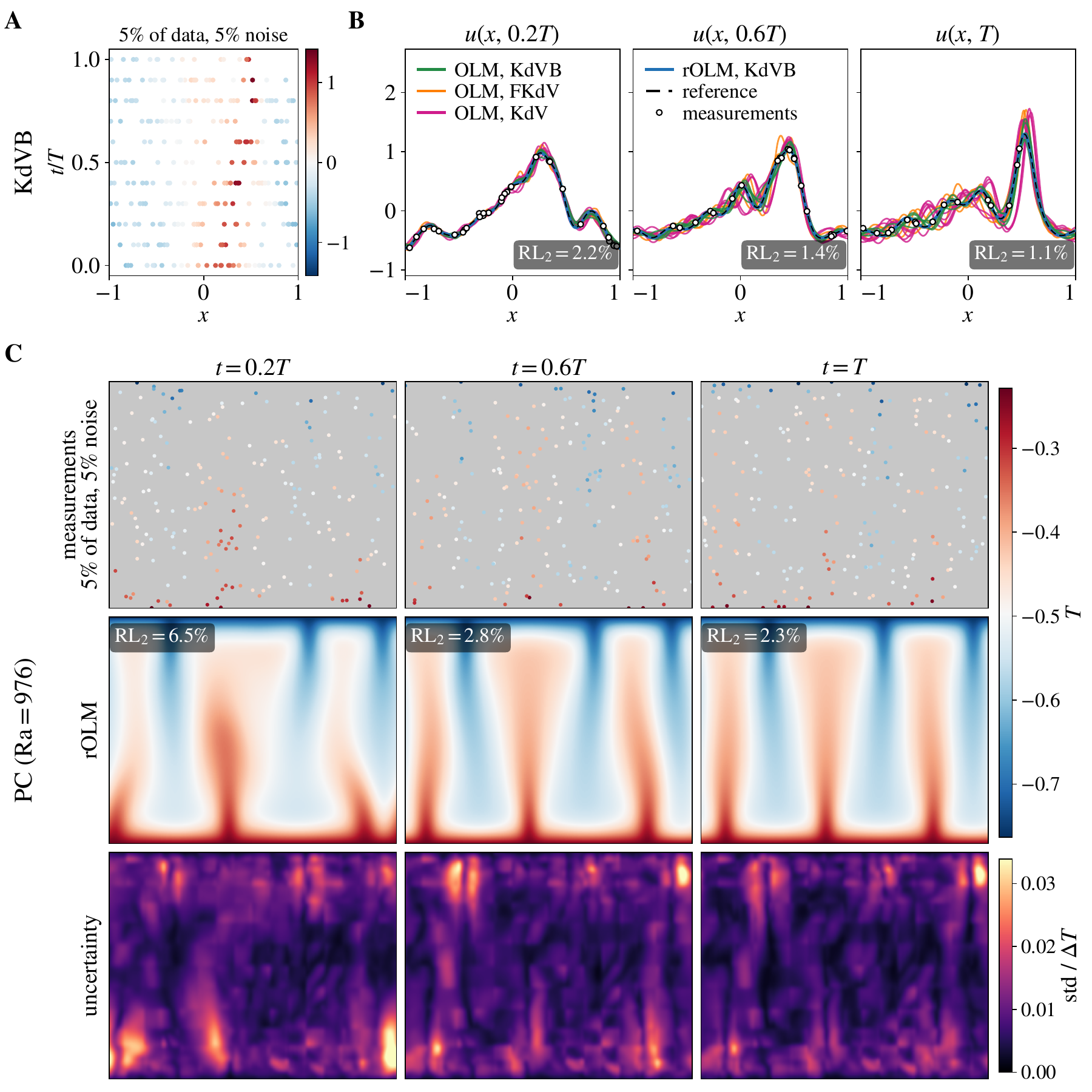}
  \caption{\textbf{Identification and uncertainty from sparse, noisy measurements.} (\textbf{A}) Out-of-distribution 1D KdV-Burgers (KdVB) problem, measured at 5\% of the points with 5\% noise. (\textbf{B}) Solution at three times. Each draw of the stochastic encoder of OLM returns one candidate equation and its solution, coloured by the family it is read as. The draws are read as KdVB, KdV and fractional KdV (FKdV), which differ only in weak dispersive or dissipative terms, and all pass close to the measurements. The solution of OLM with the classical refinement (rOLM) follows the reference. (\textbf{C}) Out-of-distribution 2D porous convection (PC), with the temperature $T$ measured at 5\% of the points with 5\% noise. Rows show the measurements, the temperature recovered by rOLM, and the uncertainty, given by the standard deviation over the draws relative to the wall temperature difference $\Delta T$. The uncertainty locates the error, since the 10\% of the points with the largest standard deviation hold 36\% of the squared error. $\mathrm{RL}_2$ denotes the relative $L^2$ error of each frame.}
  \label{fig:fields-data}
\end{figure}

In most applications, the governing equation is unknown, and the system is observed only through sparse, noisy
measurements. Since $O_t$ is organized by families and coefficients (Fig.~\ref{fig:latent1d}), a map from these
measurements into the operator space allows OLM to make predictions directly from data. However, when the
measurements are sparse and noisy, several PDEs can reproduce them within the noise.

To capture this ambiguity, we
train a stochastic encoder, a point vision transformer (ViT) that receives the measurements together with a random
noise vector, so that each draw returns one candidate equation together with its solution
(Fig.~\ref{fig:arch}B and Methods). As a result, OLM identifies the families that can explain the same
measurements (Fig.~\ref{fig:fields-data}).

Figure~\ref{fig:fields-data}A,B shows this behavior for an out-of-distribution KdV-Burgers query. Notice that
KdV-Burgers, KdV and fractional KdV share the nonlinear advection $u u_x$ and differ only in weaker dispersive or
dissipative terms, which sparse, noisy measurements hardly separate (\ref{app:problems}). Accordingly, the
identification network reads the draws as KdV, fractional KdV and KdV-Burgers equations, and all of their
trajectories pass close to the measurements. The spread of the draws therefore provides an estimate of the
uncertainty itself, as shown for a 2D porous convection query in Fig.~\ref{fig:fields-data}C. Moreover, in this
query the uncertainty also locates the error, since the 10\% of the points with the largest standard deviation over the draws
hold 36\% of the squared error.

Over all problems, with 5\% of the points and 5\% noise, the median relative $L^2$ error of OLM is 3 to 4\% in
distribution and 4 to 5\% out of distribution (Fig.~\ref{fig:inverse}), and Fig.~\ref{fig:sweep} shows its
dependence on the noise and the amount of data. The classical refinement then fits the candidates with a space-time
spectral method, which imposes the identified equation and the measurements in one loss (Methods), and lowers the
median error to 1.2 to 1.7\% (\ref{app:inverse-solvers}). For equations that are linear in the solution, such as
advection-diffusion, this fit even satisfies the discretized equation exactly (\ref{app:exact-fit}). Both steps are
fast, since OLM returns its estimate in less than a minute and the refinement takes a median of less than two
minutes per query, and never more than 15 minutes, whereas PINN-based inversions such as AIV require several
hours~\cite{cai2021artificial,toscano2024inferring_AIV,toscano2025mr}.

The same identification allows OLM to follow a system whose governing equation changes in time, as in regime
shifts and critical transitions~\cite{scheffer2009early}. Such systems are usually tracked from sparse measurements with Kalman filters,
such as the ensemble Kalman filter (EnKF)~\cite{evensen1994sequential}, in which a solver of the equation forecasts
the state and the measurements of each new frame correct the forecast. However, the filter must know the equation.
A filter with a fixed equation therefore fails after a switch, and multiple-model filters require the candidate
equations and their switching probabilities in advance~\cite{blom1988interacting}. Since OLM maps sparse
measurements into the operator space, it can instead identify the equation from a moving window of measurements and
tell the filter which solver to run. We call this combination OLM-EnKF (\ref{app:filtering}).

\begin{figure}[H]
  \centering
  \includegraphics[width=\textwidth]{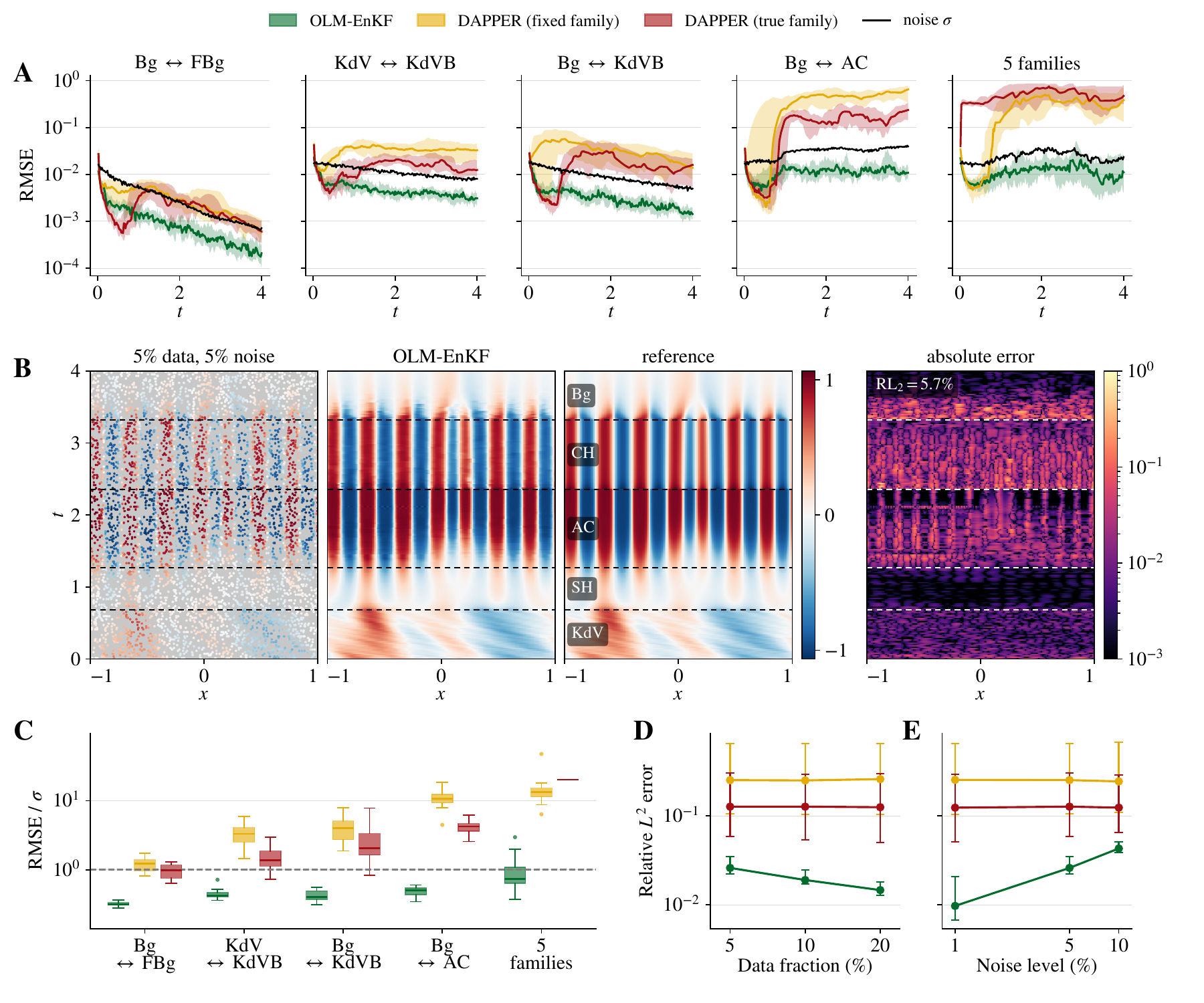}
  \caption{\textbf{OLM-EnKF follows systems whose governing equation changes in time, with errors below the noise of the measurements.} Such changes occur naturally, as in regime shifts, whereas classical filters such as the ensemble Kalman filter (EnKF) need the equation in advance. OLM-EnKF identifies the equation from a moving window of sparse measurements and tells the filter which solver to run. It is compared with two classical EnKFs of DAPPER~\cite{raanes2024dapper}: one that assumes the equation never changes, and one that knows the equations of the record but not their timing. Unless stated, the measurements cover 5\% of the points with 5\% noise. (\textbf{A}) Root-mean-square error (RMSE) of the state over time for problems of increasing complexity, median and interquartile range. As the changes become more drastic, both baselines fail, while OLM-EnKF stays accurate. (\textbf{B}) A record whose equation changes four times among five families. OLM-EnKF follows every change, with a relative $L^2$ error ($\mathrm{RL}_2$) of 5.7\%. (\textbf{C}) Time-averaged RMSE divided by the noise $\sigma$ for each record. OLM-EnKF remains below the noise level in every problem, so its estimate is more accurate than the measurements, whereas the baselines exceed it except in the simplest one. (\textbf{D}, \textbf{E}) Relative $L^2$ error against the data fraction and the noise level. At every setting, OLM-EnKF stays at or below the noise level, whereas both baselines remain above it.}
  \label{fig:filter}
\end{figure}

To evaluate OLM-EnKF, we compare it with two EnKFs of DAPPER~\cite{raanes2024dapper} that use the same measurements
and the same library of equations (\ref{app:filtering-details}). The first is a standard EnKF with one fixed family,
as when the equation does not change, and the second is a pseudo-oracle, which is given the library of all the
families of the record but not when they switch. We test five cases of increasing complexity, from Burgers and
fractional Burgers, whose equations are nearly the same, through KdV and KdV-Burgers, Burgers and KdV-Burgers, and
Burgers and Allen-Cahn, to records that switch among five families (Fig.~\ref{fig:filter}A). Notice that when the
families are similar, all three filters remain accurate, whereas as the change becomes more drastic, the standard
EnKF fails after the first switch and even the pseudo-oracle degrades, since it cannot follow the change of its many
coefficients from sparse data. With five families, both baselines fail, and the pseudo-oracle diverges on every
record. OLM-EnKF instead detects each switch from the families read in the window and restarts its filters with the
new equation, which keeps its median error between 2.1\% and 7.0\% in all cases.

The noise level sets the bar for these errors. On average, each measurement deviates from the true solution by the noise
$\sigma$, so an estimate with an error below $\sigma$ is more accurate than the measurements themselves, which
indicates that the forecast with the identified equation is accurate. OLM-EnKF stays below this level in every
case, with a median ratio of the time-averaged RMSE to $\sigma$ between 0.33 and 0.76, whereas both baselines stay above it except for Burgers and
fractional Burgers (Fig.~\ref{fig:filter}C). Figure~\ref{fig:filter}B shows a record that switches four times among
five families, in which OLM-EnKF follows every change with a relative $L^2$ error of 5.7\%. Finally, the error of
OLM-EnKF falls from 2.6\% to 1.5\% as the data grow from 5\% to 20\% of the points, and rises from 1.0\% to 4.3\% as
the noise grows from 1\% to 10\%, whereas the baselines stay near 12.5\% and 25\% at every setting
(Fig.~\ref{fig:filter}D,E).

\subsection*{Recovering unmeasured fields}

\begin{figure}[H]
  \centering
  \includegraphics[width=\textwidth]{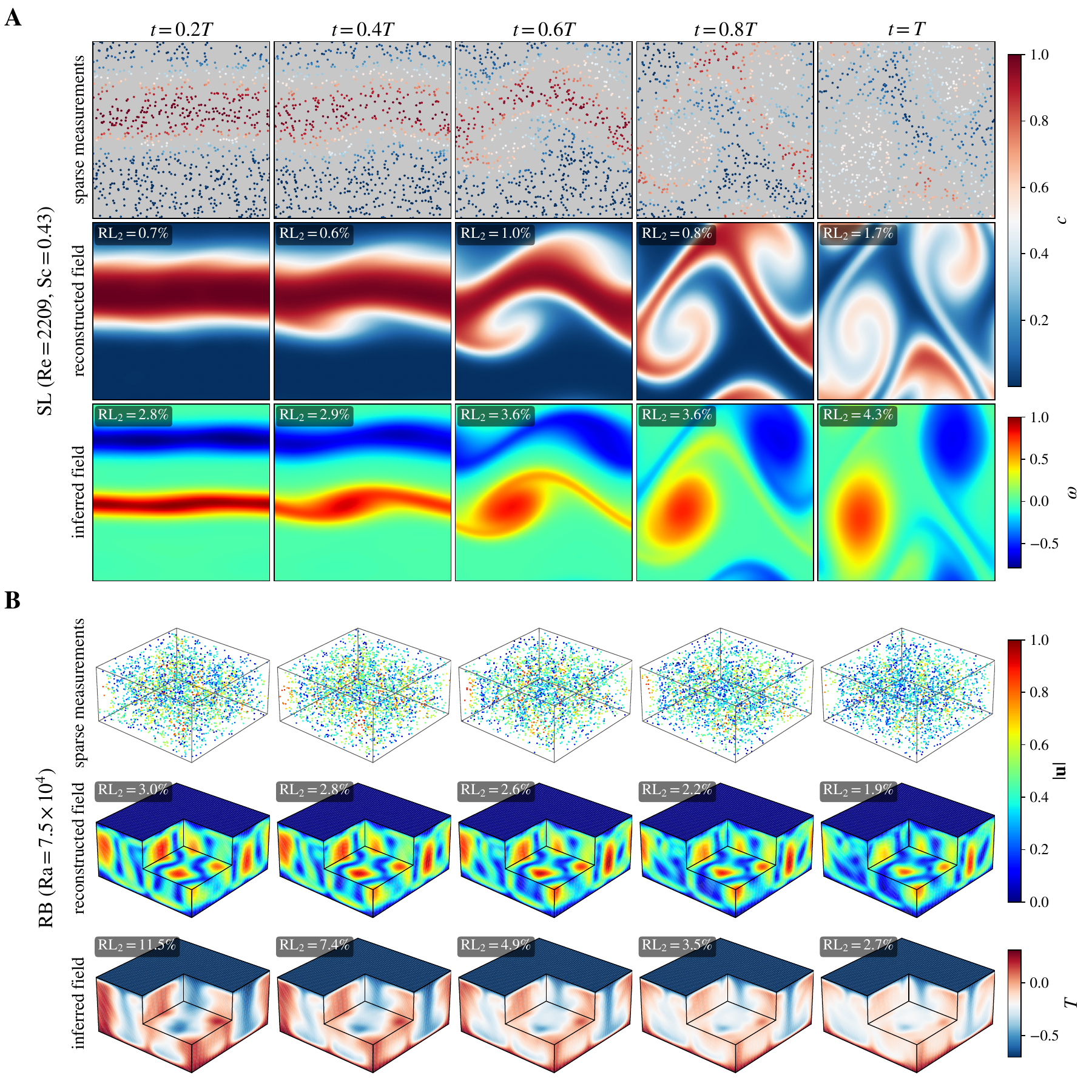}
  \caption{\textbf{OLM recovers fields that were never measured.} (\textbf{A}) 2D shear layer (SL), in which the flow carries a passive tracer $c$. Only $c$ is measured, at 20\% of the points with 5\% noise, and OLM with the classical refinement (rOLM) reconstructs it and infers the vorticity $\omega$. (\textbf{B}) 3D Rayleigh-B\'enard convection (RB), in which the temperature $T$ drives the velocity $\mathbf{u}$ through buoyancy. Only $\mathbf{u}$ is measured, at 20\% of the points with 5\% noise, and rOLM reconstructs its magnitude $|\mathbf{u}|$ and infers $T$. In each panel, rows show the sparse data, the reconstructed measured field and the inferred one at five times. The errors of the inferred fields fall to a few percent. $\mathrm{RL}_2$ denotes the relative $L^2$ error of each frame.}
  \label{fig:hidden}
\end{figure}

Many physical systems are described by several fields that evolve together under coupled PDEs, such as the velocity
and the temperature of a convecting fluid. In experiments, however, only some of these fields are usually measured.
Since OLM has learned how the PDEs couple these fields, it can recover the unmeasured ones from those that are
measured. For instance, OLM infers the vorticity of a 2D shear layer from sparse measurements of a tracer carried by
the flow (Fig.~\ref{fig:hidden}A). Similarly, OLM infers the temperature of a 3D Rayleigh-B\'enard flow from sparse
measurements of its velocity (Fig.~\ref{fig:hidden}B). With the classical refinement, the errors of the unmeasured
fields fall to a few percent (Fig.~\ref{fig:hidden}).

\subsection*{Application to experimental measurements}
\begin{figure}[H]
  \centering
  \includegraphics[width=0.94\textwidth]{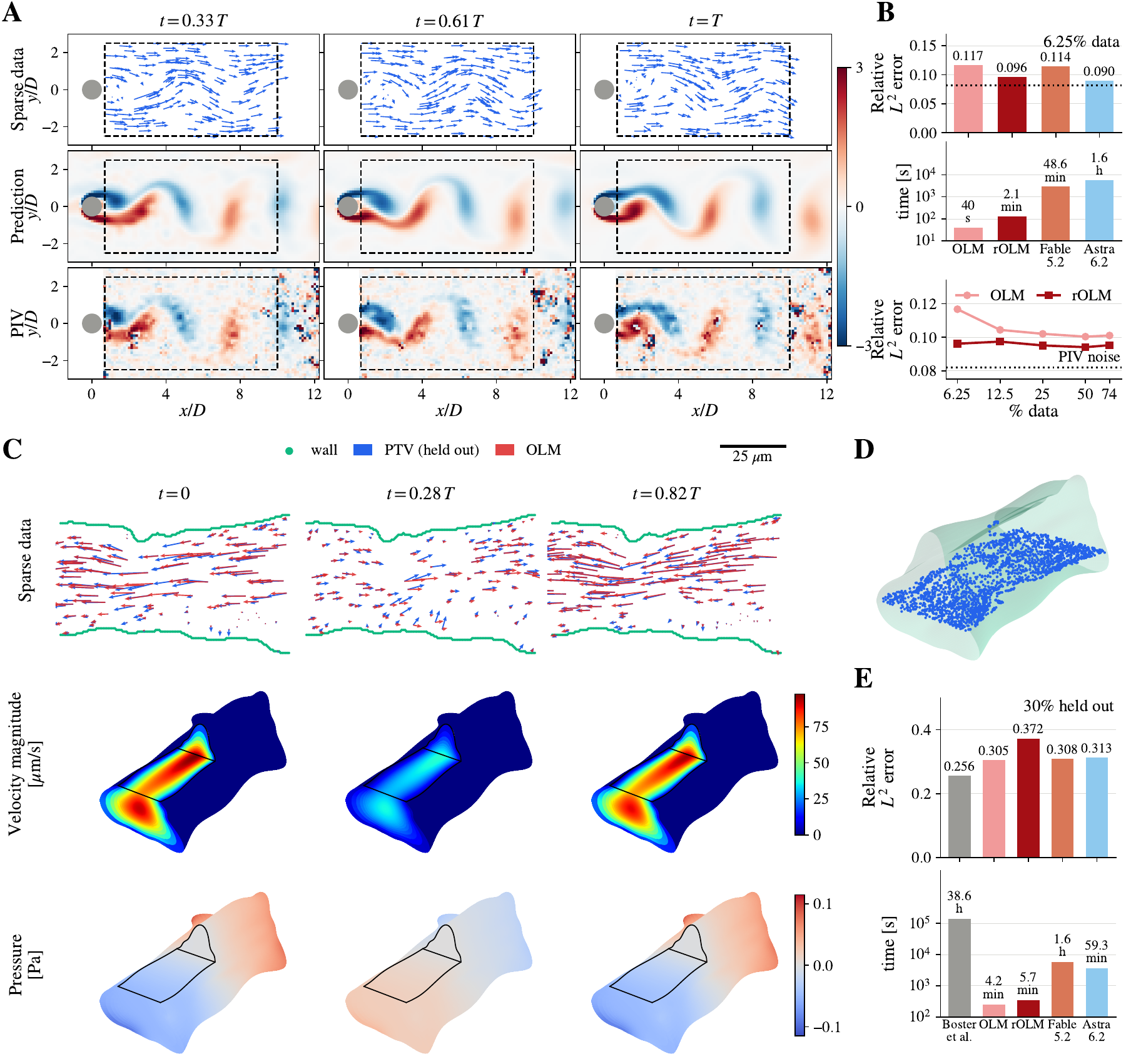}
  \caption{\textbf{OLM reconstructs real flows from experimental measurements.} (\textbf{A}) Wake of a cylinder at $\mathrm{Re} = 100$, measured by particle image velocimetry (PIV)~\cite{sharifi2022benefits}. From only 6.25\% of the vectors in the sampling window (dashed box, top), OLM with the classical refinement (rOLM) reconstructs the full wake (middle), showing good agreement with the PIV (bottom) at three times of the shedding period $T$. (\textbf{B}) Relative $L^2$ error on the held-out vectors, time per query and error against the fraction of vectors given, for OLM, rOLM and the LLM agents Fable 5.2 and Astra 6.2. At every fraction, rOLM stays close to the noise of the PIV. Both agents also reconstruct the wake, but they take 49 to 95 minutes and 4 to 26 million tokens, whereas OLM requires no tokens and about 2 minutes with the refinement. (\textbf{C}) Flow of cerebrospinal fluid around an artery in the brain of a living mouse, measured by particle tracking velocimetry (PTV)~\cite{boster2023artificial}, which gives only two velocity components on three planes. From 70\% of the vectors, OLM predicts the remaining 30\%, showing good agreement with the held-out PTV vectors on one plane (top). From these 2D measurements, rOLM reconstructs the velocity magnitude (middle) and pressure (bottom) of the full 3D flow at three times of the cardiac period $T$. (\textbf{D}) The perivascular segment and the measured points. (\textbf{E}) Error and time per query as in (\textbf{B}), also for the physics-informed network of Boster et al.~\cite{boster2023artificial}. OLM reaches an error comparable to that of Boster et al. in 4 minutes instead of 38.6 hours. Both agents also reconstruct the flow, but they take 59 to 96 minutes.}
  \label{fig:realdata}
\end{figure}

To further evaluate OLM on experimental measurements, we test it on the wake of a cylinder at $\mathrm{Re} = 100$,
measured by particle image velocimetry (PIV)~\cite{sharifi2022benefits}. Without retraining, OLM estimates a
Reynolds number of 99 from only 6.25\% of the velocity vectors in the sampling window and predicts the remaining ones with an error
of 11.7\% (Fig.~\ref{fig:realdata}B). The classical refinement then lowers this error to 9.6\%, close to the 8.2\%
noise of the PIV. As a result, rOLM reconstructs a wake that matches the measurements (Fig.~\ref{fig:realdata}A).
For comparison, the LLM agents Astra 6.2 and Fable 5.2 reach errors of 9.0\% and 11.4\% from the same measurements
(\ref{app:agents}). However, they take 49 to 95 minutes and 4 to 26 million tokens, whereas OLM requires no tokens
and takes 40~s, or about 2 minutes with the refinement (Fig.~\ref{fig:realdata}B).

Finally, we evaluate OLM on a real 3D channel flow, the motion of cerebrospinal fluid around an artery in the brain
of a living mouse~\cite{boster2023artificial}. Boster et al. recorded this motion by particle tracking velocimetry
(PTV) of injected microspheres, which gives only two of the three components on three planes
(Fig.~\ref{fig:realdata}C,D). From 70\% of these measurements, OLM reconstructs the full 3D flow and predicts the
remaining 30\% with an error of 30.5\% (Fig.~\ref{fig:realdata}C,E). This error is comparable to those of Boster et
al. (25.6\%) and of the LLM agents (30.8\% and 31.3\%), although OLM requires only 4 minutes, against 59 to 96
minutes for the agents and 38.6 hours for Boster et al. The classical refinement then imposes the flow equations
through their least-squares discretization, whose normal equations are solved to $O(10^{-11})$ (\ref{app:exact-fit}). However, the error of the refined solution rises to
37.2\%, whereas for simulated flows in the same channel family, reconstructed from sparse measurements with 5\%
noise, its median falls below 1\% (Fig.~\ref{fig:inverse}).

\section*{Discussion}

Much of our knowledge of how physical systems evolve is written as PDEs. In practice, however, an equation rarely
reaches us as a formula. It is described in words, observed through sparse and noisy sensors, or shown through the
solutions of simulations and experiments. We have introduced OLM, a world model for PDEs that maps all these
descriptions into a common operator latent, $O_t$. A single model covers 30 families of PDEs from 1D to 3D, each a continuum of operators, and predicts their
solutions from any of these descriptions, even when the equation changes in time.

Trained in context from examples alone, the operator latent $O_t$ organizes the PDEs by their boundaries, families
and coefficients. No label of the equation enters the training, and the loss asks only that $O_t$ be consistent
across the examples of an operator and useful for prediction. The organization is therefore not imposed, but emerges
as the representation model learns to predict. This is in line with recent observations on
JEPAs~\cite{balestriero2022contrastive,balestriero2026proving}, and it suggests that learning to predict in latent
space may be enough to give the space of operators its structure.

Given that the operator latent identifies the equation, OLM integrates a classical refinement that brings its prediction to the
precision of the solver. Moreover, OLM predicts spectral coefficients, so the prediction and the refinement share one
representation, in which the boundary conditions hold exactly. As a result, a single model returns either a fast
estimate or a solution at the precision of the solver. This addresses a limitation of foundation models for PDEs,
whose predictions satisfy the governing equations only
approximately~\cite{mccabe2023multiple,hao2024dpot,herde2024poseidon}. However, OLM also inherits limitations of
spectral methods, such as the difficulty of representing shocks or the computational cost of the many coefficients
required to model complex systems, including turbulence. Extending OLM to other representations, such as piecewise
polynomial bases, is therefore a natural direction for future work.

Since $O_t$ represents the space of PDEs, other descriptions can be mapped into it, such as text, the medium through
which scientists naturally communicate and work. To this end, OLM includes a text encoder built on a small
open-source LLM, which maps a written statement into $O_t$ through latent communication. LLM agents, by contrast,
reason and write in text, so they must translate each problem into code and debug it token by token. OLM instead
thinks directly in operator space, so it solves PDEs far faster and with orders of magnitude fewer tokens. However,
OLM is limited to the families on which it was trained, whereas an LLM can carry out many other tasks and solve
problems outside these families. This opens the opportunity to extend OLM to more families of equations.

Beyond text, most physical systems are observed only through sparse and noisy measurements. Such measurements lose
information, so many equations can explain the same data. OLM therefore maps them into $O_t$ with a probabilistic
encoder, which returns a distribution over the equations and thus the uncertainty of the identification. From this
identification, OLM reconstructs the full solution, also from experimental measurements, such as the velocimetry of
a cylinder wake and of the flow in the brain of a living mouse. Moreover, OLM can follow equations that change in
time by integrating Kalman filters, which estimate the state well but need to know the equation. However, a field
that was never measured can be recovered only when the coupling of the equations determines it.

All of these capabilities rest on an organized operator space that emerges from examples in context. Whether similar
structures emerge in LLMs trained on text is a natural question to follow. Such a space would address a practical
limitation of LLMs, which need thousands of tokens of context to identify a task and reach a proper way to solve it.
For instance, when first asked to reconstruct the flow in the brain, one of the agents fitted the measurements with a
Gaussian-process regression that ignores the governing equations. If the task space of an LLM were organized like
$O_t$, it could instead be read, steered toward the right region, or reached directly through new maps. We believe
that finding such spaces would make LLMs both more efficient and more reliable, as $O_t$ does for the world of PDEs.

\section*{Methods}

\subsection*{Problem setup}

We consider time-dependent problems in one, two and three space dimensions, each given by a partial differential
equation with its boundary and initial conditions,
\begin{equation}
  \begin{aligned}
    \partial_t u &= \mathcal{N}_c(u; p), & \quad & \mathbf{x} \in \Omega, \quad t > 0, \\
    \mathcal{B}_c(u) &= w, & \quad & \mathbf{x} \in \partial\Omega, \\
    u(0, \mathbf{x}) &= u_0(\mathbf{x}), & \quad & \mathbf{x} \in \Omega,
  \end{aligned}
  \label{eq:methods-pde}
\end{equation}
where $t$ is the time, $\mathbf{x}$ the spatial position and $u$ the solution, which may have several fields, such as
velocity and temperature. The problem $c$ fixes the differential operator $\mathcal{N}_c$, the type of domain $\Omega$
and the boundary operator $\mathcal{B}_c$, which acts only at the walls of $\Omega$. Within a problem, the equation
depends on its coefficients $p$, such as a viscosity or a Rayleigh number, and the boundary conditions depend on the
boundary data $w$, such as wall temperatures or a flow rate. For fixed $(c, p, w)$, the problem advances any state by
a lag $\tau$ through its solution operator,
\begin{equation}
  u(t + \tau) = \mathcal{G}^{c}\big(u(t), \tau; p, w\big).
  \label{eq:methods-operator}
\end{equation}
Under this formulation, each problem defines a family of operators, one for each draw of $(p, w)$, and the
trajectories of one operator differ only in the initial state. The specific equations considered in this study are
described in \ref{app:problems}.

We seek a single model, composed of one expert per space dimension, that maps a description $\mathcal{X}$ of an
operator to that operator,
\begin{equation}
  \mathcal{G}^{\theta}\big(u, \tau; \mathcal{X}, w\big) \approx \mathcal{G}^{c}\big(u, \tau; p, w\big),
  \label{eq:methods-map}
\end{equation}
where $\theta$ denotes the trainable parameters of the model. The description replaces the problem $c$ and the
coefficients $p$, while the boundary data $w$ are given with the query. The description takes one of three forms,
namely a set $\mathcal{X} = \{X^1, \dots, X^K\}$ of examples, each formed by a few frames of another trajectory of
the same operator (in-context setting, \ref{app:in-context-model}), a statement of the problem in words (text-to-PDE
setting, \ref{app:text-to-pde}), or sparse, noisy measurements of the solution (inverse settings,
\ref{app:inverse}). Applied to the state $u_q(t)$ of a query trajectory, the model returns
\begin{equation}
  \tilde{u}_q(t + \tau) = \mathcal{G}^{\theta}\big(u_q(t), \tau; \mathcal{X}, w\big)
  \approx \mathcal{G}^{c}\big(u_q(t), \tau; p, w\big), \qquad 0 < \tau \le T,
  \label{eq:methods-task}
\end{equation}
where $\tilde{u}_q$ is the prediction and $T$ the horizon. Since the lag $\tau$ is an input of the model, the
prediction is defined at any time of the horizon. In training and evaluation, $\tau$ takes the discrete values
$n\Delta t$, $n = 1, \dots, N_T$, of the frames stored by the reference solver, where $\Delta t$ is the time between
frames. Notice that the equation $\partial_t u = \mathcal{N}_c(u; p)$ is known only through the description, so the
same model must cover different equations, through $c$, and different coefficients and boundary data within one
equation, through $p$ and $w$, that is, many families of operators. In the inverse settings, the measurements also replace the query state, and the model returns the
solution over the measured window of time, including the fields that are not measured.

\subsection*{A spectral representation for learning and refinement}

To approximate the trajectories in \eqref{eq:methods-task}, one usually uses a representation model, which is
generally a neural network. For a neural network with a linear output layer,
the adaptive basis viewpoint~\cite{pmlr-v107-cyr20a} interprets this approximation as a linear combination of
learned features. In DeepONet~\cite{lu2021learning}, for example, the trunk network learns these features and the
branch network their coefficients. Such a learned basis does not by itself provide the control that classical
solvers have over boundary conditions, derivatives and integrals~\cite{toscano2026tractable,song2025explicit}. However, classical spectral methods already
provide bases with established approximation properties~\cite{karniadakis2005spectral}. OLM prescribes one such
basis for each problem (Fourier modes, Shen-Legendre functions~\cite{shen1994efficient} or a mapped basis,
\ref{app:mapped}) and approximates every field by
\begin{equation}
  u_N(t, \mathbf{x}) = G(t, \mathbf{x}) + \sum_{n=1}^{N} \hat{u}_n(t)\,\psi_n(\mathbf{x}),
  \label{eq:methods-representation}
\end{equation}
where $G$ is a lifting that carries the boundary data, $\psi_n$
the $N$ basis functions, which satisfy the homogeneous boundary conditions, and $\hat{u}_n(t)$ their coefficients, collected in
$\hat{\mathbf{u}} = (\hat{u}_1, \dots, \hat{u}_N)$.

The derivatives of the field follow from those of $G$ and $\psi_n$, so the Galerkin projection onto the basis, with
dealiased Fourier or Gauss-Legendre quadrature, turns the governing equation into
\begin{equation}
  \frac{d\hat{\mathbf{u}}}{dt} = \mathbf{L}(p)\,\hat{\mathbf{u}} + \mathbf{N}(\hat{\mathbf{u}}; p),
  \label{eq:methods-galerkin}
\end{equation}
where $\mathbf{L}$ is the linear part and $\mathbf{N}$ the remaining part, as in \eqref{eq:semidiscrete}.
Every decoded field satisfies the boundary conditions exactly by construction of \eqref{eq:methods-representation},
and its residual in \eqref{eq:methods-galerkin} is evaluated exactly up to roundoff. The basis also fixes the
smallest error that any model returning these $N$ coefficients can reach,
\begin{equation}
  \min_{\hat{\mathbf{u}}} \, \| u - u_N \| = \| u - \Pi_N u \|,
  \label{eq:methods-floor}
\end{equation}
where $\|\cdot\|$ is the $L^2$ norm over the domain at a fixed time and $\Pi_N$ the $L^2$ projection onto the set $G + \mathrm{span}\{\psi_1, \dots, \psi_N\}$.
For analytic solutions, this floor decays exponentially with the number of modes per direction~\cite{karniadakis2005spectral}. Since
$\Pi_N u$ depends only on $u$, the floor can be computed for every problem from its reference data before any
representation model is trained.

The representation model observes every solution only through this projection. Each stored frame, of the examples
or of the query, is given by the coefficients of its projection,
\begin{equation}
  \Pi_N u(t) = G + \sum_{n=1}^{N} \hat{u}_n(t) \psi_n,
  \label{eq:methods-proj}
\end{equation}
so the representation model never reads the field $u$, and $\mathcal{G}^{\theta}$ in \eqref{eq:methods-map} acts
on a state only through its projection. Only the measurements of the inverse settings sample the field itself (\ref{app:inverse}).

\subsection*{A unified JEPA architecture for multi-family operators}

The representation model reads and returns the coefficients of
\eqref{eq:methods-proj}. The shared ViT encoder $E$ evaluates these coefficients at the nodes of the basis, where the synthesis is exact, and
returns one token per patch. The same encoder reads every frame of the examples and the state of the query,
\begin{equation}
  q = E\big(\hat{\mathbf{u}}_q(t)\big).
  \label{eq:methods-query}
\end{equation}
Similarly, the decoder $D$ returns node values, which the analysis of the basis maps exactly back to coefficients.

In the in-context setting, the $K$ examples of $\mathcal{X}$ are given by their coefficients,
\begin{equation}
  \begin{gathered}
  X^j = \big(\hat{\mathbf{u}}^j(t_j), \hat{\mathbf{u}}^j(t_j + \delta_1), \dots, \hat{\mathbf{u}}^j(t_j + \delta_m)\big),
  \qquad j = 1, \dots, K, \\
  u^j(t + \tau) = \mathcal{G}^{c}\big(u^j(t), \tau; p, w\big),
  \end{gathered}
  \label{eq:methods-examples}
\end{equation}
where $\hat{\mathbf{u}}^j(t)$ are the coefficients \eqref{eq:methods-proj} of the trajectory $u^j$, which shares
$c$, $p$ and $w$ with the query and starts from another initial state, $t_j$ the time of its first frame and $\delta_1, \dots, \delta_m$ the offsets of its other
frames. The context encoder $C$ maps the examples, encoded frame by frame, to the operator latent (Figure~\ref{fig:framework}B),
\begin{equation}
  O = C\big[E(X^1), \dots, E(X^K)\big].
  \label{eq:methods-context}
\end{equation}
Since $C$ compares the frames within each example and then combines the examples as a set, $O$ does not depend on
their order, and any number can be given. In the text-to-PDE setting, a headless LLM $\mathcal{M}$, namely the first 16 layers of the
pretrained Qwen3.5-0.8B~\cite{qwen2026qwen35}, and an attention encoder $E_1$ map the statement $\mathcal{T}$ to the operator latent,
\begin{equation}
  O = E_1\big[\mathcal{M}(\mathcal{T})\big].
  \label{eq:methods-text}
\end{equation}
The map is trained to match the $O$ of \eqref{eq:methods-context} for the same operator, while the pretrained
weights of $\mathcal{M}$ and the rest of OLM stay frozen (\ref{app:text-training}). The latent $O$ represents the operator of \eqref{eq:methods-map}, and the maps
$F$, $P$ and $D$ below realize $\mathcal{G}^{\theta}$ by applying it to the query.

The fuser $F$ combines the operator latent $O_t$ at the time $t$ with the query into its latent state,
\begin{equation}
  z_t = F(O_t, q),
  \label{eq:methods-fuse}
\end{equation}
and the predictor $P$, a stack of transformer blocks, advances this state by the lag $\tau$ of \eqref{eq:methods-task},
\begin{equation}
  z_{t+\tau} = P(z_t, \tau; O_t).
  \label{eq:methods-jump}
\end{equation}
At inference, a few chained jumps reach any time of the horizon
(\ref{app:ic-network}). The decoder maps any latent state back to coefficients,
\begin{equation}
  \hat{\mathbf{u}}(t) = D(z_t; O_t),
  \label{eq:methods-decode}
\end{equation}
and the field \eqref{eq:methods-representation} decoded from $z_{t+\tau}$ is the prediction $\tilde{u}_q(t + \tau)$ of
\eqref{eq:methods-task}, the neural solution of OLM.

By design, OLM represents the operator and the state on which it acts by two latents, $O_t$ and $z_t$, following
\eqref{eq:methods-map}. The query $q$ in \eqref{eq:methods-query} does not depend on the operator, whereas $z_t$
combines both and is thus specific to it. Notice that $O_t$ enters $F$, $P$ and $D$, with the boundary
data $w$, as the action enters a world model~\cite{ha2018world,assran2025vjepa}. In the in-context, text-to-PDE and
inverse settings, it is never updated, $O_t = O$, so the operator stays fixed while $z_t$ carries the evolution
(\ref{app:in-context-model}). It changes in time only when the governing equation does (\ref{app:filtering}).

In the inverse settings, the measurements give neither examples nor an initial state, so the operator latent and the
latent state must both be inferred from them. Moreover, sparse and noisy measurements are compatible with more than
one equation. OLM therefore maps them with a stochastic observation encoder, formed by a point ViT
$E_{\mathrm{pt}}$, which places measurements at any positions on the token grid, and an encoder $E_2$,
\begin{equation}
  (O, z_t) = E_2\big[E_{\mathrm{pt}}(\mathcal{X}, \mathbf{n})\big], \qquad
  \mathcal{X} = \{(t_i, \mathbf{x}_i, y_i)\}_{i=1}^{N_m},
  \label{eq:methods-obs}
\end{equation}
where $y_i$ is the noisy value of one field measured at $(t_i, \mathbf{x}_i)$, $\mathbf{n}$ a random noise vector
and $t$ the time of the first measurement. Since $E_2$ returns $z_t$ directly, the fuser is not used, while $P$ and
$D$ are unchanged. Each draw of $\mathbf{n}$ gives one candidate pair and, through $P$ and $D$, one solution, so the
spread of the draws measures the uncertainty of the identification. With the JEPA frozen, the encoder is trained
with the energy score~\cite{gneiting2007strictly} to match the pair that the JEPA assigns to the same trajectory
(\ref{app:inverse}).

OLM consists of three experts, one per dimension, and an input classifier identifies the dimension of each
problem and sends it to the corresponding expert, which has its own operator latent, predictor and decoder. One representation model per dimension is trained on all the problems of that dimension at once, namely 19
families in 1D, 6 in 2D and 5 in 3D, whose detailed equations are given in \ref{app:problems}. Each model is trained
as a JEPA~\cite{lecun2022path,assran2023self}, which predicts in latent space without labels. For each training operator, one trajectory serves as the
query, and the examples from its other trajectories are split into an online context $A$ and a disjoint target
context $B$ (Figure~\ref{fig:ic-arch}B). From the coefficients $\hat{\mathbf{u}}(t)$ of the query, perturbed by white noise of random amplitude, the online components give $O_A$ by
\eqref{eq:methods-context} and the latent states $z^{(k)}$ at the times $t_k$ reached after $k$ jumps of
\eqref{eq:methods-jump}. Moving-average copies $\bar E$, $\bar C$ and $\bar F$ without gradient give the targets
$\bar O$ from $B$ and $\bar z_{t_k}$ from the projected true frames $\hat{\mathbf{u}}(t_k)$, and the loss compares the two,
\begin{equation}
  \mathcal{L} = \sum\nolimits_{k} d\big(z^{(k)}, \bar z_{t_k}\big) + \big\|O_A - \bar O\big\| + \mu \mathcal{L}_{\mathrm{gen}} + \mathcal{R},
  \label{eq:methods-jepa}
\end{equation}
where $d$ is a distance between latent states, $\mathcal{L}_{\mathrm{gen}}$ a consistency term of the jumps with weight $\mu$, and
$\mathcal{R}$ a regularizer (\ref{app:ic-details-training}).

The consistency term $\mathcal{L}_{\mathrm{gen}}$ acts on the jumps of $P$ rather than on the latents. If $P$
advanced the state exactly, every jump would follow a single evolution law in the latent space,
\begin{equation}
  \partial_\tau P(z, \tau; O) = V\big(P(z, \tau; O)\big), \qquad V(z) = \partial_\tau P(z, 0; O),
  \label{eq:methods-gen}
\end{equation}
where $V$ is the rate of change of the latent state at zero jump. $\mathcal{L}_{\mathrm{gen}}$ penalizes the relative
difference between the two sides of \eqref{eq:methods-gen}, so a long jump remains consistent with a chain of short
ones. In addition, the noise added to the query trains $P$ to advance states that differ slightly from those of
the true frames, as the predicted states along a chain of jumps do.

The regularizer $\mathcal{R} = \mathcal{L}_{\mathrm{geo}} + \mathcal{L}_{\mathrm{var}}(O_A) + \lambda
\mathcal{L}_{\mathrm{cov}}(O_A)$ prevents the first two terms of \eqref{eq:methods-jepa} from collapsing every operator
onto one latent. Its geometry term makes the distances between latent states of one operator equal to those
between its normalized frames, and the variance and covariance terms of VICReg~\cite{bardes2022vicreg} keep the entries of
$O$ spread and decorrelated over the batch, with $\lambda$ weighting the covariance term. The decoder $D$ is trained alongside, without feedback to the other components, to return the coefficients of the
true frames from the target latent states. Notice that no
family, coefficient or equation label enters any component or loss, so the ordering of $O$ by the coefficients within
each family (Figures~\ref{fig:framework}D, \ref{fig:latent1d} and~\ref{fig:latent23d}) comes from the dynamics alone. The identification
network $\Psi$, trained afterwards on the frozen $O$ with family and coefficients as labels,
starts the classical refinement (\ref{app:refinement}). Here we describe the general training strategy, and the settings of
each model are given in \ref{app:ic-details-training}.

\subsection*{Classical refinement}

The classical solver of each family (\ref{app:solvers}) represents the solution by
\eqref{eq:methods-representation} and solves \eqref{eq:methods-galerkin} for its coefficients, so the coefficients
that the representation model reads and returns are already states of the solver. No reprojection is therefore
needed between the representation model and the solver, apart from padding with zeros when the solver runs at a
higher resolution. The representation model identifies the problem and initializes the solver, while the solver
imposes the identified equation. When the equation is linear in the solution, the basis of the solver may differ
from that of the representation model, as in the channel (\ref{app:exact-fit}).

In the text-to-PDE and the in-context settings, the refined solution comes from the forward solver. The solver
integrates \eqref{eq:methods-galerkin} from the state of the query, with the identified coefficients,
\begin{equation}
  \hat{\mathbf{u}}^{\star}(t) = \hat{\mathbf{u}}_q(t), \qquad p = p^{\star},
  \label{eq:methods-forward}
\end{equation}
where $\hat{\mathbf{u}}_q(t)$ collects the coefficients of the query state, $p^{\star}$ the coefficients of the
equation, and $\hat{\mathbf{u}}^{\star}$ the refined solution (rOLM). In the text-to-PDE setting, a small transformer, the problem reader, receives $O$ and the states of
$\mathcal{M}$ at the numbers written in the statement. It returns the family and the coefficient that each number
represents, so that $p^{\star}$ comes from the text and is never regressed (\ref{app:text-to-pde}). In the in-context setting, $p^{\star}$ is fitted to the examples through the solver, starting from the
estimate $p_{\theta}$ of the representation model. The two settings are detailed in \ref{app:refinement} and \ref{app:text-to-pde}, and the
forward solvers in \ref{app:forward}.

The inverse settings, which comprise sparse, noisy data, hidden fields and the real data, use the space-time
spectral fit instead. These settings give no initial state from which to step, so the fit also expands the
coefficients in time, $\hat{u}_n(t) = \sum_k U_{kn}\,\varphi_k(t)$, where $\varphi_k$ are temporal basis functions
and the matrix $\mathbf{U}$ collects the space-time coefficients. The fit then determines $\mathbf{U}$ and $p$
together from the measurements under the identified equation,
\begin{equation}
  \min_{\mathbf{U},\,p} \; \tfrac{1}{2}\,\|\mathbf{r}(\mathbf{U}, p)\|^2, \qquad
  \big(\mathbf{U}^{(0)}, p^{(0)}\big) = \big(\mathbf{U}_{\theta}, p_{\theta}\big),
  \label{eq:methods-inverse}
\end{equation}
where $\mathbf{r}$ stacks the misfit at the measurements, the residual of the identified equation and, when used, a
prior on the initial state, $\mathbf{U}_{\theta}$ and $p_{\theta}$ come from the representation model, and the
superscript $(0)$ marks the starting point of the fit. For equations linear in the solution, an exact form of the fit
removes the solution from the unknowns, so that it starts from $p_{\theta}$ alone (\ref{app:exact-fit}). The inverse
settings are detailed in \ref{app:inverse} and the inverse solvers in \ref{app:inverse-solvers}.

Finally, in the filtering setting, the governing equation changes at unknown times, and the measurements arrive
frame by frame. OLM then applies the observation encoder \eqref{eq:methods-obs} to a moving window of recent
measurements, so that $O_t$ follows the equation in time. From $O_t$, $\Psi$ proposes candidate families and their
coefficients, each of which starts an ensemble Kalman filter~\cite{evensen1994sequential}. Each filter forecasts
the state with the classical solver of its family, corrects the forecast with the measurements of each frame and
estimates the coefficients together with the state. When a new window names another family, OLM detects a switch
and restarts the filters (\ref{app:filtering}).

\section*{Declarations}

\paragraph*{Funding}
This work was partially supported by the DOE-MMICS SEA-CROGS project through Pacific Northwest National Laboratory
(DE-SC0023191) and by the DARPA MATHBAC program (HR0011-26-3-E152). J.D.T. and G.E.K. were also supported by the
NIH grant R01AT012312 and the ONR Vannevar Bush Faculty Fellowship
N00014-22-1-2795.

\paragraph*{Acknowledgements}
Not applicable.

\paragraph*{Competing interests}
The authors declare no competing financial or non-financial interests.

\paragraph*{Author contribution}
\begin{enumerate}
    \item \textbf{Conceptualization:} J.D.T., G.E.K.
    \item \textbf{Methodology:} J.D.T., Q.J.
    \item \textbf{Software:} J.D.T., Q.J.
    \item \textbf{Formal analysis:} J.D.T.
    \item \textbf{Investigation:} J.D.T., Q.J.
    \item \textbf{Resources:} G.E.K.
    \item \textbf{Writing – original draft:} J.D.T., G.E.K.
    \item \textbf{Writing – review \& editing:} J.D.T., Q.J., G.E.K.
    \item \textbf{Visualization:} J.D.T.
    \item \textbf{Supervision:} G.E.K.
    \item \textbf{Project administration:} G.E.K.
    \item \textbf{Funding acquisition:} G.E.K.
\end{enumerate}

\paragraph*{Data availability}
The data generated in this study will be released upon publication. The particle image
velocimetry measurements of the cylinder wake are available from~\cite{sharifi2022benefits}, and the particle
tracking velocimetry measurements of the flow in the mouse brain from~\cite{boster2023artificial}.

\paragraph*{Code availability}
The code will be released upon publication.

\clearpage
\bibliographystyle{elsarticle-num}
\bibliography{cas-refs}

\clearpage
\appendix

\section{Additional results}

\subsection{In context}
\label{app:results-in-context}

\begin{figure}[H]
  \centering
  \includegraphics[width=\textwidth]{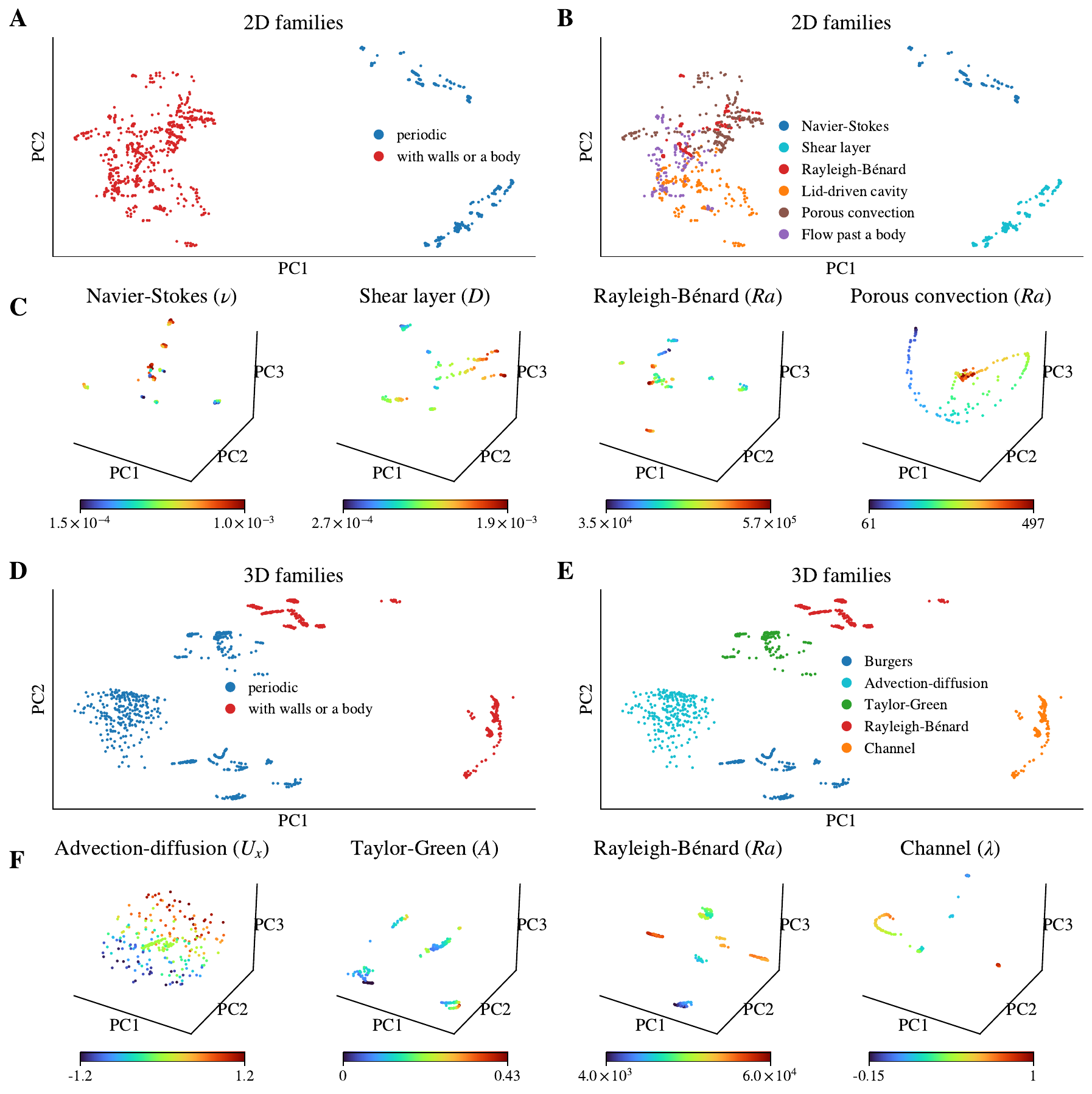}
  \caption{\textbf{Latent space of the 2D and 3D experts.} Principal components of the latent space, one point per training operator, for the 2D expert (\textbf{A} to \textbf{C}, six families) and the 3D expert (\textbf{D} to \textbf{F}, five families). (\textbf{A}, \textbf{D}) First two components, coloured by boundary. The periodic families separate from those with walls or a body. (\textbf{B}, \textbf{E}) The same components, coloured by family. Each family gathers in its own region. (\textbf{C}, \textbf{F}) First three components within each family, coloured by a coefficient of the equation. The operators form one cluster per discrete setting, such as the forcing, and the coefficient remains ordered within each cluster.}
  \label{fig:latent23d}
\end{figure}

\begin{figure}[H]
  \centering
  \includegraphics[width=\textwidth]{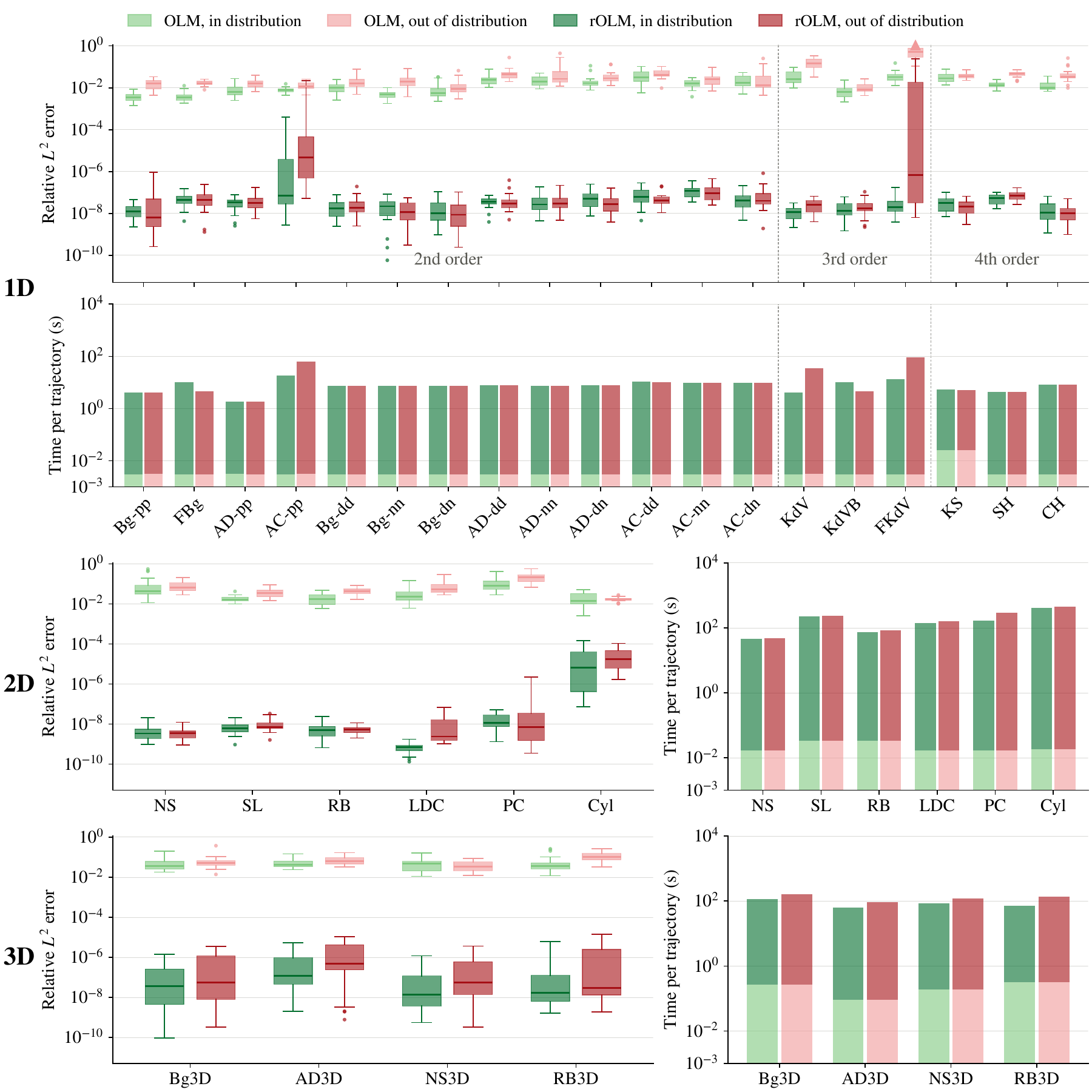}
  \caption{\textbf{Error and time of in-context prediction for every family.} Relative $L^2$ error (box plots) and time per trajectory (bars) for the 19 1D, six 2D and four 3D families, with 20 problems in distribution and 20 out of distribution per family. Rayleigh-B\'enard convection in 3D is tested twice, at low and high Rayleigh number. In each problem, OLM receives five example solutions of an unseen operator. The bars are stacked, so their top gives the total time of OLM with the classical refinement (rOLM). OLM predicts with median errors of 1.9\% in distribution and 3.4\% out of distribution in less than a second, and rOLM lowers them to as low as $10^{-8}$ in seconds to minutes. The family abbreviations are defined in \ref{app:problems}.}
  \label{fig:summary-in-context}
\end{figure}

\begin{figure}[H]
  \centering
  \includegraphics[width=0.88\textwidth]{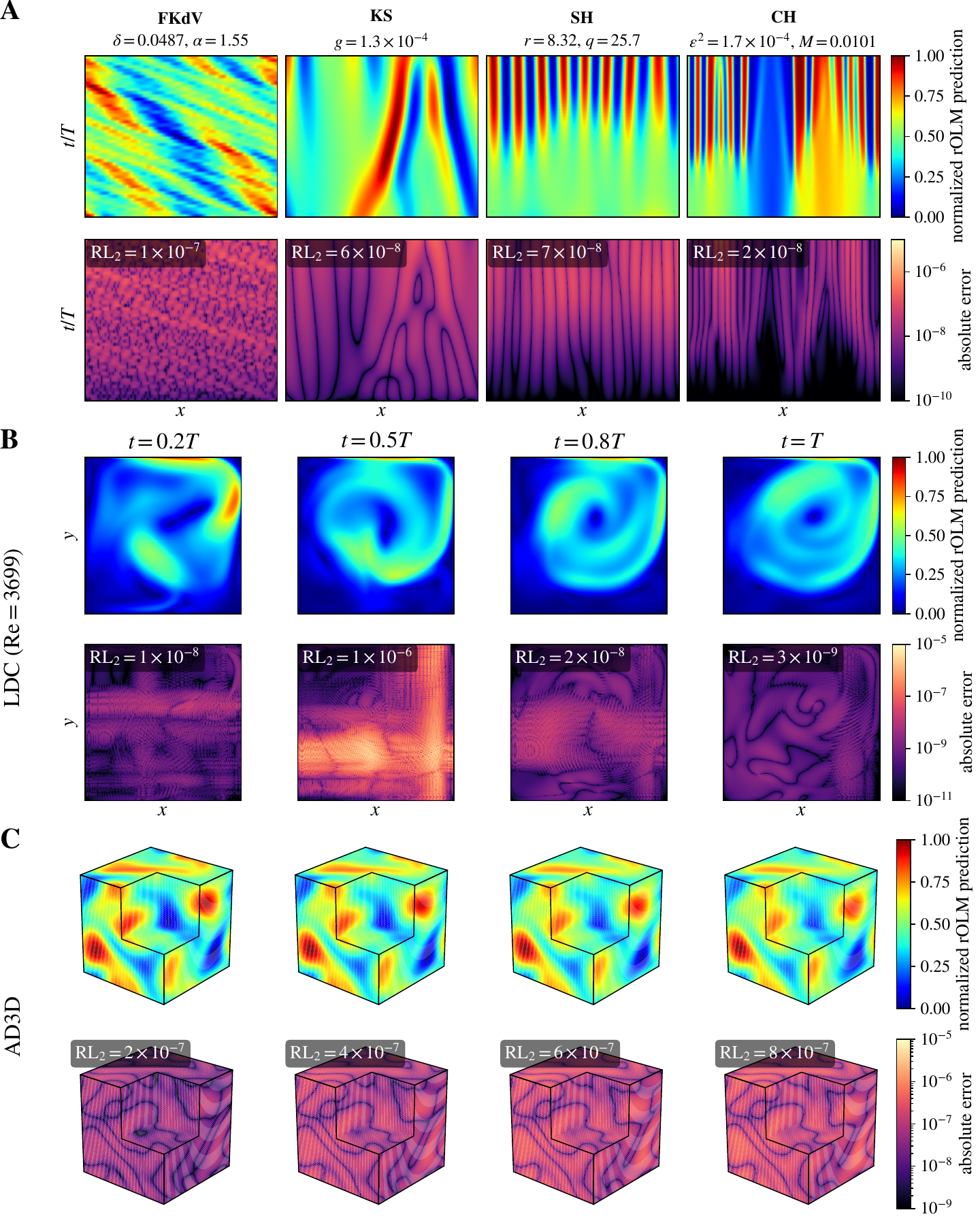}
  \caption{\textbf{In-context solutions on out-of-distribution operators.} In each problem, OLM receives five example solutions of an unseen operator, and OLM with the classical refinement (rOLM) predicts the solution from a new initial condition. Rows show the solution of rOLM and its absolute error. (\textbf{A}) Four 1D families in space and time: fractional KdV (FKdV), Kuramoto-Sivashinsky (KS), Swift-Hohenberg (SH) and Cahn-Hilliard (CH). (\textbf{B}) Speed of the flow in a lid-driven cavity (LDC) at $\mathrm{Re} = 3699$, at four times. (\textbf{C}) Concentration in 3D advection-diffusion (AD3D) at four times. The relative $L^2$ error ($\mathrm{RL}_2$) of each panel reaches values as low as $3\times10^{-9}$.}
  \label{fig:fields-in-context}
\end{figure}

\begin{figure}[H]
  \centering
  \includegraphics[width=\textwidth]{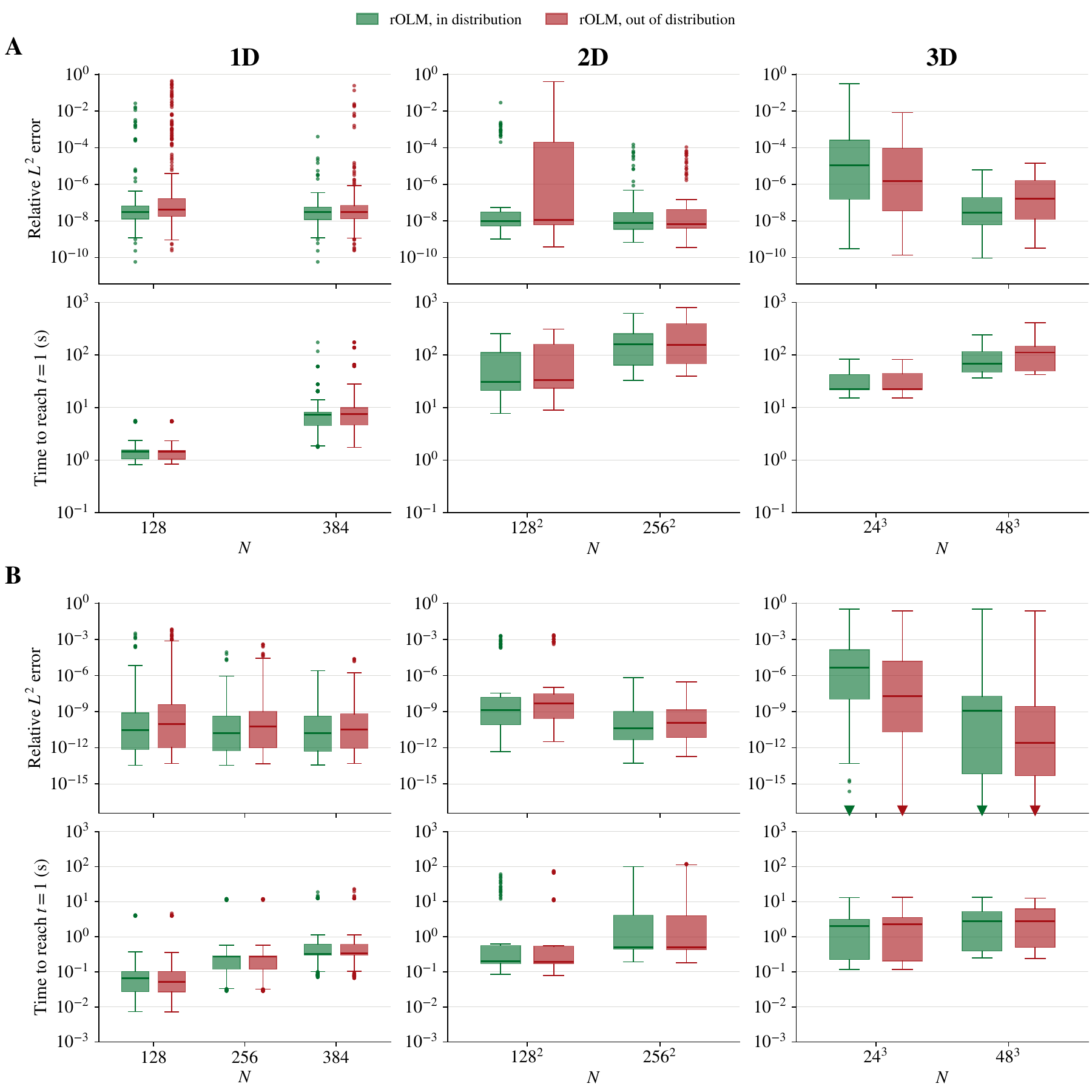}
  \caption{\textbf{Accuracy and cost of rOLM against the resolution of its solver.} Relative $L^2$ error (top) and time to reach $t = 1$ (bottom) of OLM with the classical refinement (rOLM), in context (\textbf{A}) and from written statements (\textbf{B}), where $N$ denotes the number of coefficients of the solver. A finer resolution gives a lower error at a higher cost, so the accuracy of the solution can be chosen.}
  \label{fig:resolution}
\end{figure}

\begin{table}[H]
  \centering
  \caption{\textbf{In-context errors on the 1D problems.} Mean and median relative $L^2$ error of OLM and of OLM with the classical refinement (rOLM) over the 20 test queries of each problem and split, each given by five example solutions. In distribution, all coefficients lie in their training range, whereas out of distribution the main coefficient lies outside it. Problem names give the family and the boundaries (pp periodic; d Dirichlet and n Neumann at each wall), as defined in \ref{app:problems}. The lower error of each statistic is in bold.}
  \label{tab:olm-1d}
  \footnotesize
  \setlength{\tabcolsep}{5pt}
  \resizebox{\textwidth}{!}{%
  \begin{tabular}{lcccccccc}
    \toprule
     & \multicolumn{4}{c}{In distribution} & \multicolumn{4}{c}{Out of distribution} \\
    \cmidrule(lr){2-5}\cmidrule(lr){6-9}
     & \multicolumn{2}{c}{OLM} & \multicolumn{2}{c}{rOLM} & \multicolumn{2}{c}{OLM} & \multicolumn{2}{c}{rOLM} \\
    \cmidrule(lr){2-3}\cmidrule(lr){4-5}\cmidrule(lr){6-7}\cmidrule(lr){8-9}
    \textbf{Problem} & mean & median & mean & median & mean & median & mean & median \\
    \midrule
    Bg-pp & 0.0038 & 0.0034 & $\mathbf{2\times10^{-8}}$ & $\mathbf{1\times10^{-8}}$ & 0.0161 & 0.0164 & $\mathbf{9\times10^{-8}}$ & $\mathbf{6\times10^{-9}}$ \\
    KdVB & 0.0072 & 0.0062 & $\mathbf{2\times10^{-8}}$ & $\mathbf{1\times10^{-8}}$ & 0.0102 & 0.0082 & $\mathbf{3\times10^{-8}}$ & $\mathbf{2\times10^{-8}}$ \\
    KdV & 0.0390 & 0.0265 & $\mathbf{1\times10^{-8}}$ & $\mathbf{1\times10^{-8}}$ & 0.1662 & 0.1474 & $\mathbf{3\times10^{-8}}$ & $\mathbf{3\times10^{-8}}$ \\
    AD-pp & 0.0087 & 0.0065 & $\mathbf{4\times10^{-8}}$ & $\mathbf{3\times10^{-8}}$ & 0.0169 & 0.0166 & $\mathbf{5\times10^{-8}}$ & $\mathbf{3\times10^{-8}}$ \\
    AC-pp & 0.0080 & 0.0077 & $\mathbf{2\times10^{-5}}$ & $\mathbf{7\times10^{-8}}$ & 0.0129 & 0.0117 & \textbf{0.0018} & $\mathbf{5\times10^{-6}}$ \\
    KS & 0.0335 & 0.0285 & $\mathbf{4\times10^{-8}}$ & $\mathbf{3\times10^{-8}}$ & 0.0394 & 0.0363 & $\mathbf{3\times10^{-8}}$ & $\mathbf{2\times10^{-8}}$ \\
    CH & 0.0135 & 0.0101 & $\mathbf{2\times10^{-8}}$ & $\mathbf{1\times10^{-8}}$ & 0.0526 & 0.0331 & $\mathbf{1\times10^{-8}}$ & $\mathbf{1\times10^{-8}}$ \\
    SH & 0.0141 & 0.0132 & $\mathbf{5\times10^{-8}}$ & $\mathbf{5\times10^{-8}}$ & 0.0460 & 0.0477 & $\mathbf{8\times10^{-8}}$ & $\mathbf{7\times10^{-8}}$ \\
    FBg & 0.0045 & 0.0035 & $\mathbf{6\times10^{-8}}$ & $\mathbf{5\times10^{-8}}$ & 0.0172 & 0.0160 & $\mathbf{7\times10^{-8}}$ & $\mathbf{4\times10^{-8}}$ \\
    FKdV & 0.0411 & 0.0325 & $\mathbf{3\times10^{-8}}$ & $\mathbf{2\times10^{-8}}$ & 0.5667 & 0.5284 & \textbf{0.0236} & $\mathbf{9\times10^{-7}}$ \\
    \midrule
    Bg-dd & 0.0111 & 0.0103 & $\mathbf{2\times10^{-8}}$ & $\mathbf{2\times10^{-8}}$ & 0.0214 & 0.0157 & $\mathbf{3\times10^{-8}}$ & $\mathbf{2\times10^{-8}}$ \\
    Bg-nn & 0.0050 & 0.0048 & $\mathbf{3\times10^{-8}}$ & $\mathbf{2\times10^{-8}}$ & 0.0246 & 0.0192 & $\mathbf{2\times10^{-8}}$ & $\mathbf{1\times10^{-8}}$ \\
    Bg-dn & 0.0094 & 0.0056 & $\mathbf{2\times10^{-8}}$ & $\mathbf{1\times10^{-8}}$ & 0.0145 & 0.0090 & $\mathbf{2\times10^{-8}}$ & $\mathbf{9\times10^{-9}}$ \\
    AD-dd & 0.0274 & 0.0241 & $\mathbf{4\times10^{-8}}$ & $\mathbf{4\times10^{-8}}$ & 0.0535 & 0.0446 & $\mathbf{6\times10^{-8}}$ & $\mathbf{3\times10^{-8}}$ \\
    AD-nn & 0.0230 & 0.0202 & $\mathbf{4\times10^{-8}}$ & $\mathbf{3\times10^{-8}}$ & 0.0827 & 0.0266 & $\mathbf{5\times10^{-8}}$ & $\mathbf{3\times10^{-8}}$ \\
    AD-dn & 0.0238 & 0.0168 & $\mathbf{6\times10^{-8}}$ & $\mathbf{5\times10^{-8}}$ & 0.0389 & 0.0285 & $\mathbf{4\times10^{-8}}$ & $\mathbf{3\times10^{-8}}$ \\
    AC-dd & 0.0405 & 0.0309 & $\mathbf{9\times10^{-8}}$ & $\mathbf{6\times10^{-8}}$ & 0.0512 & 0.0404 & $\mathbf{6\times10^{-8}}$ & $\mathbf{4\times10^{-8}}$ \\
    AC-nn & 0.0164 & 0.0163 & $\mathbf{1\times10^{-7}}$ & $\mathbf{1\times10^{-7}}$ & 0.0321 & 0.0256 & $\mathbf{1\times10^{-7}}$ & $\mathbf{9\times10^{-8}}$ \\
    AC-dn & 0.0242 & 0.0175 & $\mathbf{5\times10^{-8}}$ & $\mathbf{4\times10^{-8}}$ & 0.0414 & 0.0131 & $\mathbf{1\times10^{-7}}$ & $\mathbf{4\times10^{-8}}$ \\
    \bottomrule
  \end{tabular}%
  }
\end{table}

\begin{table}[H]
  \centering
  \caption{\textbf{Comparison with published foundation models in 1D.} Relative $L^2$ error of OLM, of OLM with the classical refinement (rOLM) and of the published models on the 1D problems for which at least one model reports a value (--: no value). Below each problem are the reference setting (Ref) and our training range (Ours), in the variables of the reference, where $a$ is the coefficient of $uu_x$. The published values are those of each model on its own test data, mostly after training or fine-tuning on that problem, whereas OLM uses the same weights for all 19 1D problems. The best value of each problem is in bold.}
  \label{tab:fm-1d}
  \footnotesize
  \setlength{\tabcolsep}{3pt}
  \begin{tabular}{lcccccccc}
    \toprule
    \textbf{Problem} & OLM & rOLM & Poseidon-T & DPOT-S & MPP & PDEformer-1 & Unisolver & PROSE \\
    \midrule
    Bg-pp & 0.0058 & $\mathbf{4\times10^{-8}}$ & -- & -- & -- & 0.0061 & 0.0051 & -- \\
    \quad Ref: &  &  &  &  &  &  &  &  \\
    \quad $\nu=0.1$ &  &  &  &  &  &  &  &  \\
    \quad Ours: &  &  &  &  &  &  &  &  \\
    \quad $\nu\in[0.005,0.157]$ &  &  &  &  &  &  &  &  \\
    \midrule
    Bg-pp & 0.0038 & $\mathbf{2\times10^{-8}}$ & -- & -- & -- & 0.0180 & 0.0100 & -- \\
    \quad Ref: &  &  &  &  &  &  &  &  \\
    \quad $\nu=0.01$ &  &  &  &  &  &  &  &  \\
    \quad Ours: &  &  &  &  &  &  &  &  \\
    \quad $\nu\in[0.005,0.157]$ &  &  &  &  &  &  &  &  \\
    \midrule
    KdVB & 0.0072 & $\mathbf{2\times10^{-8}}$ & 0.0137 & 0.0365 & 0.0519 & -- & 0.0087 & -- \\
    \quad Ref: &  &  &  &  &  &  &  &  \\
    \quad $\nu\in[0,0.4]$ &  &  &  &  &  &  &  &  \\
    \quad $\delta\in[0,1]$ &  &  &  &  &  &  &  &  \\
    \quad $a\in[0,2]$ &  &  &  &  &  &  &  &  \\
    \quad Ours: &  &  &  &  &  &  &  &  \\
    \quad $\nu\in[0.016,0.4]$ &  &  &  &  &  &  &  &  \\
    \quad $\delta\in[0.0256,0.64]$ &  &  &  &  &  &  &  &  \\
    \quad $a=1$ &  &  &  &  &  &  &  &  \\
    \midrule
    KdV & 0.0390 & $\mathbf{1\times10^{-8}}$ & -- & -- & -- & -- & -- & 0.0094 \\
    \quad Ref: &  &  &  &  &  &  &  &  \\
    \quad $\delta\in[0.0198,0.0242]$ &  &  &  &  &  &  &  &  \\
    \quad Ours: &  &  &  &  &  &  &  &  \\
    \quad $\delta\in[0.022,0.1]$ &  &  &  &  &  &  &  &  \\
    \midrule
    AD-pp & 0.0087 & $\mathbf{4\times10^{-8}}$ & -- & -- & -- & -- & -- & 0.0040 \\
    \quad Ref: &  &  &  &  &  &  &  &  \\
    \quad $\nu\in[0.0027,0.0033]$ &  &  &  &  &  &  &  &  \\
    \quad $c=0$ &  &  &  &  &  &  &  &  \\
    \quad Ours: &  &  &  &  &  &  &  &  \\
    \quad $\nu\in[0.001,0.1]$ &  &  &  &  &  &  &  &  \\
    \quad $|c|\in[0.2,2]$ &  &  &  &  &  &  &  &  \\
    \bottomrule
  \end{tabular}
\end{table}

\begin{table}[H]
  \centering
  \caption{\textbf{In-context errors on the 2D problems.} Mean and median relative $L^2$ error of each field for OLM and for OLM with the classical refinement (rOLM), over the 20 test queries of each problem and split, each given by five example solutions. For rOLM, each problem has one value, the mean relative error over its fields. In distribution, all coefficients lie in their training range, whereas out of distribution at least one lies outside it (\ref{app:problems}). The lower error of each statistic is in bold.}
  \label{tab:olm-2d}
  \footnotesize
  \setlength{\tabcolsep}{5pt}
  \resizebox{\textwidth}{!}{%
  \begin{tabular}{lccccccccc}
    \toprule
     &  & \multicolumn{4}{c}{In distribution} & \multicolumn{4}{c}{Out of distribution} \\
    \cmidrule(lr){3-6}\cmidrule(lr){7-10}
     &  & \multicolumn{2}{c}{OLM} & \multicolumn{2}{c}{rOLM} & \multicolumn{2}{c}{OLM} & \multicolumn{2}{c}{rOLM} \\
    \cmidrule(lr){3-4}\cmidrule(lr){5-6}\cmidrule(lr){7-8}\cmidrule(lr){9-10}
    \textbf{Problem} & Field & mean & median & mean & median & mean & median & mean & median \\
    \midrule
    Navier-Stokes & $\omega$ & 0.1168 & 0.0424 & $\mathbf{5\times10^{-9}}$ & $\mathbf{3\times10^{-9}}$ & 0.0814 & 0.0656 & $\mathbf{4\times10^{-9}}$ & $\mathbf{4\times10^{-9}}$ \\
    \midrule
    Shear layer & $\omega$ & 0.0193 & 0.0165 & $\mathbf{8\times10^{-9}}$ & $\mathbf{6\times10^{-9}}$ & 0.0373 & 0.0292 & $\mathbf{1\times10^{-8}}$ & $\mathbf{7\times10^{-9}}$ \\
     & $c$ & 0.0184 & 0.0164 &  &  & 0.0390 & 0.0355 &  &  \\
    \midrule
    Rayleigh-B\'enard & $\psi$ & 0.0161 & 0.0134 & $\mathbf{6\times10^{-9}}$ & $\mathbf{5\times10^{-9}}$ & 0.0339 & 0.0309 & $\mathbf{6\times10^{-9}}$ & $\mathbf{5\times10^{-9}}$ \\
     & $T$ & 0.0243 & 0.0214 &  &  & 0.0558 & 0.0535 &  &  \\
    \midrule
    Lid-driven cavity & $\psi$ & 0.0345 & 0.0233 & $\mathbf{7\times10^{-10}}$ & $\mathbf{7\times10^{-10}}$ & 0.0821 & 0.0536 & $\mathbf{1\times10^{-8}}$ & $\mathbf{2\times10^{-9}}$ \\
    \midrule
    Porous convection & $T$ & 0.1127 & 0.0825 & $\mathbf{2\times10^{-8}}$ & $\mathbf{1\times10^{-8}}$ & 0.2441 & 0.2097 & $\mathbf{1\times10^{-7}}$ & $\mathbf{7\times10^{-9}}$ \\
    \midrule
    Flow past a body & $\psi$ & 0.0215 & 0.0142 & $\mathbf{3\times10^{-5}}$ & $\mathbf{7\times10^{-6}}$ & 0.0171 & 0.0170 & $\mathbf{3\times10^{-5}}$ & $\mathbf{2\times10^{-5}}$ \\
    \bottomrule
  \end{tabular}%
  }
\end{table}

\begin{table}[H]
  \centering
  \caption{\textbf{Comparison with published models in 2D.} Relative $L^2$ error of the vorticity on the forced Navier-Stokes benchmark HeterNS at four viscosities, over the rollout from $t = 10$ to $t = 20$. Each published model is trained on this benchmark and given ten frames, whereas OLM receives five example solutions and is chained over four windows from the true state at $t = 10$. rOLM denotes OLM with the classical refinement. Below each problem are the reference setting (Ref) and our wider training range (Ours). No published model reports on the other 2D problems. The best value of each problem is in bold.}
  \label{tab:fm-2d}
  \footnotesize
  \begin{tabular}{lccccc}
    \toprule
    \textbf{Problem} & OLM & rOLM & Unisolver & ICON & MPP \\
    \midrule
    Navier-Stokes & 0.0588 & $\mathbf{2\times10^{-7}}$ & 0.0008 & 0.0029 & 0.0043 \\
    \quad Ref: &  &  &  &  &  \\
    \quad $\nu=10^{-3}$ &  &  &  &  &  \\
    \quad $A=0.1$, $k_f=1$ &  &  &  &  &  \\
    \quad Ours: &  &  &  &  &  \\
    \quad $\nu\in[1.5,10]\times10^{-4}$ &  &  &  &  &  \\
    \quad $A\in[0.05,0.2]$ &  &  &  &  &  \\
    \quad $k_f\in\{1,2\}$ &  &  &  &  &  \\
    \midrule
    Navier-Stokes & 0.0575 & $\mathbf{1\times10^{-7}}$ & 0.0096 & 0.0110 & 0.0236 \\
    \quad Ref: &  &  &  &  &  \\
    \quad $\nu=8\times10^{-4}$ &  &  &  &  &  \\
    \quad $A=0.1$, $k_f=1$ &  &  &  &  &  \\
    \midrule
    Navier-Stokes & 0.0733 & $\mathbf{2\times10^{-7}}$ & 0.0015 & 0.0054 & 0.0098 \\
    \quad Ref: &  &  &  &  &  \\
    \quad $\nu=5\times10^{-4}$ &  &  &  &  &  \\
    \quad $A=0.1$, $k_f=1$ &  &  &  &  &  \\
    \midrule
    Navier-Stokes & 0.1366 & $\mathbf{2\times10^{-7}}$ & 0.0066 & 0.0246 & 0.0387 \\
    \quad Ref: &  &  &  &  &  \\
    \quad $\nu=3\times10^{-4}$ &  &  &  &  &  \\
    \quad $A=0.1$, $k_f=1$ &  &  &  &  &  \\
    \bottomrule
  \end{tabular}
\end{table}

\begin{table}[H]
  \centering
  \caption{\textbf{In-context errors on the 3D problems.} Mean and median relative $L^2$ error of the velocity (of the scalar for advection-diffusion) for OLM and for OLM with the classical refinement (rOLM), over the 20 test queries of each problem and split, each given by five example solutions. In distribution, all coefficients lie in their training range, whereas out of distribution one coefficient lies outside it, or for Navier-Stokes the viscosity and the forcing together (\ref{app:problems}). The lower error of each statistic is in bold.}
  \label{tab:olm-3d}
  \footnotesize
  \setlength{\tabcolsep}{5pt}
  \resizebox{\textwidth}{!}{%
  \begin{tabular}{lcccccccc}
    \toprule
     & \multicolumn{4}{c}{In distribution} & \multicolumn{4}{c}{Out of distribution} \\
    \cmidrule(lr){2-5}\cmidrule(lr){6-9}
     & \multicolumn{2}{c}{OLM} & \multicolumn{2}{c}{rOLM} & \multicolumn{2}{c}{OLM} & \multicolumn{2}{c}{rOLM} \\
    \cmidrule(lr){2-3}\cmidrule(lr){4-5}\cmidrule(lr){6-7}\cmidrule(lr){8-9}
    \textbf{Problem} & mean & median & mean & median & mean & median & mean & median \\
    \midrule
    Burgers & 0.0561 & 0.0370 & $\mathbf{3\times10^{-7}}$ & $\mathbf{4\times10^{-8}}$ & 0.0703 & 0.0526 & $\mathbf{8\times10^{-7}}$ & $\mathbf{6\times10^{-8}}$ \\
    Advection-diffusion & 0.0518 & 0.0404 & $\mathbf{8\times10^{-7}}$ & $\mathbf{1\times10^{-7}}$ & 0.0755 & 0.0620 & $\mathbf{2\times10^{-6}}$ & $\mathbf{5\times10^{-7}}$ \\
    Navier-Stokes & 0.0488 & 0.0468 & $\mathbf{1\times10^{-7}}$ & $\mathbf{1\times10^{-8}}$ & 0.0397 & 0.0347 & $\mathbf{7\times10^{-7}}$ & $\mathbf{5\times10^{-8}}$ \\
    Rayleigh-B\'enard (high) & 0.0523 & 0.0497 & $\mathbf{8\times10^{-7}}$ & $\mathbf{3\times10^{-7}}$ & 0.0928 & 0.0705 & $\mathbf{2\times10^{-6}}$ & $\mathbf{4\times10^{-7}}$ \\
    Rayleigh-B\'enard (low) & 0.0311 & 0.0268 & $\mathbf{1\times10^{-8}}$ & $\mathbf{7\times10^{-9}}$ & 0.1292 & 0.1367 & $\mathbf{5\times10^{-8}}$ & $\mathbf{2\times10^{-8}}$ \\
    \bottomrule
  \end{tabular}%
  }
\end{table}

\begin{table}[H]
  \centering
  \caption{\textbf{Comparison with published models in 3D.} Relative error of the velocity on the unforced 3D Burgers case of APEBench ($\nu = 1/64$), as the geometric mean over the first 100 steps. Each published model is trained on this case alone, whereas OLM receives five example solutions and is chained over eight windows, on 30 runs of this case generated with our solver. rOLM denotes OLM with the classical refinement. Below the problem are the reference setting (Ref) and our wider training range (Ours). No published model reports on the other 3D problems. The best value is in bold.}
  \label{tab:fm-3d}
  \footnotesize
  \begin{tabular}{lccccc}
    \toprule
    \textbf{Problem} & OLM & rOLM & ResNet & U-Net & FNO \\
    \midrule
    Burgers & 0.201 & $\mathbf{4\times10^{-8}}$ & 0.146 & 0.215 & 0.287 \\
    \quad Ref: &  &  &  &  &  \\
    \quad $\nu=1/64$, $A_f=0$ &  &  &  &  &  \\
    \quad Ours: &  &  &  &  &  \\
    \quad $\nu\in[0.012,0.05]$ &  &  &  &  &  \\
    \quad $A_f\in\{0\}\cup[0.1,0.5]$ &  &  &  &  &  \\
    \bottomrule
  \end{tabular}
\end{table}

\subsection{Text-to-PDE}
\label{app:results-text}

\begin{figure}[H]
  \centering
  \includegraphics[width=\textwidth]{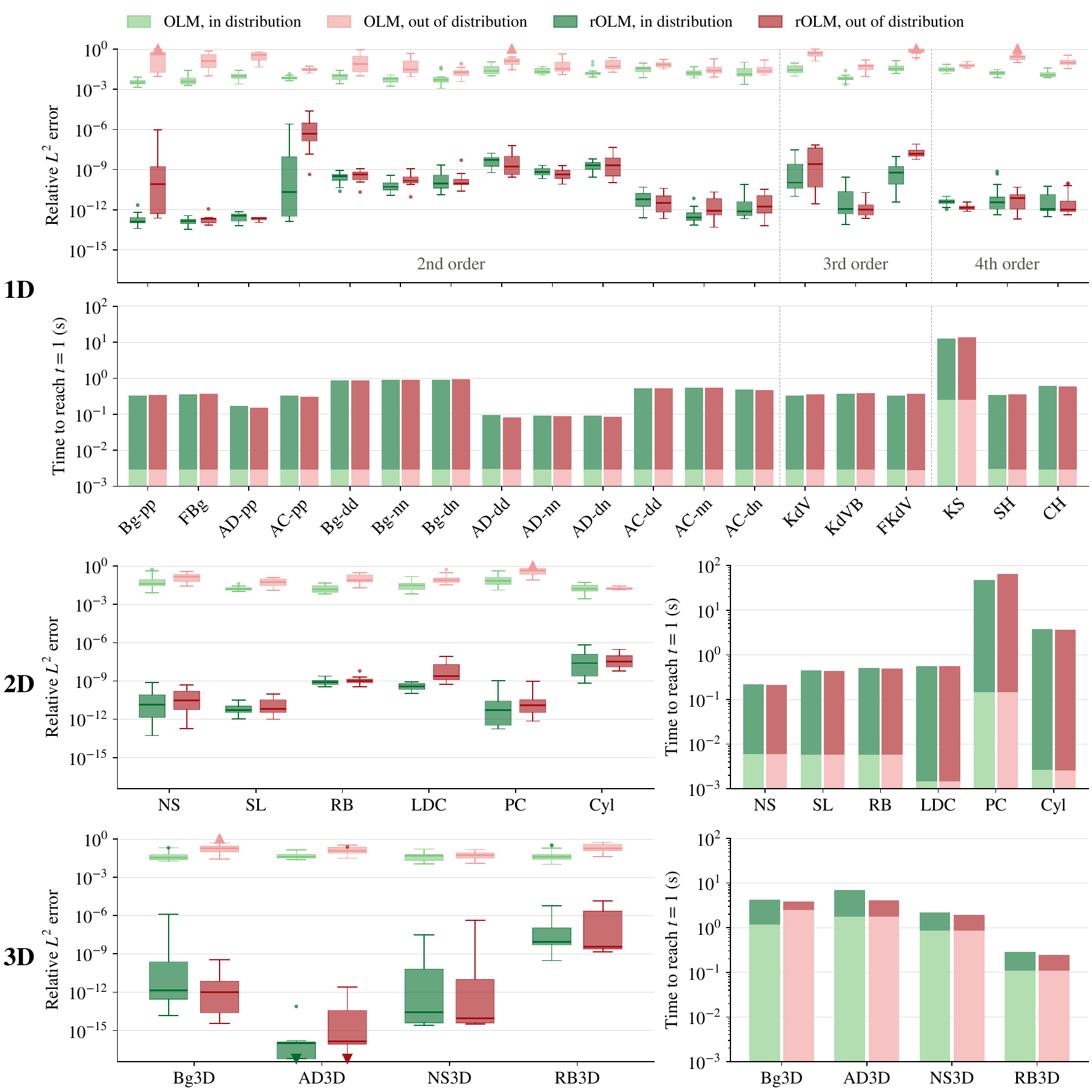}
  \caption{\textbf{Error and time of prediction from written statements for every family.} Relative $L^2$ error (box plots) and time to reach $t = 1$ (bars) for the 19 1D, six 2D and four 3D families, with 20 statements in distribution and 20 out of distribution per family. Rayleigh-B\'enard convection in 3D is tested twice, at low and high Rayleigh number. Out-of-distribution problems are written with held-out wordings. The bars are stacked, so their top gives the total time of OLM with the classical refinement (rOLM). The median error of OLM grows from 1.3\% in 1D to 4.1\% in 3D in distribution, and from 7.1\% to 12\% out of distribution, whereas rOLM lowers it to between $10^{-11}$ and $10^{-6}$ in seconds. The family abbreviations are defined in \ref{app:problems}.}
  \label{fig:summary-text}
\end{figure}

Figure~\ref{fig:summary-text} gives the error and the time of OLM and rOLM from text for every problem.

\subsection{Data-to-PDE}
\label{app:results-data-to-pde}

\begin{figure}[H]
  \centering
  \includegraphics[width=0.92\textwidth]{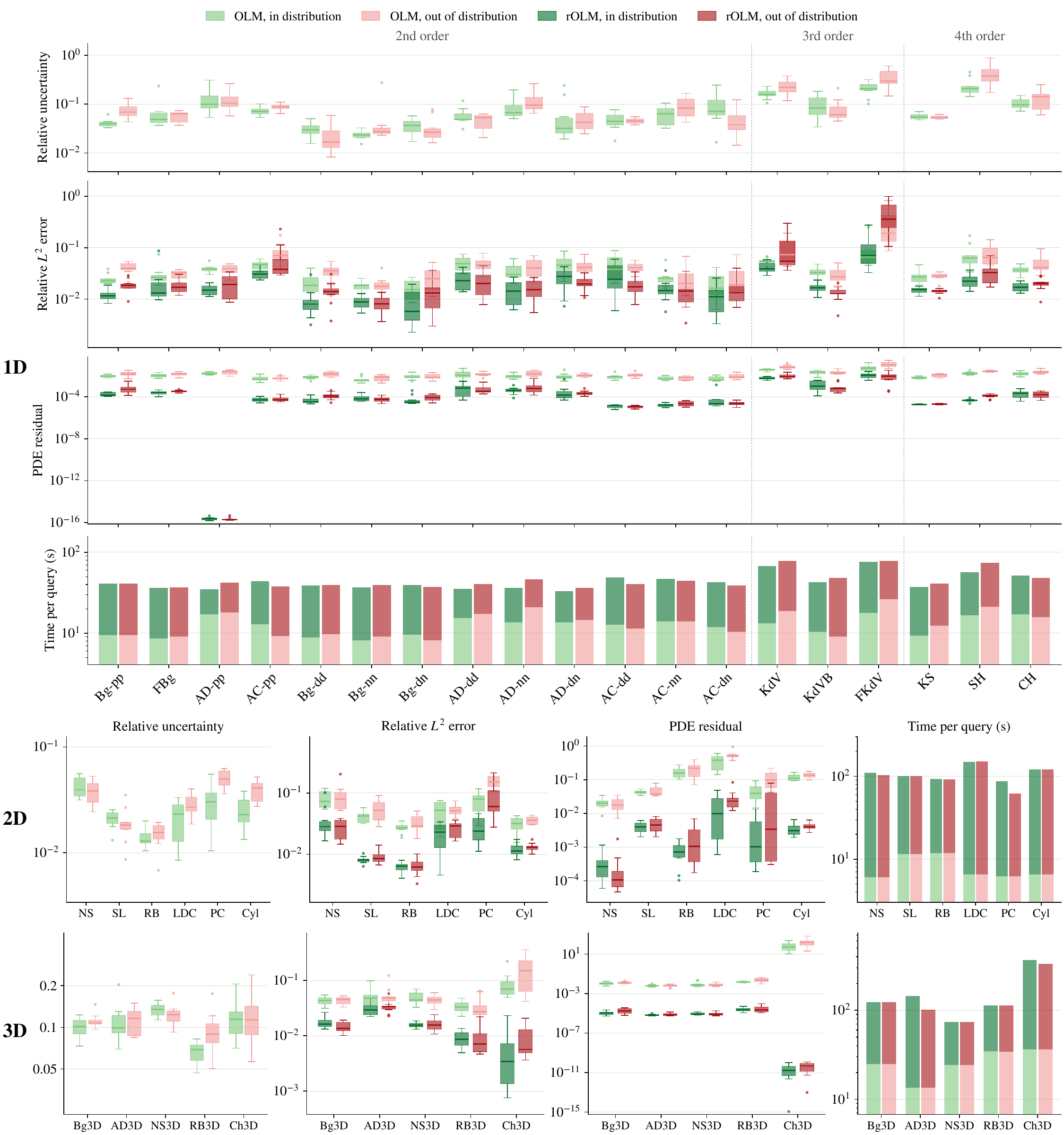}
  \caption{\textbf{Accuracy, consistency and cost of prediction from sparse, noisy measurements for every family.} Relative uncertainty of OLM, relative $L^2$ error of the measured field, residual of the governing equation and time per query, in rows for 1D and in columns for 2D and 3D, with every problem measured at 5\% of the points with 5\% noise. The uncertainty is the spread of the draws of OLM. The bars are stacked, so their top gives the total time of OLM with the classical refinement (rOLM). The median error of OLM is 3 to 4\% in distribution and 4 to 5\% out of distribution, and rOLM lowers it to 1.2 to 1.7\% while reducing the residual of the equation. OLM returns its estimate in less than a minute, and the refinement takes a median of less than two minutes. The family abbreviations are defined in \ref{app:problems}.}
  \label{fig:inverse}
\end{figure}

\begin{figure}[H]
  \centering
  \includegraphics[width=\textwidth]{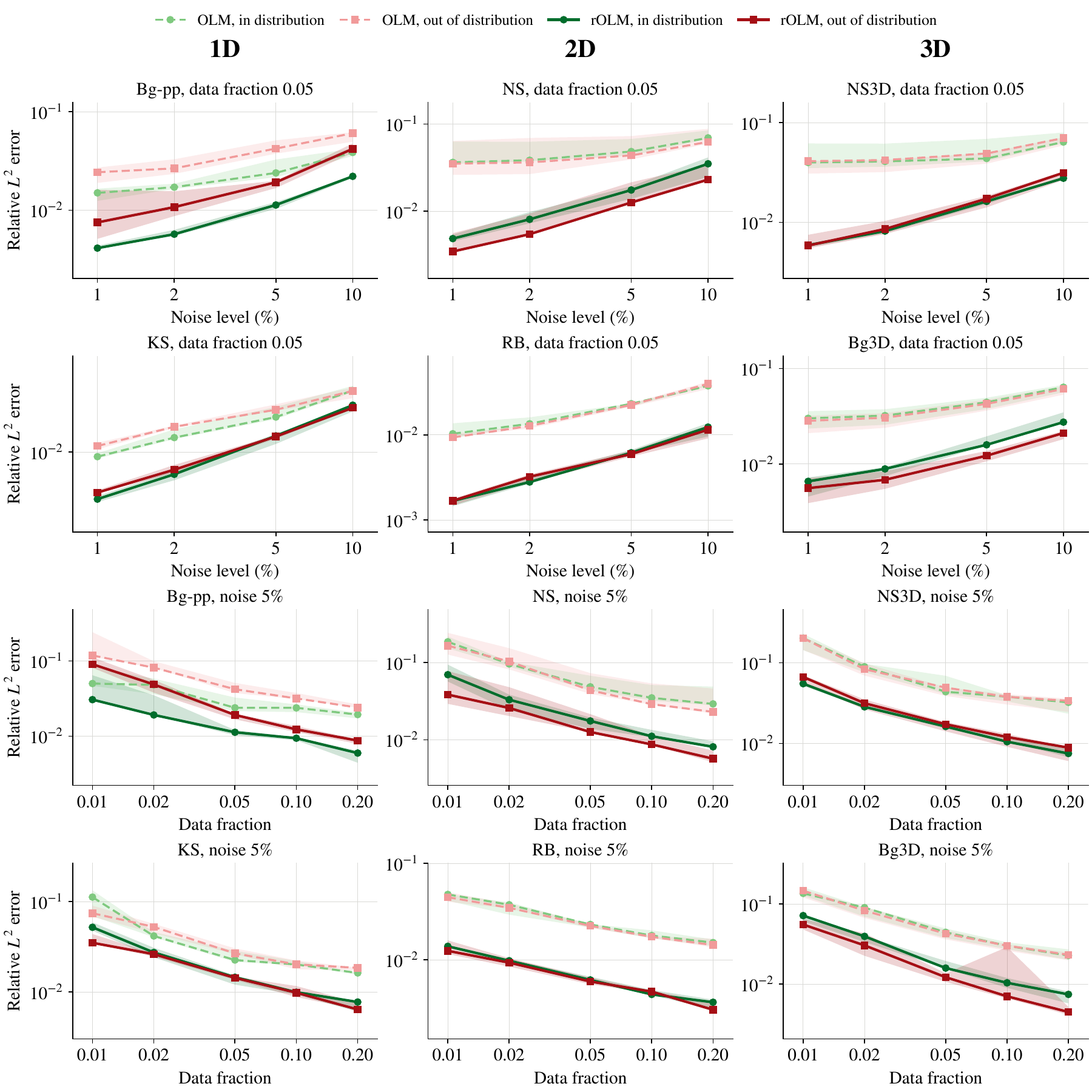}
  \caption{\textbf{Error of prediction from measurements against the noise level and the amount of data.} Relative $L^2$ error of OLM and of OLM with the classical refinement (rOLM) for two problems per dimension: Burgers (Bg-pp) and Kuramoto-Sivashinsky (KS) in 1D, Navier-Stokes (NS) and Rayleigh-B\'enard (RB) in 2D, and Navier-Stokes (NS3D) and Burgers (Bg3D) in 3D. In the top two rows, the noise level varies from 1\% to 10\% with 5\% of the points measured. In the bottom two rows, the fraction of measured points varies from 1\% to 20\% with 5\% noise. The error grows with the noise and falls with more data, and rOLM lowers the error of OLM in every setting.}
  \label{fig:sweep}
\end{figure}

\subsection{Hidden fields}
\label{app:results-hidden}

\begin{figure}[H]
  \centering
  \includegraphics[width=\textwidth]{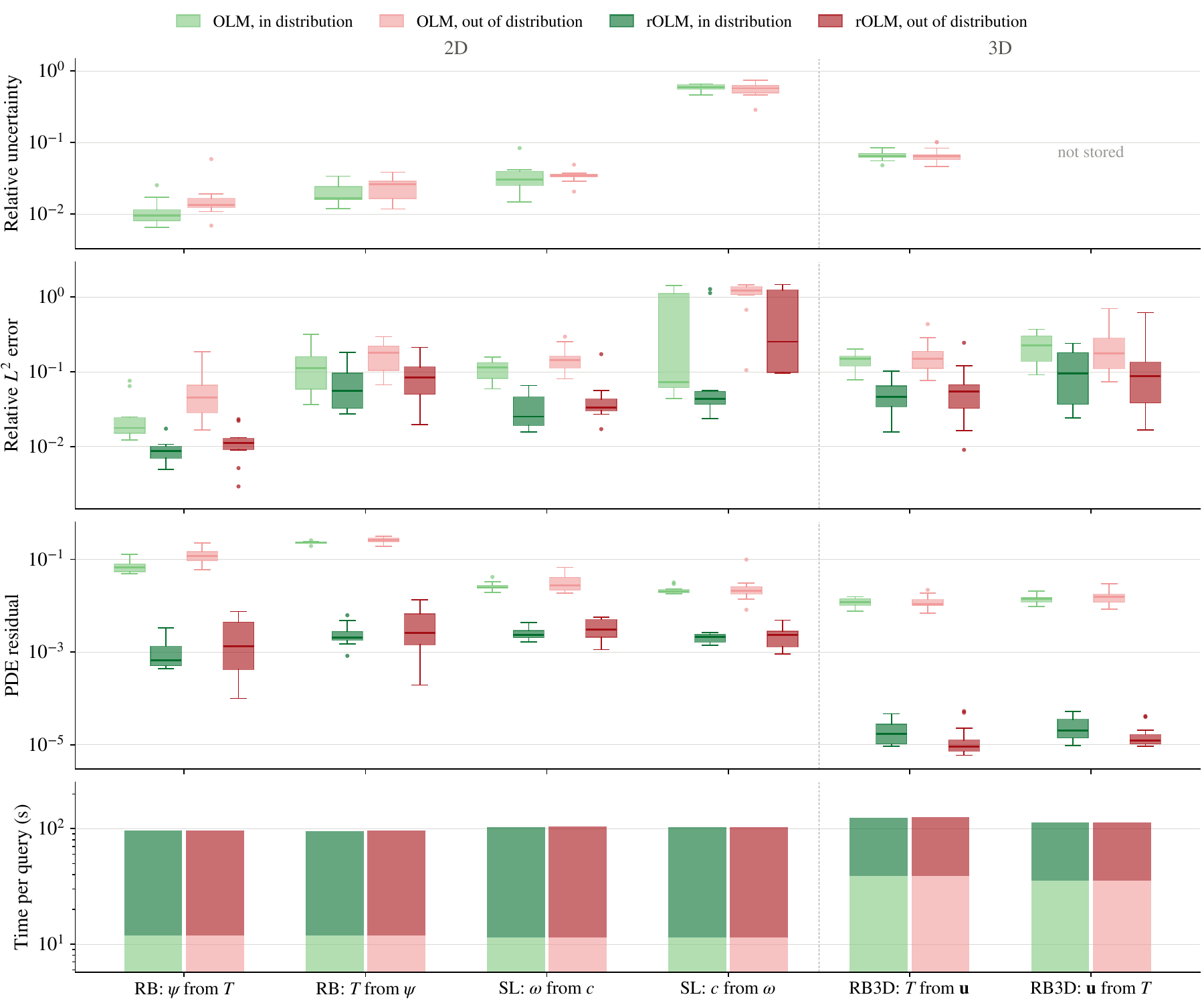}
  \caption{\textbf{Accuracy, consistency and cost of recovering unmeasured fields.} Relative uncertainty of OLM, relative $L^2$ error of the unmeasured field, residual of the governing equation and time per query, for both directions of each coupling: the stream function $\psi$ and the temperature $T$ of Rayleigh-B\'enard convection (RB), the vorticity $\omega$ and the tracer $c$ of the shear layer (SL), and the temperature and the velocity $\mathbf{u}$ of 3D Rayleigh-B\'enard convection (RB3D). One field is measured at 20\% of the points with 5\% noise. The bars are stacked, so their top gives the total time of OLM with the classical refinement (rOLM). rOLM lowers the error of the unmeasured field to medians between 0.9 and 9.5\%. The exception is the tracer recovered from the vorticity out of distribution, since the vorticity does not determine it. There, the uncertainty of OLM is also about ten times larger.}
  \label{fig:hidden-box}
\end{figure}

Figure~\ref{fig:hidden-box} reports the hidden fields over all test queries, with one field measured at 20\% of the
points with 5\% noise. In both directions of each coupling, the classical refinement lowers the error of the hidden
field, to medians between 0.9 and 9.5\%. The exception is the tracer of the shear layer recovered from its vorticity
out of distribution, where the error stays at 27\% because the vorticity does not determine the tracer. In this
coupling, the spread of the samples of OLM is also about ten times larger than in the others, so the uncertainty
marks the vorticity as a weak constraint on the tracer.

\section{In-context model}
\label{app:in-context-model}

\begin{figure}[H]
  \centering
  \includegraphics[width=0.75\textwidth]{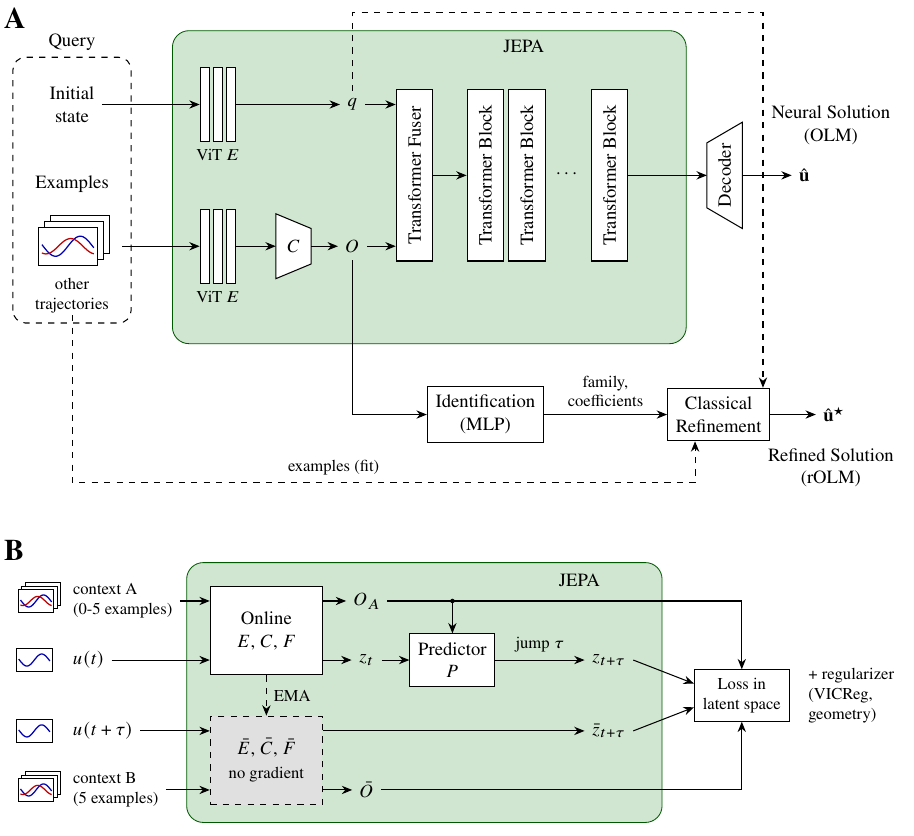}
  \caption{\textbf{In-context model.} (\textbf{A}) Inference: the shared encoder $E$ reads the examples and the query state,
  and the context encoder $C$ returns the operator latent $O$. The model returns the neural solution (OLM), and the
  identification network starts the classical refinement (rOLM). (\textbf{B}) Training: the prediction from the online
  context $A$ is compared in latent space with the moving-average target from context $B$, without labels.}
  \label{fig:ic-arch}
\end{figure}

In the in-context setting, the description $\mathcal{X}$ of \eqref{eq:methods-map} is a set of $K$ examples of
the operator,
\begin{equation}
  \begin{gathered}
  X^j = \big(\hat{\mathbf{u}}^j(t_j), \hat{\mathbf{u}}^j(t_j + \delta_1), \dots, \hat{\mathbf{u}}^j(t_j + \delta_m)\big), \qquad j = 1, \dots, K, \\
  u^j(t + \tau) = \mathcal{G}^{c}\big(u^j(t), \tau; p, w\big),
  \end{gathered}
  \label{eq:ic-examples}
\end{equation}
where $\hat{\mathbf{u}}^j(t)$ are the coefficients of the projection $\Pi_N u^j(t)$ in \eqref{eq:methods-proj}, with $u^j$ another trajectory of the same operator, started from its own initial state, $t_j$ the time of its
first frame and $\delta_1, \dots, \delta_m$ the offsets of its other frames, which Table~\ref{tab:ic-arch} gives in
each dimension. The query is the coefficients $\hat{\mathbf{u}}_q(t)$ of the projected state $\Pi_N u_q(t)$ of a new trajectory of the operator, together with its boundary data
$w$, and the goal is the prediction of \eqref{eq:methods-task}. Notice that one representation model per dimension serves all the
problems of that dimension without being given $c$ or $p$, so the examples carry the whole equation, while the query
carries only its state and boundary data. \ref{app:ic-network} describes the representation model, \ref{app:refinement} the
refinement and \ref{app:ic-details} the implementation details, including the training.

\subsection{Representation model}
\label{app:ic-network}

The representation model is built from the maps of Table~\ref{tab:ic-components}, and one encoder $E$ is shared by the examples
and the query.

\begin{table}[H]
  \centering
  \caption{\textbf{Components of the in-context model.} The sizes in each dimension are given in Table~\ref{tab:ic-arch}.}
  \label{tab:ic-components}
  \footnotesize
  \begin{tabular}{@{}llll@{}}
    \toprule
    \textbf{Map} & \textbf{Takes} & \textbf{Gives} & \textbf{What it is} \\
    \midrule
    $E$ & coefficients $\hat{\mathbf{u}}$ of a frame & tokens, one per patch & ViT, shared by the query and the examples \\
    $C$ & the encoded examples & operator latent $O$ & per-example transformer, then set transformer \\
    $F$ & $O$ and $q$ & latent state $z_t$ & transformer with cross-attention to $O$ \\
    $P$ & $z_t$, $\tau$ and $O$ & latent state $z_{t+\tau}$ & transformer with cross-attention to $O$, reads $\tau$ \\
    $D$ & $z_t$ and $O$ & coefficients $\hat{\mathbf{u}}(t)$ & transformer with cross-attention to $O$ \\
    $\Psi$ & $O$ & $s_c$ and $p_{\theta,c}$ & identification network (\ref{app:inverse}) \\
    \bottomrule
  \end{tabular}
\end{table}

The maps compose as in \eqref{eq:methods-context} to \eqref{eq:methods-decode}. The context encoder $C$ turns the
encoded examples into the operator latent $O$, the fuser $F$ combines $O$ with the encoded query state, and the
predictor $P$ advances the latent state, approximating $\mathcal{G}^{c}$ of
\eqref{eq:methods-operator}. The decoder $D$ returns the coefficients, and the frames decoded at the times
$t + n\Delta t$ form the neural solution $\hat{\mathbf{u}}$ (OLM).

At inference, the model does not apply \eqref{eq:methods-jump} once per frame. Instead, every frame of a span is one
jump from the latent state at the start $s$ of its span,
\begin{equation}
  z_{t + n\Delta t} = P\big(z_s, t + n\Delta t - s; O\big), \qquad s < t + n\Delta t \le s',
  \label{eq:ic-predict}
\end{equation}
where $s'$ is the end of the span, and the first span starts at the time $t$ of the query state. The latent state at
$s'$ starts the next span, so the whole trajectory takes a few chained evaluations of $P$.

The classical refinement (\ref{app:refinement}) needs the problem $c$ and its coefficients $p$, which $O$ does not
give explicitly. The identification network $\Psi$ reads them from $O$,
\begin{equation}
  s_c = \operatorname{softmax}_c\big(\ell(O)\big), \qquad p_{\theta,c} = r_c(O),
  \label{eq:ic-identify}
\end{equation}
where $s_c$ is the score of problem $c$, $p_{\theta,c}$ its coefficients, and $\ell$ and $r_c$ the outputs of $\Psi$.
The network $\Psi$ is the identification network of \ref{app:inverse}, trained as given in
\ref{app:ic-details-training}.

\subsection{Classical refinement}
\label{app:refinement}

rOLM replaces the rollout of the representation model by one run of the classical solver of the identified problem, with
coefficients fitted to the in-context examples. In 1D, for one test operator, the examples are $K = 5$ runs
$\hat{\mathbf{u}}^j$, $j = 1, \dots, K$, each stored by its coefficients at frames $0, 1, \dots, 50$, and the
representation model sees the pairs $(\hat{\mathbf{u}}^j_{n_j}, \hat{\mathbf{u}}^j_{n_j+5})$ from start frames $n_j$. From these pairs, $\Psi$ returns the scores $s_c$ and the
coefficients $p_{\theta,c}$ of \eqref{eq:ic-identify}. Let
$\mathcal{S}^c_h(\hat{\mathbf{u}}; p)$ be the classical solver of problem $c$ with coefficients $p$, run from $\hat{\mathbf{u}}$ over $h$ frames. The
misfit of $(c, p)$ over a span of $h$ frames from the start frames $a = (a_1, \dots, a_K)$ is
\begin{equation}
  M_h(c, p; a) = \frac{\sum_{j=1}^{K} \| \mathcal{S}^c_h(\hat{\mathbf{u}}^j_{a_j}; p) - \hat{\mathbf{u}}^j_{a_j+h} \|^2}{\sum_{j=1}^{K} \| \hat{\mathbf{u}}^j_{a_j+h} \|^2},
  \label{eq:misfit}
\end{equation}
with the norms of the fields \eqref{eq:methods-proj} evaluated on 256 equispaced points. We write $M_{50}(c, p) = M_{50}(c, p; 0)$ for the misfit from
frame 0 to frame 50 of every example run. A fit $\mathcal{F}(c, p_0, h, a)$ minimizes $M_h(c, \cdot; a)$ over
the logarithms of the magnitudes of the coefficients that vary in problem $c$, starting from $p_0$: four steps of
compass search~\cite{kolda2003optimization} (the coordinate steps evaluated at once and the best kept, the step
halved when none lowers the misfit), then eight iterations of damped least squares~\cite{levenberg1944method},
with the diagonal of $J^\top J$ multiplied by $1+\lambda$, a forward-difference Jacobian and four trial values of
$\lambda$ per iteration, a step accepted only if it lowers the misfit. Without the compass search we write
$\mathcal{F}_{\mathrm{LM}}$.

The first fit uses only the pairs the representation model sees (short span, $h = 5$). It is accepted when it reproduces
the full example runs, $\sqrt{M_{50}} < \kappa$ with $\kappa = 10^{-5}$; otherwise Algorithm~\ref{alg:refinement}
tries, in order, a fit over the full span, a fit over a growing span, and the next problems in the ranking of $\Psi$. Operators that pass the first check keep the first fit unchanged.

\begin{algorithm}[!ht]
  \caption{In-context refinement of one operator.}
  \label{alg:refinement}
  \begin{algorithmic}[1]
    \Require example runs $\hat{\mathbf{u}}^j$, start frames $n_j$; scores $s_c$ and coefficients $p_{\theta,c}$ from $\Psi$;
      gate $\kappa = 10^{-5}$
    \State $\mathcal{P} \gets$ the three highest-scored problems with the boundary conditions of the examples, in order of $s_c$
    \State $(c^\star, p^\star) \gets$ none, \ $M^\star \gets \infty$
    \For{$c \in \mathcal{P}$}
      \State $p \gets \mathcal{F}(c, p_{\theta,c}, 5, n)$ \Comment{short fit, the pairs of the representation model}
      \State \textbf{if} $M_{50}(c, p) < M^\star$ \textbf{then} $(c^\star, p^\star, M^\star) \gets (c, p, M_{50}(c, p))$
      \State \textbf{if} $\sqrt{M^\star} < \kappa$ \textbf{then} \textbf{break}
      \State $q \gets \mathcal{F}(c, p_{\theta,c}, 50, 0)$ \Comment{long fit, frames 0 to 50}
      \State \textbf{if} $M_{50}(c, q) < M^\star$ \textbf{then} $(c^\star, p^\star, M^\star) \gets (c, q, M_{50}(c, q))$
      \State \textbf{if} $\sqrt{M^\star} < \kappa$ \textbf{then} \textbf{break}
      \For{$h = 5, 10, 20, 50$} \Comment{growing span, from the short fit}
        \State $p \gets \mathcal{F}_{\mathrm{LM}}(c, p, h, 0)$
      \EndFor
      \State \textbf{if} $M_{50}(c, p) < M^\star$ \textbf{then} $(c^\star, p^\star, M^\star) \gets (c, p, M_{50}(c, p))$
      \State \textbf{if} $\sqrt{M^\star} < \kappa$ \textbf{then} \textbf{break}
    \EndFor
    \State \Return $(c^\star, p^\star)$; every query $\hat{\mathbf{u}}_q(t)$ is then predicted by one solver run $\mathcal{S}^{c^\star}_{h}(\hat{\mathbf{u}}_q(t); p^\star)$
      over the whole horizon
  \end{algorithmic}
\end{algorithm}

For a problem whose coefficients are all fixed, the fits are skipped and $p = p_{\theta,c}$. The three steps
address three failure modes of the short fit. The long fit removes the near-degeneracy of coefficients that
the five pairs cannot separate, as $\varepsilon^2$ and $\lambda$ in periodic Allen-Cahn. The growing span
follows the phase of dispersive problems (KdV, fractional KdV), whose misfit over 50 frames has many local
minima, from the short-span solution outward. The next problems in the ranking recover the operators where
$\Psi$ reads the wrong problem; the true problem is second or third in the ranking in all such cases of
the 1D benchmark. Of the 760 test queries of the 1D benchmark, 698 pass the gate with the first fit and are
unchanged; 62 are refitted, of which 48 then pass; 14 stay above the gate, eight of fractional KdV and five of
Allen-Cahn out of distribution, and one of Allen-Cahn in distribution. The check over 50 frames takes 0.4~s per operator and a refit 13.5~s on average (one NVIDIA L40S).

In 2D and 3D, Algorithm~\ref{alg:refinement} runs unchanged on the coefficients of the frames of the examples that the representation model sees. The
candidate problems of its first line are those whose fields and geometry match the examples. In 2D, the short fit uses
four of the five examples and keeps the fitted coefficients only if they lower the misfit on the fifth, which is held
out.

\subsection{Implementation details}
\label{app:ic-details}

This subsection gives the internal structure of the maps of Table~\ref{tab:ic-components} and the training of the
representation model.

\subsubsection{Architecture}
\label{app:ic-details-architecture}

The encoder $E$ normalizes the coefficients $\hat{\mathbf{u}}$ of every frame by its root mean square
$\|\hat{\mathbf{u}}\|$, keeps $\log\|\hat{\mathbf{u}}\|$ as an input, and
applies ViT blocks $T_E$ to its patches. The context encoder $C$ first reads the frames of each
example $X^j$ together with their differences, and then combines the examples,
\begin{equation}
  \begin{aligned}
    E(\hat{\mathbf{u}}) &= T_E\big(\hat{\mathbf{u}} / \|\hat{\mathbf{u}}\|, \log\|\hat{\mathbf{u}}\|\big), \\
    e^j &= \Gamma_1\Big(T_1\big(Z^j_0, \dots, Z^j_m, Z^j_1 - Z^j_0, \dots, Z^j_m - Z^j_0\big)\Big), \\
    O &= \Gamma_2\Big(T_2\big(\nu, e^1, \dots, e^K\big)\Big),
  \end{aligned}
  \label{eq:ic-encoders}
\end{equation}
where $Z^j_i = E\big(\hat{\mathbf{u}}^j(t_j + \delta_i)\big)$ with $\delta_0 = 0$, $T_1$ and $T_2$ are transformer blocks, $\Gamma_1$ and $\Gamma_2$ attention pooling onto learned
queries, and $\nu$ a learned null token. No example index enters \eqref{eq:ic-encoders}, so $O$ is invariant to the
order of the examples, and the null token $\nu$ defines $O$ for any $K$, including $K = 0$.

The latent state $z_t = (S_t, G_t, a_t)$ holds one token per patch $S_t$, a few global tokens $G_t$ and the log
amplitude $a_t$. The fuser, the predictor and the decoder are
\begin{equation}
  \begin{aligned}
    z_t &= \Big(T_F\big(q, G; O, w\big), \log\|\hat{\mathbf{u}}_q(t)\|\Big), \\
    z_{t+\tau} &= z_t + g(\tau) T_P\big(z_t, \gamma(\tau); O, w\big), \qquad g(\tau) = 1 - e^{-\tau/\tau_0}, \\
    \hat{\mathbf{u}}(t) &= \mathcal{A}\big(e^{a_t} T_D(z_t; O, w)\big),
  \end{aligned}
  \label{eq:ic-latent}
\end{equation}
where $T_F$, $T_P$ and $T_D$ are transformer blocks that cross-attend to $O$ and to the wall values $w$, $G$ are
learned global tokens, $\gamma$ is a Fourier embedding of $\tau$, and $\mathcal{A}$ is the analysis of the basis of
\eqref{eq:methods-representation}. The factor $g$ satisfies $g(0) = 0$, so a jump of zero length returns $z_t$. Since the
decoder returns coefficients of the basis through $\mathcal{A}$, every decoded field satisfies the boundary conditions
by \eqref{eq:methods-representation}. Table~\ref{tab:ic-arch} lists the sizes and the spans of \eqref{eq:ic-predict}
in each dimension.

\subsubsection{Training}
\label{app:ic-details-training}

The representation model is trained as a JEPA~\cite{lecun2022path,assran2023self}, that is, it predicts the latent state of a later frame and
compares it with a target latent state rather than with the frame (Figure~\ref{fig:ic-arch}B). For one training
operator, the examples from the trajectories other than the query trajectory $\hat{\mathbf{u}}$ are split into two disjoint
sets, the online context $A$ and the target context $B$. From the coefficients $\hat{\mathbf{u}}(t)$, the online and the target components give
\begin{align}
  O_A &= C\big[E(A)\big], \notag \\
  z^{(0)} &= F\big[O_A, E\big(\hat{\mathbf{u}}(t) + \sigma \|\hat{\mathbf{u}}(t)\| \xi\big)\big], \notag \\
  z^{(k)} &= P\big(z^{(k-1)}, \tau_k; O_A\big), \notag \\
  \bar O &= \bar C\big[\bar E(B)\big], \qquad \bar z_t = \bar F\big[\bar O, \bar E(\hat{\mathbf{u}}(t))\big],
  \label{eq:ic-target}
\end{align}
where $\bar E$, $\bar C$ and $\bar F$ have weights that are a moving average of those of $E$, $C$ and $F$ and receive
no gradient, $\xi$ is white noise of unit root mean square, $\sigma$ a random amplitude drawn for each sample, and
$t_k = t_{k-1} + \tau_k$ with $t_0 = t$. The targets $\bar z_t$ use the frames without noise. The jumps $\tau_k$ are multiples of the time between
stored frames, since the targets are stored frames.

The loss compares the prediction after $k$ jumps with the target at the reached time,
\begin{equation}
  \mathcal{L} = \sum_{k} d\big(z^{(k)}, \bar z_{t_k}\big) + \big\|O_A - \bar O\big\| + \mu \mathcal{L}_{\mathrm{gen}} + \mathcal{R},
  \label{eq:ic-loss}
\end{equation}
where the distance $d$ between latent states, the consistency term $\mathcal{L}_{\mathrm{gen}}$ and the regularizer
$\mathcal{R}$ are
\begin{equation}
  \begin{aligned}
    d\big(z, \bar z\big)^2 &= \|S - \bar S\|^2 + \|G - \bar G\|^2 + (a - \bar a)^2, \\
    \mathcal{R} &= \mathcal{L}_{\mathrm{geo}} + \mathcal{L}_{\mathrm{var}}(O_A) + \lambda \mathcal{L}_{\mathrm{cov}}(O_A), \\
    \mathcal{L}_{\mathrm{geo}} &= \Big\langle \big(\log\|z_{t_i} - z_{t_l}\| - \log\|\tilde{\mathbf{u}}(t_i) - \tilde{\mathbf{u}}(t_l)\|\big)^2 \Big\rangle, \\
    \mathcal{L}_{\mathrm{gen}} &= \Big\langle \frac{\|\partial_\tau P(z, \tau; O) - V(P(z, \tau; O))\|^2}{\frac{1}{2}\big(\|\partial_\tau P(z, \tau; O)\|^2 + \|V(P(z, \tau; O))\|^2\big) + \epsilon} \Big\rangle,
  \end{aligned}
  \label{eq:ic-terms}
\end{equation}
where $\|\cdot\|$ is the root mean square over the tokens, $\tilde{\mathbf{u}} = \hat{\mathbf{u}} / \|\hat{\mathbf{u}}\|$, the mean $\langle\cdot\rangle$ runs
over pairs of latent states of the same operator in $\mathcal{L}_{\mathrm{geo}}$, and over true and predicted latent
states $z$ and jumps $\tau$ in $\mathcal{L}_{\mathrm{gen}}$, with $V$ of \eqref{eq:methods-gen} and $\epsilon$ a small
constant, and $\mathcal{L}_{\mathrm{var}}$ and $\mathcal{L}_{\mathrm{cov}}$ are
the variance and covariance terms of VICReg~\cite{bardes2022vicreg} over the batch.

\begin{algorithm}[!ht]
  \caption{Training of the in-context model.}
  \label{alg:ic-train}
  \begin{algorithmic}[1]
    \Require training operators of every problem; weights $\theta$ of $E$, $C$, $F$, $P$; moving average $\bar\theta$; rate $\beta$
    \Repeat
      \State draw the same number of operators of every problem~\cite{toscano2026variational}; for each, a query trajectory $\hat{\mathbf{u}}$ and two disjoint sets
        of examples from its other trajectories, $A$ with $0$ to $5$ examples and $B$ with $5$; times $t_0 = t$
        and jumps $\tau_k$, $t_k = t_{k-1} + \tau_k$
      \State $O_A, z^{(0)} \gets$ \eqref{eq:ic-target} \Comment{weights $\theta$}
      \State $\bar O, \bar z_{t_k} \gets$ \eqref{eq:ic-target} \Comment{weights $\bar\theta$, no gradient}
      \State $z^{(k)} \gets P(z^{(k-1)}, \tau_k; O_A)$
      \State $\theta \gets$ AdamW step on \eqref{eq:ic-loss}, \quad $\bar\theta \gets \beta\bar\theta + (1 - \beta)\theta$
      \State $D \gets$ AdamW step on the relative error of $D(\bar z_{t_k}; \bar O)$ against the coefficients of the true frame
    \Until{the time budget is spent}
  \end{algorithmic}
\end{algorithm}

The first term of \eqref{eq:ic-loss} trains $P$ to predict, and the second makes $O$ the same for any set of
examples of one operator. These two terms alone are minimized by one latent for every operator, and $\mathcal{R}$
prevents this collapse by keeping the distances between latent states equal to those between normalized frames
($\mathcal{L}_{\mathrm{geo}}$) and the entries of $O$ spread and decorrelated (the VICReg terms). The term
$\mathcal{L}_{\mathrm{gen}}$, whose derivatives in $\tau$ are taken by forward-mode differentiation, keeps the jumps
consistent with one evolution law in the latent space. The identification network $\Psi$ is trained afterwards on the
frozen $O$ of the training operators, with their family and coefficients as labels, and it is the only component
trained with labels. Algorithm~\ref{alg:ic-train} gives one training step, and Table~\ref{tab:ic-arch} the settings in
each dimension.

\begin{table}[H]
  \centering
  \caption{\textbf{In-context components in each dimension.} Width and heads refer to the attention layers;
  $\tau_0 = 0.05$ and $\lambda = 0.04$ in every dimension. In 3D
  the ninth token of $O$ carries the data imposed at every frame, the wall temperatures or the flow rate, and the
  decoder ends with a convolutional head. Operators per problem include
  the validation operators. (a) 400 for the porous convection and 250 for the flow past a body. (b) 130 for Rayleigh-B\'enard (low), 700 for
  Navier-Stokes and 600 for advection-diffusion.}
  \label{tab:ic-arch}
  \footnotesize
  \setlength{\tabcolsep}{4pt}
  \begin{tabular}{llccc}
    \toprule
    \textbf{Component} & \textbf{Setting} & 1D & 2D & 3D \\
    \midrule
    Examples & frames & $(n, n+5)$, $\delta_1 = 0.1$ & $(m, m+1, m+50)$ & $(m, m+1, m+50)$ \\
    Encoder $E$ & patch & 4 nodes & $8 \times 8$ nodes & $4 \times 4 \times 4$ nodes \\
     & tokens per frame & 64 & 256 & 216 to 288 \\
    Networks & width / heads & \multicolumn{3}{c}{256 / 8} \\
     & transformer blocks & \multicolumn{3}{c}{$E$ 4, $C$ 2 + 2, $F$ 3, $P$ 6, $D$ 3} \\
     & pooled / global tokens & \multicolumn{3}{c}{8 / 8} \\
    Operator latent $O$ & tokens $\times$ size & $8 \times 128$ & $8 \times 128$ & $9 \times 128$ \\
    Inference & spans of frames & two of 25 & five of 10 & two of 25 \\
    Training & operators per problem & 250 & 200 (a) & 200 (b) \\
    \bottomrule
  \end{tabular}
\end{table}

\section{Text-to-PDE}
\label{app:text-to-pde}

\begin{figure}[p]
  \centering
  \includegraphics[width=0.85\textwidth]{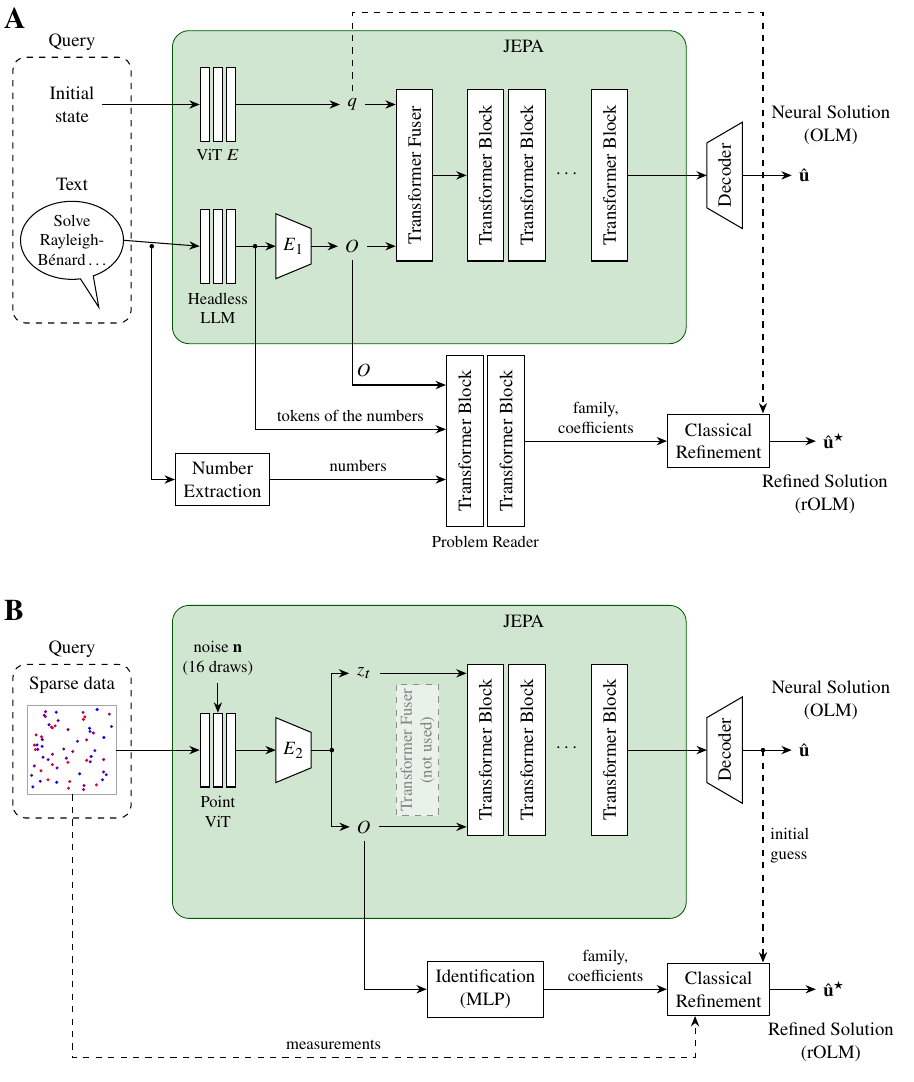}
  \caption{\textbf{Text-to-PDE and inverse problems.} (\textbf{A}) From a written statement, the headless LLM and the encoder $E_1$ give the operator latent $O$, and the initial state is encoded into the query $q$. The JEPA then returns the neural solution (OLM). The problem reader combines $O$ with the numbers of the statement and returns the family and the coefficients of the equation, which the classical refinement solves from the initial state to give the refined solution (rOLM). (\textbf{B}) From sparse, noisy measurements, the point vision transformer (ViT) and the encoder $E_2$ return both the operator latent $O$ and the latent state $z_t$, and each draw of the noise $\mathbf{n}$ gives one candidate. The identification network reads the family and the coefficients from $O$, and the classical refinement fits this equation to the measurements, starting from the neural solution.}
  \label{fig:arch}
\end{figure}

In the text-to-PDE setting, the in-context examples are replaced by a written statement of the problem. A query
therefore has two parts, the statement and the initial state (Figure~\ref{fig:arch}A). The statement gives the
governing equation, the domain and the value of every coefficient in words, while the initial state is given as
data. Both parts are mapped to the latent space of the frozen JEPA. In particular, the initial state is encoded as
in the in-context setting, which yields $q$. The statement is read by the first layers of a pretrained language
model (the headless LLM), and an attention encoder $E_1$ pools its token states into the operator latent $O$, which
a second head corrects (\ref{app:text-training}). Only
the low-rank adapters of the language model, $E_1$ and the second head are trained, and their targets come from the $O$ that the frozen
JEPA assigns to in-context examples of the same operator. Notice that the representation model is unchanged. Given $O$
and $q$, it returns the neural solution $\hat{\mathbf{u}}$ (OLM) exactly as it does when $O$ is obtained from examples.

The same statement also defines the problem solved by the classical refinement. To this end, a deterministic step
first lists every number written in the statement, together with its position in the text. A small transformer,
the problem reader, then receives $O$, the token states of the language model at each of these numbers and the
numbers themselves. It returns the family of the equation and, for every number, the coefficient it represents, if
any, and the coefficients of the solver are computed from these numbers. Under this formulation, the values of the
coefficients come from the text and are never regressed. The
classical solver of the identified family is then run from the initial state of the query with these
coefficients, which gives the refined solution $\hat{\mathbf{u}}^{\star}$ (rOLM). \ref{app:text-statements}
describes the statements, \ref{app:text-training} the training, \ref{app:text-testing} the test and
\ref{app:text-details} the implementation details.

\subsection{Statements}
\label{app:text-statements}

A statement $\mathcal{T}$ gives the governing equation, the domain, the boundary conditions and the value of every
coefficient. Each training pair draws a new statement of one of four kinds: the canonical
form, a mechanical rewording, a hand-written template or a template written by a large language model. The mechanical
rewordings vary the symbols and the names of the variables, the encoding (ASCII, Unicode or \LaTeX), the notation of
the derivatives, equivalent parameters, such as $\nu$ or $\mathrm{Re} = 1/\nu$, whether the values are written into
the equation or listed, the number format and the sentences around the equation. Held-out symbols, names, sentence
frames, digit counts and templates appear only in the test statements.

\subsection{Training}
\label{app:text-training}

The language model is trained on pairs $(\mathcal{T}, O^{\star})$, where $O^{\star}$ is the operator latent
\eqref{eq:methods-context} of the operator of $\mathcal{T}$, averaged over random sets of its examples. Part of the
pairs come from the training operators, and the rest from new coefficients drawn uniformly in the training range~\cite{toscano2026variational},
whose $O^{\star}$ is given by a kernel ridge regression fitted on the training operators of each family
(Table~\ref{tab:text-data}). The loss is
\begin{equation}
  \begin{aligned}
    \mathcal{L}_{\mathrm{text}} &= \bigg\| \frac{O - O^{\star}}{\operatorname{std}(O^{\star})} \bigg\|^2
      + \Big\langle \big\| \Upsilon_{jl} - \big(\sin \pi 2^l o_j, \cos \pi 2^l o_j\big) \big\|^2 \Big\rangle, \\
    O &= E_1\big[\mathcal{M}(\mathcal{T})\big], \quad \Upsilon = E_1'\big[\mathcal{M}(\mathcal{T})\big],
  \end{aligned}
  \label{eq:text-loss}
\end{equation}
where $\mathcal{M}(\mathcal{T})$ are the token states of the headless LLM, $E_1'$ is a second head of the same form as
$E_1$, $\operatorname{std}(O^{\star})$ is the standard deviation of $O^{\star}$ over the training operators, taken
entrywise, $o_j \in [-1, 1]$ is the $j$-th principal coordinate of $O^{\star}$, $j = 1, \dots, 32$, and the mean
$\langle\cdot\rangle$ runs over $j$ and the octaves $l = 0, \dots, 3$. At inference, $\Upsilon$ corrects the
coordinates of $O$ from the coarsest octave to the finest while $|\Upsilon_{jl}| > 1/2$.

The problem reader is trained with the cross-entropy of the family plus that of the role of every number, whose
labels come from the data generator. The reader receives $O$ standardized by $\operatorname{std}(O^{\star})$, with
Gaussian noise of standard deviation 0.1 and set to zero in 30\% of the samples, since the $O$ read from a statement
is not exact. At inference, the family is the most probable one, the numbers are assigned to its coefficients by a
linear assignment of the largest total log probability, and the coefficients are computed from these numbers, for
example by $\mathrm{Re} = 1/\nu$.

\subsection{Test}
\label{app:text-testing}

Each problem has 20 queries in distribution and 20 out of distribution, on the test operators of \ref{app:problems}.
Out of distribution, the statements use held-out wordings, so both the coefficients and the wording are new. A
statement is read right when the family is right and every coefficient is within a relative $10^{-4}$ of the value
written. The error is the relative $L^2$ error of the solution, averaged over the 50 frames and the fields, against a
reference in Float64 with the true family and coefficients (Table~\ref{tab:text-arch}). Times are taken after an
untimed call: OLM as one batched call of the representation model over the 20 queries, divided by 20, and rOLM as
that time plus one solver call per query. Reading the statements into $O$ adds about 10~ms per query in such a batch, or 39~ms when
a single one is read (one NVIDIA L40S).

\subsection{Implementation details}
\label{app:text-details}

The components are the same in every dimension, and Tables~\ref{tab:text-data} and~\ref{tab:text-arch} list the
data and the settings, and Table~\ref{tab:olm-size} the number of parameters. In
particular, the size of $O$ is fixed by the frozen JEPA of each dimension. In 1D and 2D, $O$ has eight tokens. In
3D, $O$ has a ninth token, which carries the values imposed on the solution at every frame, such as the wall
temperatures of Rayleigh-B\'enard convection, and the encoder $E_1$ returns it together with the other eight.
Similarly, the length allowed for a statement grows with the dimension, since a 3D statement describes more
directions and boundary conditions. Finally, the problem reader reads the token states of the language model at
two depths, an intermediate layer and the last retained layer. The intermediate layer is the tenth in 1D and 2D
and the eighth in 3D.

\begin{table}[H]
  \centering
  \caption{\textbf{Text-to-PDE data in each dimension.} A pair is one statement and its target $O^{\star}$.}
  \label{tab:text-data}
  \footnotesize
  \begin{tabular}{llccc}
    \toprule
    \textbf{Data} & \textbf{Setting} & 1D & 2D & 3D \\
    \midrule
    Language model & training operators & 4,560 & 1,365 & 1,932 \\
     & pairs from the training operators & $1.04 \times 10^{6}$ & $0.52 \times 10^{6}$ & $0.13 \times 10^{6}$ \\
     & pairs from the regression & $3.12 \times 10^{6}$ & $1.56 \times 10^{6}$ & $0.38 \times 10^{6}$ \\
    Problem reader & statements & 48,000 & 57,600 & 36,000 \\
    Test & queries per problem, in / out of distribution & \multicolumn{3}{c}{20 / 20} \\
     & wordings, in / out of distribution & \multicolumn{3}{c}{training / held out} \\
    \bottomrule
  \end{tabular}
\end{table}

\begin{table}[H]
  \centering
  \caption{\textbf{Text-to-PDE components and training in each dimension.} Width and heads refer to the attention
  layers. $k\times$: $k$ times the number of coefficients of the network per direction. For the lid-driven cavity,
  the reference at $4\times$ does not fit in the memory of one GPU, so it is computed at $2\times$ and rOLM at
  $1\times$.}
  \label{tab:text-arch}
  \footnotesize
  \begin{tabular}{llccc}
    \toprule
    \textbf{Component} & \textbf{Setting} & 1D & 2D & 3D \\
    \midrule
    Headless LLM & pretrained model & \multicolumn{3}{c}{Qwen3.5-0.8B} \\
     & layers kept & \multicolumn{3}{c}{first 16 of 24} \\
     & low-rank adapters, rank / scaling & \multicolumn{3}{c}{16 / 32, all linear layers} \\
     & statement length limit (tokens) & 384 & 640 & 768 \\
    Encoder $E_1$, head $E_1'$ & attention pooling, width / heads & \multicolumn{3}{c}{512 / 8} \\
    Operator latent $O$ & tokens $\times$ size & $8 \times 128$ & $8 \times 128$ & $9 \times 128$ \\
    Problem reader & transformer blocks & \multicolumn{3}{c}{3} \\
     & width / heads & \multicolumn{3}{c}{256 / 8} \\
     & LLM layers read at the numbers & 10, 16 & 10, 16 & 8, 16 \\
    \midrule
    \multicolumn{5}{l}{\textbf{Training}} \\
    Language model & optimizer, weight decay & \multicolumn{3}{c}{AdamW, 0.01} \\
     & learning rate, adapters / heads & \multicolumn{3}{c}{$2 \times 10^{-4}$ / $5 \times 10^{-4}$} \\
     & schedule & \multicolumn{3}{c}{500 warm-up steps, cosine to 2\%} \\
     & gradient clipping, norm & \multicolumn{3}{c}{1} \\
     & batch (pairs) & \multicolumn{3}{c}{32} \\
     & steps & 130,000 & 65,000 & 16,000 \\
    Problem reader & optimizer, learning rate & \multicolumn{3}{c}{AdamW, $3 \times 10^{-4}$, one-cycle} \\
     & epochs / batch / seeds & \multicolumn{3}{c}{8 / 64 / 3} \\
    \midrule
    \multicolumn{5}{l}{\textbf{Test}} \\
    rOLM solver & coefficients per direction & $3\times$ & $2\times$ & $2\times$ \\
    Reference & coefficients per direction & $4\times$ & $4\times$ & $4\times$ \\
    \bottomrule
  \end{tabular}
\end{table}

\section{Inverse problems}
\label{app:inverse}

In the inverse setting, the in-context examples and the initial state are both replaced by sparse, noisy
measurements of one trajectory (Figure~\ref{fig:arch}B). A measurement is the noisy value of one field, or of some
of its components, at one position and one time. The measurements are taken at 11 equally spaced times. Apart from the measurements, the
query contains only the geometry of the domain and, when the problem has walls, the values imposed on them. The operator latent $O$ and the latent state $z_t$ that the
predictor receives must therefore both be inferred from the measurements. We consider two cases,
\emph{noisy, sparse data}, in which every field is measured, although for a vector field only some of its
components may be available, and \emph{hidden fields}, in which only one field of
a coupled problem is measured. In both cases, the observation encoder, formed by the point ViT and the encoder
$E_2$, maps the measurements to $O$ and $z_t$, the frozen representation model returns the neural solution, and the
identification network with the classical refinement returns the refined solution. The weights are the same in the
two cases. The components are the same in every dimension, and Table~\ref{tab:inverse-arch} lists the settings
that change.

\subsection{Noisy, sparse data and hidden fields}
\label{app:inverse-cases}

\paragraph{Noisy, sparse data} The measurements form an unordered set of any size, whereas the frozen JEPA works
with a fixed grid of tokens, each attached to one cell of the domain. The role of the point ViT is to map the
measurements onto the cells of this grid. To this end, a small multilayer perceptron embeds every measurement from
its position, its normalized value and, when the problem has several fields, the field it belongs to. The
embeddings are then averaged over the measurements that share a cell, a field and a time, and the averages of one
cell, together with the number of measurements behind each of them, form one token. Under this formulation, the
number of tokens is fixed by the grid, while the number and the order of the measurements are free. Finally, a
transformer processes the cell tokens, so that cells with few or no measurements can draw on the others. It also
receives a few global tokens, which are attached to no cell, and, when the problem has walls, one token that
carries the wall values.

The encoder $E_2$ reads the output of this transformer and returns the operator latent $O$. In the in-context and
text-to-PDE settings, the fuser then builds the latent state $z_t$ from $O$ and the encoded initial state $q$. In
the inverse setting no initial state is given, so $q$ is not available. The encoder $E_2$ therefore returns a
second output, the latent state $z_t$ itself, at the time $t$ of the first measurement. The JEPA remains frozen,
and the target of the observation encoder is the pair $(O, z_t)$ that the frozen JEPA assigns to the same
trajectory, where $O$ is obtained from in-context examples of the same operator and $z_t$ is built by the fuser
from the true state at time $t$. Notice that the fuser is therefore not used in the inverse setting, while the
predictor and the decoder are unchanged.

Since sparse, noisy measurements are compatible with more than one solution, the observation encoder is
stochastic. In particular, a noise vector $\mathbf{n}$ enters the point ViT, and each draw of $\mathbf{n}$ gives one pair
$(O, z_t)$ and, through the predictor and the decoder, one solution. We draw 16 samples per query, and
their spread indicates how much the measurements leave undetermined. The samples are compared through their
misfit, the mean squared difference between a solution and the measurements. The neural solution $\hat{\mathbf{u}}$
(OLM) is the sample with the lowest misfit, after its pair $(O, z_t)$ is adjusted by gradient steps that lower the
misfit through the frozen predictor and decoder. In this adjustment, four fifths of the measurements
enter the misfit that is lowered, and the iterate with the lowest misfit on the remaining fifth is kept.

The operator latent $O$ of the neural solution and the measurements also define the problem solved by the
classical refinement. As shown in the main text, within each family $O$ is ordered by the coefficients of the
equation (Figures~\ref{fig:latent1d} and~\ref{fig:latent23d}). For this reason, a small multilayer perceptron, the identification network,
can read $O$ and return the family of the equation and its coefficients. Unlike in the text-to-PDE setting, where
the coefficients are computed from the numbers written in the statement, the coefficients are estimated here, by the identification
network (\ref{app:inverse-training}). In the other settings the classical solver is then run
from the initial state of the query, whereas here no initial state is known and the classical refinement is a
least-squares fit. The fit determines the solution over the time span of the measurements together with the
coefficients, so that the residual of the identified equation and the misfit at the measurements are both small.
When the solution is an unknown of the fit, it is initialized with the neural solution.
\ref{app:inverse-solvers} describes this fit. Since the identified
coefficients may be inaccurate, the fit is started from a few candidate sets of coefficients read by the network,
and the best one is chosen by cross validation. In particular, each candidate is fitted on 80\% of the
measurements, and the candidate with the lowest misfit on the remaining 20\% is refitted on all the measurements.
Its result is the refined solution $\hat{\mathbf{u}}^{\star}$ (rOLM).

\paragraph{Hidden fields} In the second case, the problem has coupled fields and only one of them is measured. In
the shear layer, for example, only the tracer is measured and the vorticity is hidden, while in Rayleigh-B\'enard
convection only the velocity is measured and the temperature is hidden. The network and its weights are those of
the first case, and only the input changes. In particular, the point ViT receives the measurements of one field,
and a learned embedding marks the other field as hidden. Since the latent state $z_t$ holds every field, the
decoder still returns every field, the hidden one included. The observation encoder can return this $z_t$ because
one field is hidden in a fraction of its training queries, so that it learns to infer the hidden field from the
measured one. In the classical refinement, on the other hand, the misfit involves only the measured field, and the
hidden field is determined through the equation that couples the fields.

\begin{table}[H]
  \centering
  \caption{\textbf{Inverse-problem components in each dimension.} Width and heads refer to the attention layers.
  The noise $\mathbf{n}$ has a part per token and a global part in 1D and 3D. In 3D the grid of cells is $6 \times 6 \times 6$ for the periodic boxes, $6 \times 6 \times 7$ for
  Rayleigh-B\'enard convection and $6 \times 8 \times 6$ for the channel.}
  \label{tab:inverse-arch}
  \footnotesize
  \begin{tabular}{llccc}
    \toprule
    \textbf{Component} & \textbf{Setting} & 1D & 2D & 3D \\
    \midrule
    Point ViT & cells (tokens) & 64 & $16 \times 16$ & $6 \times 6 \times 6$ \\
     & measurement times & \multicolumn{3}{c}{11} \\
     & measurement embedding, size & 96 & 64 & 64 \\
     & transformer blocks & 6 & 9 & 6 \\
     & width / heads & \multicolumn{3}{c}{256 / 8} \\
     & global tokens & \multicolumn{3}{c}{8} \\
    Noise $\mathbf{n}$ & size & 16 + 32 & 32 & 16 + 32 \\
     & samples per query & \multicolumn{3}{c}{16} \\
    Encoder $E_2$ & operator latent $O$, tokens $\times$ size & $8 \times 128$ & $8 \times 128$ & $9 \times 128$ \\
     & latent state $z_t$, per field & \multicolumn{3}{c}{one token per cell and 8 global, size 128} \\
    Identification & layer sizes & 1024, 512, 512 & 1024, 512, 512 & 1152, 512, 512 \\
     & problems & 19 & 6 & 6 \\
    Hidden fields & trained with one field hidden & none & SL, RB & RB \\
    \bottomrule
  \end{tabular}
\end{table}

\subsection{Training}
\label{app:inverse-training}

The JEPA stays frozen, and the target of the observation encoder for a training query is the pair
$Y = (O^{\star}, z_t^{\star})$, where $O^{\star}$ is the operator latent of in-context examples from other
trajectories of the same operator and $z_t^{\star}$ is the latent state built by the fuser from the true state at
the time $t$ of the first measurement. Since the encoder is stochastic, it is trained with the energy
score~\cite{gneiting2007strictly}. For $M$ samples $X_m = (O_m, z_{t,m})$, drawn with independent noise vectors
$\mathbf{n}_m$, the loss is
\begin{equation}
  \begin{aligned}
    \mathcal{L} &= \frac{1}{M}\sum_{m=1}^{M} d(X_m, Y)
    - \frac{1}{2M(M-1)}\sum_{m \neq m'} d(X_m, X_{m'}) + \mathcal{L}_{D}, \\
    d(X, Y) &= \|O - O^{\star}\| + \sum_{f} \|z^{f}_{t} - z^{\star f}_{t}\|,
  \end{aligned}
  \label{eq:inverse-loss}
\end{equation}
where $f$ runs over the fields of the problem, $z^{f}_{t}$ is the latent state of field $f$, $\|\cdot\|$ is the
root mean square over the elements of a latent, and $\mathcal{L}_{D}$ compares the fields decoded from the samples
with those of the target. The first term draws the samples towards the target, while the second spreads them, so
that their spread reflects what the measurements leave undetermined. Notice that $d$ includes every field of a
coupled problem, also a field without measurements. In particular, in a fraction of the training queries of a
coupled problem only one field is measured (Table~\ref{tab:inverse-data}), and the encoder learns to infer the
hidden field from its target. In 2D, the encoder is then fine-tuned on velocity measurements, the type of data in
the experiments (Fig.~\ref{fig:realdata}), with one more input for the second velocity component and a small head,
trained with the true values, that estimates the shape of the body and the angle of the inflow.
The identification network is trained afterwards on operator latents of the training operators, given by
in-context examples and by the observation encoder, with a cross-entropy loss on the family and a mean squared
error on the coefficients.

\subsection{Test}
\label{app:inverse-testing}

A test query measures 5\% of the points of one trajectory with 5\% noise, and in the hidden-field queries 20\% of
the points of the measured field (Table~\ref{tab:inverse-data}). Errors are relative $L^2$ errors against the true
trajectory, averaged over the frames of the measured time window.

\begin{table}[H]
  \centering
  \caption{\textbf{Inverse-problem data in each dimension.} The measured points are drawn uniformly in the domain
  and over the 11 measurement times. The noise is Gaussian with standard deviation $\sigma = \eta\,\mathrm{rms}(u)$,
  where $\mathrm{rms}(u)$ is the root mean square of the measured field at the measured points. In and out: in and
  out of distribution.}
  \label{tab:inverse-data}
  \footnotesize
  \begin{tabular}{llccc}
    \toprule
     & \textbf{Setting} & 1D & 2D & 3D \\
    \midrule
    Training & points measured, log-uniform & 1--10\% & 1--10\% & 1--20\% \\
     & noise level $\eta$ & \multicolumn{3}{c}{zero or 1--5\%} \\
     & queries with one field hidden & none & SL, RB & RB \\
     & points of the measured field & -- & 10--50\% & 10--50\% \\
    Test & points measured / noise level $\eta$ & \multicolumn{3}{c}{5\% / 5\%} \\
     & queries per problem, in / out & 10 / 10 & 10 / 10 & 10 / 10 (RB: 20 / 20) \\
     & points of the measured field (hidden) & -- & 20\% & 20\% \\
    \bottomrule
  \end{tabular}
\end{table}

\section{Operator filtering}
\label{app:filtering}

In the filtering setting, sparse and noisy measurements arrive frame by frame, and the state must be estimated at
every frame. When the governing equation is known, an ensemble Kalman filter (EnKF)~\cite{evensen1994sequential}
solves this problem: a solver of the equation forecasts the state, and the measurements of each new frame correct the
forecast. Here, however, the equation is unknown and switches at unknown times (Fig.~\ref{fig:filter}), so the EnKF
does not know which solver to run. OLM-EnKF fills this gap with the representation model. From a short window of
measurements, the model identifies the equation through the observation encoder and $\Psi$ of the inverse setting
(\ref{app:inverse}). Given this equation, a classical solver forecasts the state, and the EnKF corrects it as in the
standard filter.

\subsection{Ensemble Kalman filter}
\label{app:filtering-enkf}

The records are 1D solutions $u(t, x)$ at the frames $t_k = k\Delta t$, $k = 0, \dots, N_T$. Their PDE has the form
\eqref{eq:methods-pde}, but its family $c$ and coefficients $p$ change at unknown times. At each frame, the filter
receives $N_m$ measurements $y_{k,i} = u(t_k, x_{k,i}) + \sigma^{\mathrm{true}}_k \xi_{k,i}$ at random positions $x_{k,i}$, collected in
$\mathbf{y}_k = (y_{k,1}, \dots, y_{k,N_m})$, where $\xi_{k,i}$ is standard normal and the noise is relative to the
frame,
\begin{equation}
  \begin{aligned}
    \sigma^{\mathrm{true}}_k &= \sigma_{\mathrm{rel}} \Big(\frac{1}{N_m}\sum_{i} u(t_k, x_{k,i})^2\Big)^{1/2}, \\
    \sigma_k &= \frac{\sigma_{\mathrm{rel}}}{(1 + \sigma_{\mathrm{rel}}^2)^{1/2}}
    \Big(\frac{1}{N_m}\sum_{i} y_{k,i}^2\Big)^{1/2},
  \end{aligned}
  \label{eq:filt-noise}
\end{equation}
where $\sigma_{\mathrm{rel}}$ is the noise level of the record, given to the filter. Since $u$ is unknown, the filter uses the estimate $\sigma_k$ of $\sigma^{\mathrm{true}}_k$, which follows from
\begin{equation*}
  \frac{1}{N_m}\sum_{i} y_{k,i}^2 \approx \frac{1}{N_m}\sum_{i} u(t_k, x_{k,i})^2 + \big(\sigma^{\mathrm{true}}_k\big)^2
  = \big(1 + \sigma_{\mathrm{rel}}^2\big)\frac{1}{N_m}\sum_{i} u(t_k, x_{k,i})^2.
\end{equation*}
The records tested here are periodic on $x \in [-1, 1)$ (\ref{app:problems}).

The identification may return any family, so the forecast must solve all of them. To
this end, every family is written as one choice of the coefficients $\boldsymbol{\chi}$ of the library
\begin{equation}
  \begin{aligned}
    u_t = {}& -\chi_1 u u_x - \chi_2 u_x + \chi_3 u_{xx} - \chi_4 u_{xxx} - \chi_5 u_{xxxx} + \chi_6 u - \chi_7 u^3 \\
    & + \chi_8 (u^3)_{xx} - \chi_9 |D|^{\chi_{10}} u + \chi_{11} |D|^{\chi_{12}} u_x,
  \end{aligned}
  \label{eq:filt-library}
\end{equation}
where $|D|\, e^{i\pi n x} = \pi|n|\, e^{i\pi n x}$ for $n \in \mathbb{Z}$, so that $|D|^\alpha$ is the fractional operator of FBg and FKdV (\ref{app:problems}). A family $c$ with coefficients $p$ sets
$\boldsymbol{\chi} = \boldsymbol{\chi}_c(p)$, with zero for the terms it does not contain. The state of frame $k$ is the
vector of coefficients $\hat{\mathbf{u}}_k = \hat{\mathbf{u}}(t_k)$ in \eqref{eq:methods-representation}, and the
forward solver of \ref{app:forward-general} applied to \eqref{eq:filt-library} advances it by one frame,
$\hat{\mathbf{u}}_{k+1} = \mathcal{S}^c_1(\hat{\mathbf{u}}_k; p)$.

The EnKF of a family $c$ represents the uncertain state by an ensemble of $N_e$ samples, its members
$\mathbf{m}^e_k$, $e = 1, \dots, N_e$. To estimate the coefficients along with the state, each member holds both,
$\mathbf{m}^e_k = (\hat{\mathbf{u}}^e_k, \vartheta^e_k)$, where $\vartheta^e_k$ holds the coefficients $p^e_k$ that vary in
$c$. Some coefficients are kept as $\log p$, and the others as $p$. The forecast (superscript f) advances only the state,
$\hat{\mathbf{u}}^{e,\mathrm{f}}_k = \mathcal{S}^c_1(\hat{\mathbf{u}}^{e,\mathrm{a}}_{k-1}; p^e_{k-1})$, and the analysis
(superscript a) then corrects the whole member with the measurements of frame $k$. For this analysis, we use the ensemble transform
Kalman filter~\cite{hunt2007efficient}, in the square-root form of DAPPER~\cite{raanes2024dapper},
\begin{equation}
  \begin{aligned}
    \mathbf{P}^{\mathrm{w}}_k &= \big[(N_e - 1)\mathbf{I} + \mathbf{Y}_k^\top\mathbf{R}_k^{-1}\mathbf{Y}_k\big]^{-1}, \\
    \mathbf{w}_k &= \mathbf{P}^{\mathrm{w}}_k\mathbf{Y}_k^\top\mathbf{R}_k^{-1}\mathbf{d}_k, \\
    \mathbf{T}_k &= \big[(N_e - 1)\mathbf{P}^{\mathrm{w}}_k\big]^{1/2}, \\
    \mathbf{m}^{e,\mathrm{a}}_k &= \bar{\mathbf{m}}_k + \mathbf{A}_k\big(\mathbf{w}_k + \mathbf{t}^e_k\big).
  \end{aligned}
  \label{eq:filt-etkf}
\end{equation}

Here
\begin{equation}
  \bar{\mathbf{m}}_k = \frac{1}{N_e}\sum_{e=1}^{N_e} \mathbf{m}^{e,\mathrm{f}}_k = (\bar{\hat{\mathbf{u}}}_k, \bar\vartheta_k), \qquad
  \mathbf{A}_k = \varrho\,\big[\mathbf{m}^{1,\mathrm{f}}_k - \bar{\mathbf{m}}_k, \dots,
  \mathbf{m}^{N_e,\mathrm{f}}_k - \bar{\mathbf{m}}_k\big]
\end{equation}
are the forecast mean and the matrix of forecast anomalies, the deviations of the members from their mean. The constant $\varrho \ge 1$ widens these deviations slightly, because a finite ensemble
underestimates the spread of the forecast. The matrix $\mathbf{Q}_k$ evaluates the state at the measured positions, $(\mathbf{Q}_k\hat{\mathbf{u}})_i =
\sum_n \hat{u}_n \psi_n(x_{k,i})$, so $\mathbf{Y}_k = \mathbf{Q}_k\mathbf{A}^u_k$ holds the anomalies at
these positions, with $\mathbf{A}^u_k$ the state rows of $\mathbf{A}_k$. The noise covariance is $\mathbf{R}_k =
\sigma_k^2\mathbf{I}$, the forecast misfit is $\mathbf{d}_k = \mathbf{y}_k - \mathbf{Q}_k\bar{\hat{\mathbf{u}}}_k$ (the innovation of the
Kalman filter), and
$\mathbf{t}^e_k$ is column $e$ of $\mathbf{T}_k$. The coefficients are never measured, so they change only through their correlation with the state.

The analysis can only move a member along directions in which the ensemble spreads, so two factors keep this
spread. Before each analysis, the state anomalies are multiplied by $\upsilon_k$, and after it, each coefficient is
stretched to a spread of at least $\sigma_{\min}$,
\begin{equation}
  \begin{aligned}
    \upsilon_k^2 &= \max\Big(1, \frac{\|\mathbf{d}_k\|^2 - N_m\sigma_k^2}{\operatorname{tr}(\mathbf{Q}_k
    \mathbf{P}^u_k\mathbf{Q}_k^\top)}\Big), \\
    \vartheta^{e,\mathrm{a}}_k &\gets \bar\vartheta^{\mathrm{a}}_k + \max\Big(1,
    \frac{\sigma_{\min}}{\operatorname{sd}(\vartheta^{\mathrm{a}}_k)}\Big) \big(\vartheta^{e,\mathrm{a}}_k -
    \bar\vartheta^{\mathrm{a}}_k\big),
  \end{aligned}
  \label{eq:filt-spread}
\end{equation}
where $\mathbf{P}^u_k = \frac{1}{N_e - 1}\sum_{e=1}^{N_e} (\hat{\mathbf{u}}^{e,\mathrm{f}}_k -
\bar{\hat{\mathbf{u}}}_k)(\hat{\mathbf{u}}^{e,\mathrm{f}}_k - \bar{\hat{\mathbf{u}}}_k)^\top$, and
$\operatorname{sd}(\vartheta^{\mathrm{a}}_k)$ is the standard deviation of each coefficient over the members. The first factor, the inflation of Wang and Bishop~\cite{wang2003comparison} (see also Li et
al.~\cite{li2009simultaneous}), makes the forecast spread at least as large as the misfit that the noise does not
explain. The second keeps every coefficient able to change, because \eqref{eq:filt-etkf} cannot move a coefficient
whose spread has collapsed. Each coefficient is then clipped to the range in Table~\ref{tab:filtering}. Algorithm~\ref{alg:filt-etkf} gives the analysis \eqref{eq:filt-etkf}, and
Algorithm~\ref{alg:filt-infl} gives the inflation.

\begin{algorithm}[H]
  \caption{ETKF analysis~\cite{hunt2007efficient}, as in DAPPER~\cite{raanes2024dapper}.}
  \label{alg:filt-etkf}
  \begin{algorithmic}[1]
    \Require forecast members $\mathbf{m}^e = (\hat{\mathbf{u}}^e, \vartheta^e)$, $e = 1, \dots, N_e$;
      $\mathbf{y}_k$, $\mathbf{Q}_k$, $\mathbf{R}_k$
    \State $\bar{\mathbf{m}} \gets \frac{1}{N_e}\sum_{e} \mathbf{m}^e$
    \State $\mathbf{A} \gets \varrho
      \big[\mathbf{m}^1 - \bar{\mathbf{m}}, \dots, \mathbf{m}^{N_e} - \bar{\mathbf{m}}\big]$
    \State $\mathbf{d} \gets \mathbf{y}_k - \mathbf{Q}_k\bar{\hat{\mathbf{u}}}$
    \State $\mathbf{Y} \gets
      \mathbf{Q}_k\mathbf{A}^u$
    \State $\mathbf{P}^{\mathrm{w}} \gets \big[(N_e - 1)\mathbf{I} + \mathbf{Y}^\top\mathbf{R}_k^{-1}\mathbf{Y}\big]^{-1}$
    \State $\mathbf{w} \gets \mathbf{P}^{\mathrm{w}}\mathbf{Y}^\top\mathbf{R}_k^{-1}\mathbf{d}$
    \State $\mathbf{T} \gets \big[(N_e - 1)\mathbf{P}^{\mathrm{w}}\big]^{1/2}$
    \State $\mathbf{m}^e \gets \bar{\mathbf{m}} + \mathbf{A}(\mathbf{w} + \mathbf{t}^e)$, $e = 1, \dots, N_e$
    \State \Return $\mathbf{m}^e$
  \end{algorithmic}
\end{algorithm}

\begin{algorithm}[H]
  \caption{Adaptive inflation~\cite{wang2003comparison,li2009simultaneous}.}
  \label{alg:filt-infl}
  \begin{algorithmic}[1]
    \Require forecast members $\mathbf{m}^e = (\hat{\mathbf{u}}^e, \vartheta^e)$, $e = 1, \dots, N_e$;
      $\mathbf{y}_k$, $\mathbf{Q}_k$, $\sigma_k$
    \State $\bar{\hat{\mathbf{u}}} \gets \frac{1}{N_e}\sum_{e} \hat{\mathbf{u}}^e$
    \State $\mathbf{d} \gets \mathbf{y}_k -
      \mathbf{Q}_k\bar{\hat{\mathbf{u}}}$
    \State $\mathbf{P}^u \gets \frac{1}{N_e - 1}\sum_{e} (\hat{\mathbf{u}}^e - \bar{\hat{\mathbf{u}}})(\hat{\mathbf{u}}^e
      - \bar{\hat{\mathbf{u}}})^\top$
    \State $\upsilon^2 \gets \max\big(1, (\|\mathbf{d}\|^2 - N_m\sigma_k^2) /
      \operatorname{tr}(\mathbf{Q}_k\mathbf{P}^u\mathbf{Q}_k^\top)\big)$
    \State $\hat{\mathbf{u}}^e \gets \bar{\hat{\mathbf{u}}} + \upsilon(\hat{\mathbf{u}}^e - \bar{\hat{\mathbf{u}}})$,
      $e = 1, \dots, N_e$
    \State \Return $\mathbf{m}^e$
  \end{algorithmic}
\end{algorithm}

\subsection{Identification and switches}
\label{app:filtering-switches}

OLM-EnKF reads the measurements in windows of length $T_w$, once every $n_r$ frames. At the frames $k = k_0 + j n_r$,
$j = 0, 1, \dots$, where $k_0 = T_w/\Delta t$ is the first frame with a full window, the measurements in
$[t_k - T_w, t_k]$, with times counted from its start, form the description
of the operator that our model takes as input in \eqref{eq:methods-map}, as in the inverse setting,
\begin{equation*}
  \mathcal{X}_k = \big\{ (x_{k',i},\ t_{k'} - t_k + T_w,\ y_{k',i}) : t_k - T_w \le t_{k'} \le t_k \big\}.
\end{equation*}
The training trajectories have unit length, so for the scores the window is stretched to
unit length and its values are multiplied by a scale $\lambda$,
\begin{equation*}
  \mathcal{X}^\lambda_k = \big\{ (x,\ t / T_w,\ \lambda y) : (x, t, y) \in \mathcal{X}_k \big\}, \qquad
  \lambda \in \{T_w, 1\}.
\end{equation*}
The scale $\lambda = T_w$ keeps the form of the advection term $u u_x$. For example, with $v = T_w u$ and $\tau =
t/T_w$, Burgers' equation $u_t + u u_x = \nu u_{xx}$ becomes $v_\tau + v v_x = T_w \nu\, v_{xx}$. The scale
$\lambda = 1$ keeps the form of the reaction term $u - u^3$. The corresponding latents of the operator are defined as
\begin{equation}
  \begin{aligned}
    O^{\lambda,\mathbf{n}}_k &= E_{\mathrm{obs}}(\mathcal{X}^\lambda_k, \mathbf{n}), \\
    O^{\mathbf{n}}_k &= E_{\mathrm{obs}}(\mathcal{X}_k, \mathbf{n}),
  \end{aligned}
  \label{eq:filt-latent}
\end{equation}
where $E_{\mathrm{obs}}$ is the observation encoder of \ref{app:inverse} and $\mathbf{n} \sim \mathcal{N}(0, I)$ its noise
vector, drawn $N_{\mathbf{n}}$ times. The scores, which identify the equation, are then defined as
\begin{equation}
  \begin{aligned}
    s^\lambda_c(\mathcal{X}_k) &= \frac{1}{N_{\mathbf{n}}}\sum_{\mathbf{n}} \operatorname{softmax}_c\big(\ell(O^{\lambda,\mathbf{n}}_k)\big), \\
    s_c(\mathcal{X}_k) &= \begin{cases} s^1_c(\mathcal{X}_k), & \sum_{c' \in \mathcal{R}} s^1_{c'}(\mathcal{X}_k) > 1/2, \\
      s^{T_w}_c(\mathcal{X}_k), & \text{otherwise}, \end{cases}
  \end{aligned}
  \label{eq:filt-read}
\end{equation}
where $\ell$ is the output of $\Psi$ in \eqref{eq:ic-identify} that gives the scores, $s^1_c$ and $s^{T_w}_c$ are
$s^\lambda_c$ at $\lambda = 1$ and $\lambda = T_w$, and $\mathcal{R} = \{\text{AC},
\text{CH}, \text{SH}\}$ are the reaction families (\ref{app:problems}). Each scale is right only for its own kind of
family, so the read with $\lambda = 1$ is kept when it assigns most of its score to the reaction families, and the read
with $\lambda = T_w$ otherwise. The sum asks whether the window is a reaction family at all, since the three reaction
families can share the score among themselves. Finally, the coefficients are defined as
\begin{equation}
  p_{\theta,c}(\mathcal{X}_k) = \operatorname{median}_{\mathbf{n}} r_c(O^{\mathbf{n}}_k),
  \label{eq:filt-coef}
\end{equation}
where $r_c$ is the output of $\Psi$ in \eqref{eq:ic-identify} that gives the coefficients $p$ of family $c$ in
\eqref{eq:methods-operator}. They are read on $\mathcal{X}_k$, because the stretch changes them, as $\nu$ above.

The family with the highest score may be wrong, so OLM-EnKF runs one EnKF for each of the $N_p$ families of the library
\eqref{eq:filt-library} with the highest scores, the candidates $\mathcal{P} = \operatorname{top}_{N_p} s_c(\mathcal{X}_k)$. The superscript $c$ marks the
members of the EnKF of the candidate family $c \in \mathcal{P}$, set in the library \eqref{eq:filt-library} by
$\boldsymbol{\chi} = \boldsymbol{\chi}_c(p)$. The candidates are chosen at the first read and again after each switch. At the first read, each starts from
$N_e$ states drawn from the initial-condition distribution of the data (\ref{app:problems}) and coefficients
$\vartheta^{e,c}_0 \sim \mathcal{N}\big(p_{\theta,c}(\mathcal{X}_{k_0}), \sigma_0^2\big)$, where $p_{\theta,c}$ enters in the coordinates of $\vartheta$ (as $\log p_{\theta,c}$ for the
coefficients kept as $\log p$) and $\sigma_0$ is the initial spread of each kind of coefficient (Table~\ref{tab:filtering}).

To compare the candidates, the misfit of $c$ in units of the noise,
$\mathcal{I}^c_k = \|\mathbf{d}^c_k\| / (\sigma_k N_m^{1/2})$, with $\mathbf{d}^c_k$ the forecast misfit $\mathbf{d}_k$
of the EnKF of $c$, measures how well the forecast of $c$ fits the measurements, and it is close to one when the
forecast error is below the noise. At each
frame, OLM-EnKF returns the analysis mean of the candidate
\begin{equation}
  c^\star_k = \arg\min_{c \in \mathcal{P}} \big\{ n_c : \langle (\mathcal{I}^c)^2 \rangle_{N_s} \le
  (1 + \varsigma) \min\nolimits_{c' \in \mathcal{P}} \langle (\mathcal{I}^{c'})^2 \rangle_{N_s}\big\},
  \label{eq:filt-select}
\end{equation}
where $\langle (\mathcal{I}^c)^2 \rangle_{N_s} = \frac{1}{N_s}\sum_{j = k - N_s + 1}^{k} (\mathcal{I}^c_j)^2$ is
the mean over the last $N_s$ frames (those since the last start, when fewer),
$\varsigma$ is the tolerance, and $n_c$ the number of coefficients that
vary in $c$. In words, among the candidates that fit about equally well, the simplest is kept, such as Burgers over
KdVB. Among candidates with the same $n_c$, the one with the smaller mean is kept.

The scores also detect the switches. The leading family of a read is $c^\theta_k = \arg\max_c
s_c(\mathcal{X}_k)$, where Bg and FBg count as one family with the sum of their scores, and the current family $\hat c$ is the leading
family of the first read. When a read names another family, the
equation may have changed, so an alarm opens at the time $t_a$ of this read. While no alarm is open, $t_a =
\emptyset$. A window needs some measurements after a switch to detect it, so the switch itself is placed earlier by a lag
$\Delta_a$, at the frame $k_a = (t_a - \Delta_a)/\Delta t$. A later read settles the alarm if
\begin{equation}
  t_k - t_{k_a} \ge T_w/2 \qquad \text{and} \qquad s_{c^\theta_k}(\mathcal{X}_k) \ge s_0,
  \label{eq:filt-alarm}
\end{equation}
that is, if at least half of its window lies after the estimated switch and the score of its leading family
reaches the threshold $s_0$. If
$c^\theta_k = \hat c$, the alarm was false. Otherwise, the switch is confirmed at $k_c = k$, and $\hat c \gets
c^\theta_k$. In both cases, $t_a \gets \emptyset$, while reads that do not satisfy \eqref{eq:filt-alarm} leave the
alarm open.

\begin{algorithm}[tbp]
  \caption{OLM-EnKF on one record.}
  \label{alg:filtering}
  \begin{algorithmic}[1]
    \Require measurements $\mathbf{y}_k$, $k \le N_T$; noise level $\sigma_{\mathrm{rel}}$; frozen encoder and $\Psi$
    \State $k_c \gets k_0$
    \State $\hat c \gets \arg\max_c s_c(\mathcal{X}_{k_0})$
    \State $\mathcal{P} \gets
      \operatorname{top}_{N_p} s_c(\mathcal{X}_{k_0})$
    \State $t_a \gets \emptyset$
    \State $k \gets 0$
    \For{$c \in \mathcal{P}$}
      \State draw $\hat{\mathbf{u}}^{e,c}_0$, $e = 1, \dots, N_e$, from the initial-condition distribution (\ref{app:problems})
    \State $\vartheta^{e,c}_0 \sim \mathcal{N}\big(p_{\theta,c}(\mathcal{X}_{k_0}), \sigma_0^2\big)$, $e = 1, \dots, N_e$
    \EndFor
    \While{$k \le N_T$}
      \For{$c \in \mathcal{P}$}
        \If{$k > 0$}
          \State $\hat{\mathbf{u}}^{e,c}_k \gets \mathcal{S}^c_1(\hat{\mathbf{u}}^{e,c}_{k-1}; p^{e,c}_{k-1})$, $e = 1, \dots, N_e$
            \Comment{forecast}
        \EndIf
        \State $\mathcal{I}^c_k \gets \|\mathbf{y}_k - \mathbf{Q}_k\bar{\hat{\mathbf{u}}}^c_k\| / (\sigma_k N_m^{1/2})$
        \State $\mathbf{m}^{e,c}_k \gets$ Algorithm~\ref{alg:filt-infl}, then Algorithm~\ref{alg:filt-etkf}
        \State $\vartheta^{e,c}_k \gets \bar\vartheta^c_k + \max\big(1, \sigma_{\min}/\operatorname{sd}(\vartheta^c_k)\big)
          (\vartheta^{e,c}_k - \bar\vartheta^c_k)$ \Comment{coefficient floor}
        \State clip $\vartheta^{e,c}_k$ to the range in Table~\ref{tab:filtering}
      \EndFor
      \State $c^\star_k \gets \arg\min_{c \in \mathcal{P}} \big\{ n_c : \langle (\mathcal{I}^c)^2 \rangle_{N_s} \le
        (1 + \varsigma) \min_{c' \in \mathcal{P}} \langle (\mathcal{I}^{c'})^2 \rangle_{N_s}\big\}$
      \State $\bar{\hat{\mathbf{u}}}^{\mathrm{a}}_k \gets \frac{1}{N_e}\sum_{e} \hat{\mathbf{u}}^{e,c^\star_k}_k$ \Comment{output}
      \If{$k > k_c$ and $(k - k_0) \bmod n_r = 0$}
        \State $c^\theta_k \gets \arg\max_c s_c(\mathcal{X}_k)$
    \State $a \gets$ Algorithm~\ref{alg:filt-detect}
        \If{$a =$ confirm}
          \State $k_c, k_r, \mathcal{P}, \{\mathbf{m}^{e,c}_{k_r}\} \gets$ Algorithm~\ref{alg:filt-restart}
            \Comment{restart}
          \State $k \gets k_r$
        \EndIf
      \EndIf
      \State $k \gets k + 1$
    \EndWhile
  \end{algorithmic}
\end{algorithm}

After a confirmed switch, the candidates are chosen again from the confirming read. They must not restart before the
switch, because the old dynamics would pull their coefficients away. Since $k_a$ is only an estimate, the restart
frame is the frame before the misfit of $c^\star$ jumps,
\begin{equation}
  \begin{aligned}
    \mathcal{J} &= \big\{k : k_a - n_b \le k < k_c,\ \mathcal{I}^{c^\star_k}_k > \max(\mathcal{I}_0, r_J m)\big\}, \\
    k_r &= \begin{cases} \min\mathcal{J} - 1, & \mathcal{J} \ne \emptyset, \\ k_a, & \mathcal{J} = \emptyset, \end{cases}
  \end{aligned}
  \label{eq:filt-restart}
\end{equation}
where $m = \operatorname{median}_{k_a - n_b - N_s \le j < k_a - n_b} \mathcal{I}^{c^\star_j}_j$ is the misfit before the
search. The search starts $n_b$ frames before $k_a$, and a jump is a misfit above both the floor $\mathcal{I}_0$ and
$r_J$ times $m$.

From $k_r$, the new candidates start from the analysis states of $c^\star_{k_r}$, with coefficients drawn again as
$\vartheta^{e,c}_{k_r} \sim \mathcal{N}\big(p_{\theta,c}(\mathcal{X}_{k_c}), \sigma_0^2\big)$, and filter the stored
measurements again up to $k_c$ (Algorithms~\ref{alg:filtering} to~\ref{alg:filt-restart}). The estimates from $k_r$ to $k_c$ are
therefore given at $t_{k_c}$, just as those before the first read are given at $T_w$.

\begin{algorithm}[tbp]
  \caption{Switch detection at a read frame $k$.}
  \label{alg:filt-detect}
  \begin{algorithmic}[1]
    \Require $c^\theta_k$, $s_{c^\theta_k}(\mathcal{X}_k)$; current $\hat c$, $t_a$, $k_a$
    \If{$t_a = \emptyset$ and $c^\theta_k \ne \hat c$}
      \State $t_a \gets t_k$
    \State $k_a \gets (t_a - \Delta_a)/\Delta t$
      \State \Return open
    \ElsIf{$t_a \ne \emptyset$ and $k - k_a \ge k_0/2$ and $s_{c^\theta_k}(\mathcal{X}_k) \ge s_0$}
      \State $t_a \gets \emptyset$
      \If{$c^\theta_k = \hat c$}
        \State \Return close
      \EndIf
      \State $\hat c \gets c^\theta_k$
      \State \Return confirm
    \EndIf
    \State \Return none
  \end{algorithmic}
\end{algorithm}

\begin{algorithm}[H]
  \caption{Restart after a switch confirmed at frame $k$.}
  \label{alg:filt-restart}
  \begin{algorithmic}[1]
    \Require $k$, $k_a$; selected candidates $c^\star_j$, misfits $\mathcal{I}^{c^\star_j}_j$ and stored analysis
      states for $j < k$
    \State $k_c \gets k$
    \State $\mathcal{J} \gets \big\{ j : k_a - n_b \le j < k_c,\ \mathcal{I}^{c^\star_j}_j > \max(\mathcal{I}_0, r_J m)\big\}$
    \If{$\mathcal{J} \ne \emptyset$}
      \State $k_r \gets \min\mathcal{J} - 1$
    \Else
      \State $k_r \gets k_a$
    \EndIf
    \State $c_r \gets c^\star_{k_r}$
    \State $\mathcal{P} \gets \operatorname{top}_{N_p} s_c(\mathcal{X}_{k_c})$
    \For{$c \in \mathcal{P}$}
      \State $\hat{\mathbf{u}}^{e,c}_{k_r} \gets \hat{\mathbf{u}}^{e,c_r}_{k_r}$, $e = 1, \dots, N_e$
      \State $\vartheta^{e,c}_{k_r} \sim \mathcal{N}\big(p_{\theta,c}(\mathcal{X}_{k_c}), \sigma_0^2\big)$, $e = 1, \dots, N_e$
    \EndFor
    \State \Return $k_c$, $k_r$, $\mathcal{P}$, $\mathbf{m}^{e,c}_{k_r} = (\hat{\mathbf{u}}^{e,c}_{k_r}, \vartheta^{e,c}_{k_r})$
  \end{algorithmic}
\end{algorithm}

\FloatBarrier
\subsection{Implementation details}
\label{app:filtering-details}

Table~\ref{tab:filtering} gives the settings of OLM-EnKF and of the DAPPER baselines, which use the same measurements
and the same library \eqref{eq:filt-library}.

\begin{table}[H]
  \centering
  \caption{\textbf{Settings of OLM-EnKF and DAPPER.} The settings are the same in every case.}
  \label{tab:filtering}
  \footnotesize
  \begin{tabular}{@{}ll@{}}
    \toprule
    \textbf{Component} & \textbf{Settings} \\
    \midrule
    Records & $N_T = 200$, $\Delta t = 0.02$, $N_m = \operatorname{round}(512 \times \text{data fraction})$ \\
     & $\sigma_k$ from \eqref{eq:filt-noise}, also in DAPPER \\
    Forecast & 128 modes, products on 512 points, 10 ETDRK4 steps per frame (\ref{app:forward-general}) \\
    EnKF & $N_p = 3$, $N_e = 100$, $\varrho = 1.02$ on the forecast anomalies, $\sigma_{\min} = 0.05$ \\
     & $\vartheta$ in logarithm: $\sigma_0 = 0.5$, $p$ clipped to $[10^{-7}, 10^2]$ \\
     & $\vartheta$ linear: $\sigma_0 = 0.1$, $\vartheta$ clipped to $p_{\theta,c} \pm 5$ \\
     & fractional order $\alpha$ clipped to $[1, 2]$ in both scales \\
    Identification & $T_w = 0.4$, reads every $n_r = 5$ frames (0.1), $N_{\mathbf{n}} = 16$ \\
     & encoder input: frames 0.1 apart in its time (11 in $\mathcal{X}^\lambda_k$, 5 in $\mathcal{X}_k$), 51 measurements each \\
    Switches & $N_s = 10$, $\varsigma = 0.05$, $s_0 = 0.8$, $\Delta_a = 0.1$, $n_b = 5$, $\mathcal{I}_0 = 2$, $r_J = 2.5$ \\
    \midrule
    DAPPER~\cite{raanes2024dapper} & square-root EnKF, $N_e = 100$, inflation 1.02 on the analysis anomalies \\
     & 256 modes, without \eqref{eq:filt-spread} \\
     & same measurements, $\sigma_k$ and \eqref{eq:filt-library}; models as in Fig.~\ref{fig:filter} \\
     & a diverged filter returns zero from the frame of divergence on \\
    \bottomrule
  \end{tabular}
\end{table}

\FloatBarrier
\section{Size and training cost of OLM}
\label{app:size}

Table~\ref{tab:olm-size} lists the parameters of every component of OLM and the training time of the representation
models. The headless LLM is shared by the three dimensions, while every other component has its own weights in each
dimension. The representation models are trained first and then stay frozen, while the other components are
trained afterwards.

\begin{table}[H]
  \centering
  \caption{\textbf{Size and training cost of OLM.} Parameters in millions. Each training run uses one GPU.}
  \label{tab:olm-size}
  \footnotesize
  \begin{tabular}{lcccc}
    \toprule
    \textbf{Component} & 1D & 2D & 3D & Total \\
    \midrule
    Headless LLM (token embedding and 16 layers) & \multicolumn{3}{c}{shared} & 586 \\
    Language encoder (low-rank adapters, $E_1$ and $E_1'$) & 15.7 & 15.7 & 15.9 & 47.3 \\
    Problem reader (three seeds) & 13.6 & 13.6 & 13.6 & 40.8 \\
    Representation model (JEPA) & 36.3 & 36.9 & 40.5 & 113.7 \\
    Observation encoder (point ViT and $E_2$) & 5.8 & 21.3 & 7.8 & 34.9 \\
    Identification network & 0.8 & 0.8 & 0.9 & 2.5 \\
    \midrule
    Total & & & & 825 \\
    \midrule
    Representation model, GPU & H100, L40S & GH200, H100 & GH200, H100 & \\
    Representation model, training time (hours) & 17 & 22 & 55 & 94 \\
    \bottomrule
  \end{tabular}
\end{table}

\section{Problems and reference data}
\label{app:problems}

\subsection{Synthetic data}
\label{app:synthetic-data}

Each problem defines a family of operators. An operator is one draw of the coefficients listed below, and its
trajectories differ only in the initial state. Training and in-distribution (ID) test operators draw the
coefficients from the ID sets; out-of-distribution (OD) test operators draw the coefficients in bold from their OD sets, and every other
coefficient from its ID set. Log-uniform and uniform sampling are written $\mathcal{L}$ and $\mathcal{U}$.
Coefficients that are the same for every operator are given in the text only. The classical solvers are described
in \ref{app:solvers}, and the reference entries below give their resolutions and steps.

\subsubsection{1D problems}

All 1D problems are posed on $x\in[-1,1]$ and $t\in[0,1]$ and stored as 51 frames with spacing $0.02$ (KS: 501
frames with spacing $0.002$). For a log-uniform main coefficient with ID set $[a,b]$, the OD sets extend its
log-range by 10\% on each side, $[a(a/b)^{0.1},a)\cup(b,b(b/a)^{0.1}]$, with probability $1/2$ each; the explicit
sets are given below. Periodic initial states are random Fourier series with 16 modes and amplitudes decaying as
$(1+(n/3)^2)^{-3/2}$, rescaled so that $\max|u|\in\mathcal{U}[0.5,1]$; wall initial states are random series of the
homogeneous basis added to a lifting of the boundary data. The periodic reference data come from a Fourier
pseudo-spectral solver on 1024 points with ETDRK4 time stepping (contour-integral coefficients) and dealiasing of
the nonlinear term (2/3 rule for quadratic and 1/2 rule for cubic terms), with step $2\times10^{-4}$ unless stated.
The wall reference data come from a Legendre-Galerkin solver with 128 modes, a polynomial lifting that carries the
boundary data, and exact Gauss-Legendre quadrature of the nonlinear terms.

\paragraph{Burgers (Bg-pp, Bg-dd, Bg-nn, Bg-dn)}
The viscous Burgers equation models nonlinear advection balanced by diffusion,
\begin{equation}
  u_t + u u_x = \nu u_{xx},
\end{equation}
where $u(x,t)$ is the velocity and $\nu$ the viscosity. Bg-pp is periodic; the wall cases impose
$u(\pm1)=g_{L,R}$ (dd), $u_x(\pm1)=s_{L,R}$ (nn), or $u(-1)=g_L$ and $u_x(1)=s_R$ (dn). The wall values are drawn
once per operator and shared by its trajectories. Reference: Fourier with ETDRK4 (pp); Legendre-Galerkin with
ETDRK4 and step $10^{-3}$ (walls). The coefficient sets are given in Table~\ref{tab:par-burgers1d}.
\begin{table}[H]
  \centering\small
  \caption{\textbf{1D, Burgers.} Coefficient sets in distribution (ID) and out of distribution (OD), one block per case. Bold: the coefficients that the OD operators move outside the training range; the others keep their ID set.}
  \label{tab:par-burgers1d}
  \vspace{4pt}
  \begin{tabular}{llll}
  \toprule
  Case & Parameter & ID & OD \\
  \midrule
  Bg-pp & $\nu$ & $\mathcal{L}[0.00318,0.1]$ & {\boldmath$\mathcal{L}[0.00226,0.00318)\cup\mathcal{L}(0.1,0.141]$} \\
  \midrule\midrule
  Bg-dd & $\nu$ & $\mathcal{L}[0.035,0.2]$ & {\boldmath$\mathcal{L}[0.0294,0.035)\cup\mathcal{L}(0.2,0.238]$} \\
   & $g_L$ & $\mathcal{U}[-1,1]$ & $\mathcal{U}[-1,1]$ \\
   & $g_R$ & $\mathcal{U}[-1,1]$ & $\mathcal{U}[-1,1]$ \\
  \midrule\midrule
  Bg-nn & $\nu$ & $\mathcal{L}[0.035,0.2]$ & {\boldmath$\mathcal{L}[0.0294,0.035)\cup\mathcal{L}(0.2,0.238]$} \\
   & $s_L$ & $\mathcal{U}[-0.25,0.25]$ & $\mathcal{U}[-0.25,0.25]$ \\
   & $s_R$ & $\mathcal{U}[-0.25,0.25]$ & $\mathcal{U}[-0.25,0.25]$ \\
  \midrule\midrule
  Bg-dn & $\nu$ & $\mathcal{L}[0.035,0.2]$ & {\boldmath$\mathcal{L}[0.0294,0.035)\cup\mathcal{L}(0.2,0.238]$} \\
   & $g_L$ & $\mathcal{U}[-1,1]$ & $\mathcal{U}[-1,1]$ \\
   & $s_R$ & $\mathcal{U}[-0.5,0.5]$ & $\mathcal{U}[-0.5,0.5]$ \\
  \bottomrule
  \end{tabular}
\end{table}

\paragraph{KdV-Burgers (KdVB)}
The KdV-Burgers equation adds dispersion to viscous Burgers,
\begin{equation}
  u_t + u u_x + \delta u_{xxx} = \nu u_{xx}, \qquad x \text{ periodic},
\end{equation}
where $\nu$ is the viscosity and $\delta$ the dispersion coefficient. Reference: Fourier with ETDRK4. The coefficient sets are given in Table~\ref{tab:par-kdvburgers1d}.
\begin{table}[H]
  \centering\small
  \caption{\textbf{1D, KdV-Burgers.} Coefficient sets in distribution (ID) and out of distribution (OD). Bold: the coefficients that the OD operators move outside the training range; the others keep their ID set.}
  \label{tab:par-kdvburgers1d}
  \vspace{4pt}
  \begin{tabular}{lll}
  \toprule
  Parameter & ID & OD \\
  \midrule
  $\nu$ & $\mathcal{L}[0.002,0.05]$ & {\boldmath$\mathcal{L}[0.00145,0.002)\cup\mathcal{L}(0.05,0.0690]$} \\
  $\delta$ & $\mathcal{L}[4\times10^{-4},0.01]$ & $\mathcal{L}[4\times10^{-4},0.01]$ \\
  \bottomrule
  \end{tabular}
\end{table}

\paragraph{Korteweg-de Vries (KdV)}
The KdV equation models weakly nonlinear dispersive waves,
\begin{equation}
  u_t + u u_x + \delta u_{xxx} = 0, \qquad x \text{ periodic},
\end{equation}
where $\delta$ is the dispersion coefficient. Reference: Fourier with ETDRK4. The coefficient sets are given in Table~\ref{tab:par-kortewegdevries1d}.
\begin{table}[H]
  \centering\small
  \caption{\textbf{1D, Korteweg-de Vries.} Coefficient sets in distribution (ID) and out of distribution (OD). Bold: the coefficients that the OD operators move outside the training range; the others keep their ID set.}
  \label{tab:par-kortewegdevries1d}
  \vspace{4pt}
  \begin{tabular}{lll}
  \toprule
  Parameter & ID & OD \\
  \midrule
  $\delta$ & $\mathcal{L}[4.84\times10^{-4},0.01]$ & {\boldmath$\mathcal{L}[3.58\times10^{-4},4.84\times10^{-4})\cup\mathcal{L}(0.01,0.0135]$} \\
  \bottomrule
  \end{tabular}
\end{table}

\paragraph{Advection-diffusion (AD-pp, AD-dd, AD-nn, AD-dn)}
This equation transports a scalar at constant speed while it diffuses,
\begin{equation}
  u_t + c u_x = \nu u_{xx},
  \label{eq:prob-ad1d}
\end{equation}
where $u$ is the scalar, $c$ the advection speed and $\nu$ the diffusivity. AD-pp is periodic; the wall cases
impose Dirichlet values, Neumann slopes, or Dirichlet on the left and Neumann on the right, drawn once per
operator. Reference: Fourier with ETDRK4 (pp); Legendre-Galerkin with the exact matrix exponential over each
frame (walls). The coefficient sets are given in Table~\ref{tab:par-advectiondiffusion1d}.
\begin{table}[H]
  \centering\small
  \caption{\textbf{1D, Advection-diffusion.} Coefficient sets in distribution (ID) and out of distribution (OD), one block per case. Bold: the coefficients that the OD operators move outside the training range; the others keep their ID set.}
  \label{tab:par-advectiondiffusion1d}
  \vspace{4pt}
  \begin{tabular}{llll}
  \toprule
  Case & Parameter & ID & OD \\
  \midrule
  AD-pp & $\nu$ & $\mathcal{L}[0.001,0.1]$ & {\boldmath$\mathcal{L}[6.31\times10^{-4},0.001)\cup\mathcal{L}(0.1,0.158]$} \\
   & $c$ & $|c|\in\mathcal{L}[0.2,2]$, random sign & $|c|\in\mathcal{L}[0.2,2]$, random sign \\
  \midrule\midrule
  AD-dd & $\nu$ & $\mathcal{L}[0.006,0.1]$ & {\boldmath$\mathcal{L}[0.005,0.006)\cup\mathcal{L}(0.1,0.12]$} \\
   & $c$ & $|c|\in\mathcal{L}[0.2,2]$, random sign & $|c|\in\mathcal{L}[0.2,2]$, random sign \\
   & $g_L$ & $\mathcal{U}[-1,1]$ & $\mathcal{U}[-1,1]$ \\
   & $g_R$ & $\mathcal{U}[-1,1]$ & $\mathcal{U}[-1,1]$ \\
  \midrule\midrule
  AD-nn & $\nu$ & $\mathcal{L}[0.006,0.1]$ & {\boldmath$\mathcal{L}[0.005,0.006)\cup\mathcal{L}(0.1,0.12]$} \\
   & $c$ & $|c|\in\mathcal{L}[0.2,2]$, random sign & $|c|\in\mathcal{L}[0.2,2]$, random sign \\
   & $s_L$ & $\mathcal{U}[-1,1]$ & $\mathcal{U}[-1,1]$ \\
   & $s_R$ & $\mathcal{U}[-1,1]$ & $\mathcal{U}[-1,1]$ \\
  \midrule\midrule
  AD-dn & $\nu$ & $\mathcal{L}[0.006,0.1]$ & {\boldmath$\mathcal{L}[0.005,0.006)\cup\mathcal{L}(0.1,0.12]$} \\
   & $c$ & $|c|\in\mathcal{L}[0.2,2]$, random sign & $|c|\in\mathcal{L}[0.2,2]$, random sign \\
   & $g_L$ & $\mathcal{U}[-1,1]$ & $\mathcal{U}[-1,1]$ \\
   & $s_R$ & $\mathcal{U}[-1,1]$ & $\mathcal{U}[-1,1]$ \\
  \bottomrule
  \end{tabular}
\end{table}

\paragraph{Allen-Cahn (AC-pp, AC-dd, AC-nn, AC-dn)}
The Allen-Cahn equation models phase separation driven by a double-well potential,
\begin{equation}
  u_t = \varepsilon^2 u_{xx} + \lambda (u - u^3),
\end{equation}
where $u$ is the phase field, $\varepsilon$ the interface width and $\lambda$ the reaction rate. AC-pp is periodic;
the wall cases impose Dirichlet values $g$, Neumann slopes $s$, or Dirichlet on the left and Neumann on the right,
drawn once per operator. Reference: Fourier with ETDRK4 (pp); Legendre-Galerkin with ETDRK4 and step
$2\times10^{-3}$ (walls). The coefficient sets are given in Table~\ref{tab:par-allencahn1d}.
\begin{table}[H]
  \centering\small
  \caption{\textbf{1D, Allen-Cahn.} Coefficient sets in distribution (ID) and out of distribution (OD), one block per case. Bold: the coefficients that the OD operators move outside the training range; the others keep their ID set.}
  \label{tab:par-allencahn1d}
  \vspace{4pt}
  \begin{tabular}{llll}
  \toprule
  Case & Parameter & ID & OD \\
  \midrule
  AC-pp & $\varepsilon^2$ & $\mathcal{L}[10^{-4},10^{-3}]$ & {\boldmath$\mathcal{L}[7.94\times10^{-5},10^{-4})\cup\mathcal{L}(10^{-3},1.26\times10^{-3}]$} \\
   & $\lambda$ & $\mathcal{L}[2.5,10]$ & $\mathcal{L}[2.5,10]$ \\
  \midrule\midrule
  AC-dd & $\varepsilon^2$ & $\mathcal{L}[0.0045,0.045]$ & {\boldmath$\mathcal{L}[0.00357,0.0045)\cup\mathcal{L}(0.045,0.0567]$} \\
   & $\lambda$ & $\mathcal{L}[1,3]$ & $\mathcal{L}[1,3]$ \\
   & $g_L$ & $\mathcal{U}[-0.9,0.9]$ & $\mathcal{U}[-0.9,0.9]$ \\
   & $g_R$ & $\mathcal{U}[-0.9,0.9]$ & $\mathcal{U}[-0.9,0.9]$ \\
  \midrule\midrule
  AC-nn & $\varepsilon^2$ & $\mathcal{L}[0.0045,0.045]$ & {\boldmath$\mathcal{L}[0.00357,0.0045)\cup\mathcal{L}(0.045,0.0567]$} \\
   & $\lambda$ & $\mathcal{L}[1,3]$ & $\mathcal{L}[1,3]$ \\
   & $s_L$ & $\mathcal{U}[-1,1]$ & $\mathcal{U}[-1,1]$ \\
   & $s_R$ & $\mathcal{U}[-1,1]$ & $\mathcal{U}[-1,1]$ \\
  \midrule\midrule
  AC-dn & $\varepsilon^2$ & $\mathcal{L}[0.0045,0.045]$ & {\boldmath$\mathcal{L}[0.00357,0.0045)\cup\mathcal{L}(0.045,0.0567]$} \\
   & $\lambda$ & $\mathcal{L}[1,3]$ & $\mathcal{L}[1,3]$ \\
   & $g_L$ & $\mathcal{U}[-0.9,0.9]$ & $\mathcal{U}[-0.9,0.9]$ \\
   & $s_R$ & $\mathcal{U}[-1,1]$ & $\mathcal{U}[-1,1]$ \\
  \bottomrule
  \end{tabular}
\end{table}

\paragraph{Kuramoto-Sivashinsky (KS)}
The KS equation models chaotic flame fronts, with long waves destabilized by anti-diffusion and short waves damped
by hyperdiffusion,
\begin{equation}
  u_t + a u u_x + b u_{xx} + g u_{xxxx} = 0, \qquad x \text{ periodic},
\end{equation}
where $a=6.25/\pi$ and $b=100/(16^2\pi^2)$ are fixed (the standard KS benchmark rescaled from period $2\pi$ to
period 2) and $g$ is the hyperdiffusion coefficient. Reference: Fourier with ETDRK4
and step $5\times10^{-5}$, 501 frames. The coefficient sets are given in Table~\ref{tab:par-kuramotosivashinsky1d}.
\begin{table}[H]
  \centering\small
  \caption{\textbf{1D, Kuramoto-Sivashinsky.} Coefficient sets in distribution (ID) and out of distribution (OD). Bold: the coefficients that the OD operators move outside the training range; the others keep their ID set.}
  \label{tab:par-kuramotosivashinsky1d}
  \vspace{4pt}
  \begin{tabular}{lll}
  \toprule
  Parameter & ID & OD \\
  \midrule
  $g$ & $\mathcal{L}[0.470,1.25]\times10^{-4}$ & {\boldmath$\mathcal{L}[0.426,0.470)\times10^{-4}\cup\mathcal{L}(1.25,1.38]\times10^{-4}$} \\
  \bottomrule
  \end{tabular}
\end{table}

\paragraph{Cahn-Hilliard (CH)}
The Cahn-Hilliard equation models conserved phase separation,
\begin{equation}
  u_t = M\left(-\varepsilon^2 u_{xxxx} - u_{xx} + (u^3)_{xx}\right), \qquad x \text{ periodic},
\end{equation}
where $M$ is the mobility and $\varepsilon$ the interface width; $M=4\varepsilon^2\rho$, where $\rho$ is the fastest
linear growth rate. Reference: Fourier with ETDRK4 and step $10^{-4}$. The coefficient sets are given in Table~\ref{tab:par-cahnhilliard1d}.
\begin{table}[H]
  \centering\small
  \caption{\textbf{1D, Cahn-Hilliard.} Coefficient sets in distribution (ID) and out of distribution (OD). Bold: the coefficients that the OD operators move outside the training range; the others keep their ID set.}
  \label{tab:par-cahnhilliard1d}
  \vspace{4pt}
  \begin{tabular}{lll}
  \toprule
  Parameter & ID & OD \\
  \midrule
  $\varepsilon^2$ & $\mathcal{L}[2\times10^{-4},2\times10^{-3}]$ & {\boldmath$\mathcal{L}[1.59,2)\times10^{-4}\cup\mathcal{L}(2,2.52]\times10^{-3}$} \\
  $\rho$ & $\mathcal{L}[4,16]$ & $\mathcal{L}[4,16]$ \\
  \bottomrule
  \end{tabular}
\end{table}

\paragraph{Swift-Hohenberg (SH)}
The Swift-Hohenberg equation models pattern formation at a preferred wavenumber,
\begin{equation}
  u_t = r u - s\left(1 + q^{-2}\partial_{xx}\right)^2 u - u^3, \qquad x \text{ periodic},
\end{equation}
where $r$ is the control parameter, $q$ the preferred wavenumber and $s=20$ a fixed rate. Reference: Fourier with
ETDRK4. The coefficient sets are given in Table~\ref{tab:par-swifthohenberg1d}.
\begin{table}[H]
  \centering\small
  \caption{\textbf{1D, Swift-Hohenberg.} Coefficient sets in distribution (ID) and out of distribution (OD). Bold: the coefficients that the OD operators move outside the training range; the others keep their ID set.}
  \label{tab:par-swifthohenberg1d}
  \vspace{4pt}
  \begin{tabular}{lll}
  \toprule
  Parameter & ID & OD \\
  \midrule
  $r$ & $\mathcal{L}[2,8]$ & {\boldmath$\mathcal{L}[1.74,2)\cup\mathcal{L}(8,9.19]$} \\
  $q$ & $\mathcal{L}[3\pi,10\pi]$ & $\mathcal{L}[3\pi,10\pi]$ \\
  \bottomrule
  \end{tabular}
\end{table}

\paragraph{Fractional Burgers (FBg)}
The fractional Burgers equation replaces the diffusion of Burgers with a fractional Laplacian,
\begin{equation}
  u_t + u u_x = -\nu (-\partial_{xx})^{\alpha/2} u, \qquad x \text{ periodic},
\end{equation}
where $(-\partial_{xx})^{\alpha/2}$ has Fourier symbol $|k|^\alpha$ (with $k=\pi n$), $\alpha$ is the fractional
order and $\nu=k_c^{1-\alpha}$, so that dissipation balances the advection of a unit amplitude at wavenumber $k_c$
($\alpha=2$ recovers Burgers with $\nu=1/k_c$). Reference: Fourier with ETDRK4. The coefficient sets are given in Table~\ref{tab:par-fractionalburgers1d}.
\begin{table}[H]
  \centering\small
  \caption{\textbf{1D, Fractional Burgers.} Coefficient sets in distribution (ID) and out of distribution (OD). Bold: the coefficients that the OD operators move outside the training range; the others keep their ID set.}
  \label{tab:par-fractionalburgers1d}
  \vspace{4pt}
  \begin{tabular}{lll}
  \toprule
  Parameter & ID & OD \\
  \midrule
  $k_c$ & $\mathcal{L}[10,200]$ & {\boldmath$\mathcal{L}[7.41,10)\cup\mathcal{L}(200,270]$} \\
  $\alpha$ & $\mathcal{U}[1.3,2]$ & $\mathcal{U}[1.3,2]$ \\
  \bottomrule
  \end{tabular}
\end{table}

\paragraph{Fractional KdV (FKdV)}
The fractional KdV equation replaces the third derivative of KdV with a fractional dispersion,
\begin{equation}
  u_t + u u_x - \delta |D|^\alpha u_x = 0, \qquad x \text{ periodic},
\end{equation}
where $|D|$ has Fourier symbol $|k|$, $\alpha$ is the fractional order ($\alpha=2$ recovers KdV and $\alpha=1$ the
Benjamin-Ono equation) and $\delta=\mu^2\,30^{2-\alpha}$, with $\mu$ the dispersive length, so that the dispersion at $k=30$ equals that of KdV with
$\delta=\mu^2$. Reference: Fourier with ETDRK4. The coefficient sets are given in Table~\ref{tab:par-fractionalkdv1d}.
\begin{table}[H]
  \centering\small
  \caption{\textbf{1D, Fractional KdV.} Coefficient sets in distribution (ID) and out of distribution (OD). Bold: the coefficients that the OD operators move outside the training range; the others keep their ID set.}
  \label{tab:par-fractionalkdv1d}
  \vspace{4pt}
  \begin{tabular}{lll}
  \toprule
  Parameter & ID & OD \\
  \midrule
  $\mu$ & $\mathcal{L}[0.022,0.1]$ & {\boldmath$\mathcal{L}[0.0189,0.022)\cup\mathcal{L}(0.1,0.116]$} \\
  $\alpha$ & $\mathcal{U}[1,2]$ & $\mathcal{U}[1,2]$ \\
  \bottomrule
  \end{tabular}
\end{table}

\subsubsection{2D problems}

Below, $\mathbf{u}=(\psi_y,-\psi_x)$ is the velocity of the streamfunction $\psi$, and $\omega=-\Delta\psi$ the
vorticity. The OD operators draw one of the marked coefficients from its OD set (one shear-layer operator has
both outside).

\paragraph{Navier-Stokes (NS)}
The forced 2D Navier-Stokes equations in vorticity form, on $(x,y)\in[0,1)^2$ with periodic boundaries,
\begin{equation}
  \omega_t + \mathbf{u}\cdot\nabla\omega = \nu\Delta\omega + f, \qquad
  f = A\left[\sin 2\pi k_f(x+y) + \cos 2\pi k_f(x+y)\right],
\end{equation}
where $\nu$ is the viscosity, $A$ the forcing amplitude and $k_f$ the forcing wavenumber. Initial states are random
vorticity fields with $|\mathbf{k}|\le10$ and rms in $\mathcal{L}[0.5,2]$. Reference: Fourier pseudo-spectral with
$|\mathbf{k}|\le63$ and 3/2-rule products on a $192^2$ grid, integrating-factor RK4 with nominal step 0.01 and a CFL
guard; runs of 201 frames with spacing 0.05. The coefficient sets are given in Table~\ref{tab:par-navierstokes2d}.
\begin{table}[H]
  \centering\small
  \caption{\textbf{2D, Navier-Stokes.} Coefficient sets in distribution (ID) and out of distribution (OD). Bold: the coefficients that the OD operators move outside the training range; the others keep their ID set.}
  \label{tab:par-navierstokes2d}
  \vspace{4pt}
  \begin{tabular}{lll}
  \toprule
  Parameter & ID & OD \\
  \midrule
  $\nu$ & $\mathcal{L}[1.5,10]\times10^{-4}$ & {\boldmath$\mathcal{L}[1.25,1.5)\times10^{-4}\cup\mathcal{L}(10,15]\times10^{-4}$} \\
  $A$ & $\mathcal{U}[0.05,0.2]$ & {\boldmath$\mathcal{U}(0.2,0.3]$} \\
  $k_f$ & $\{1,2\}$ & $\{1,2\}$ \\
  \bottomrule
  \end{tabular}
\end{table}

\paragraph{Shear layer (SL)}
Two perturbed shear layers roll up and mix a passive scalar, on $[0,1)^2$ with periodic boundaries,
\begin{equation}
  \omega_t + \mathbf{u}\cdot\nabla\omega = \frac{1}{Re}\Delta\omega, \qquad
  c_t + \mathbf{u}\cdot\nabla c = \frac{1}{Re\,Sc}\Delta c,
\end{equation}
where $c$ is the scalar, $Re$ the Reynolds number based on the velocity jump and the period, and $Sc$ the Schmidt
number. Initial states are two Gaussian layers with random width, gap and displacement, with $c\approx1$ between
them. Reference: Fourier pseudo-spectral as for Navier-Stokes, integrating-factor RK4 with step
$2.5\times10^{-3}$; 51 frames with spacing 0.1. The coefficient sets are given in Table~\ref{tab:par-shearlayer2d}.
\begin{table}[H]
  \centering\small
  \caption{\textbf{2D, Shear layer.} Coefficient sets in distribution (ID) and out of distribution (OD). Bold: the coefficients that the OD operators move outside the training range; the others keep their ID set.}
  \label{tab:par-shearlayer2d}
  \vspace{4pt}
  \begin{tabular}{lll}
  \toprule
  Parameter & ID & OD \\
  \midrule
  $Re$ & $\mathcal{L}[1000,2000]$ & {\boldmath$\mathcal{L}[769,1000)\cup\mathcal{L}(2000,2400]$} \\
  $Sc$ & $\mathcal{L}[0.5,2]$ & {\boldmath$\mathcal{L}[0.4,0.5)\cup\mathcal{L}(2,2.5]$} \\
  \bottomrule
  \end{tabular}
\end{table}

\paragraph{Rayleigh-B\'enard (RB)}
Boussinesq convection between a hot bottom and a cold top wall, in free-fall units, on $x\in[0,2)$ periodic and
$y\in[0,1]$,
\begin{equation}
  \omega_t + \mathbf{u}\cdot\nabla\omega = \sqrt{Pr/Ra}\,\Delta\omega + T_x, \qquad
  T_t + \mathbf{u}\cdot\nabla T = \frac{1}{\sqrt{Ra\,Pr}}\nabla^2 T,
\end{equation}
with no slip, $\psi=\psi_y=0$, and $T=T_b$ at $y=0$, $T=T_t$ at $y=1$. Here $T$ is the temperature, $Ra$ the
Rayleigh number for a unit temperature difference, $Pr=1$ the Prandtl number, $\Delta T=T_b-T_t$ the wall
difference (so $Ra\,\Delta T$ is the effective Rayleigh number) and $T_m=(T_b+T_t)/2$ the mean wall temperature,
which only shifts the conductive profile. Initial states are random temperature and balanced velocity
perturbations, advanced for 2 time units before storage. Reference: Fourier in $x$ ($|k|\le63$) and
Shen-Legendre Galerkin in $y$ (128 functions), ETDRK4 with a step between $1/90$ and $1/40$ set by the operator;
runs of 201 frames with spacing 0.1. The coefficient sets are given in Table~\ref{tab:par-rayleighbenard2d}.
\begin{table}[H]
  \centering\small
  \caption{\textbf{2D, Rayleigh-B\'enard.} Coefficient sets in distribution (ID) and out of distribution (OD). Bold: the coefficients that the OD operators move outside the training range; the others keep their ID set.}
  \label{tab:par-rayleighbenard2d}
  \vspace{4pt}
  \begin{tabular}{lll}
  \toprule
  Parameter & ID & OD \\
  \midrule
  $Ra\,\Delta T$ & $\mathcal{L}[0.5,3]\times10^{5}$ & {\boldmath$\mathcal{L}[0.3,0.5)\times10^{5}\cup\mathcal{L}(3,4.5]\times10^{5}$} \\
  $\Delta T$ & $\mathcal{L}[0.5,1.5]$ & $\mathcal{L}[0.5,1.5]$ \\
  $T_m$ & $\mathcal{U}[-0.5,0.5]$ & $\mathcal{U}[-0.5,0.5]$ \\
  \bottomrule
  \end{tabular}
\end{table}

\paragraph{Lid-driven cavity (LDC)}
Flow in a square cavity driven by a moving lid, on $[-1,1]^2$,
\begin{equation}
  \omega_t + \mathbf{u}\cdot\nabla\omega = \nu\Delta\omega, \qquad \nu = 2U_0/Re,
\end{equation}
with $\psi=0$ on all walls, $\partial_n\psi=0$ on the side and bottom walls, and the lid $\psi_y=U(x)$ at $y=1$,
$U(x)=U_0(1-x^2)^2(1+a x)$. Here $Re$ is the Reynolds number based on the side length, $U_0$ the lid speed and $a$
the lid asymmetry. Initial states are the lid lifting plus random eddies. Reference: Shen-Legendre biharmonic
Galerkin with $128\times128$ functions and exact quadrature, ETDRK4 with step $5\times10^{-3}$; 51 frames with
spacing 0.2. The coefficient sets are given in Table~\ref{tab:par-liddrivencavity2d}.
\begin{table}[H]
  \centering\small
  \caption{\textbf{2D, Lid-driven cavity.} Coefficient sets in distribution (ID) and out of distribution (OD). Bold: the coefficients that the OD operators move outside the training range; the others keep their ID set.}
  \label{tab:par-liddrivencavity2d}
  \vspace{4pt}
  \begin{tabular}{lll}
  \toprule
  Parameter & ID & OD \\
  \midrule
  $Re$ & $\mathcal{L}[100,3000]$ & {\boldmath$\mathcal{L}(3000,3750]$} \\
  $U_0$ & $\mathcal{U}[0.5,1.5]$ & $\mathcal{U}[0.5,1.5]$ \\
  $a$ & $\mathcal{U}[-0.5,0.5]$ & $\mathcal{U}[-0.5,0.5]$ \\
  \bottomrule
  \end{tabular}
\end{table}

\paragraph{Porous convection (PC)}
Darcy-Boussinesq convection in a porous layer heated from below, in units of the layer height and the diffusion
time, on $x\in[0,2)$ periodic and $y\in[0,1]$,
\begin{equation}
  T_t + \mathbf{u}\cdot\nabla T = \nabla^2 T, \qquad \Delta\psi = -Ra\,T_x,
\end{equation}
with impermeable walls, $\psi=0$, and $T=T_b$ at $y=0$, $T=T_t$ at $y=1$. Here $Ra$ is the Rayleigh-Darcy number for
a unit temperature difference, $\Delta T=T_b-T_t$ and $T_m=(T_b+T_t)/2$. Initial states are random temperature
perturbations. Reference: Fourier in $x$ ($|k|\le63$) and Shen-Legendre Galerkin in $y$ (128 functions), ETDRK4
with a step between $1.6\times10^{-5}$ and $1.25\times10^{-4}$ set by the operator; 51 frames with spacing 0.002. The coefficient sets are given in Table~\ref{tab:par-porousconvection2d}.
\begin{table}[H]
  \centering\small
  \caption{\textbf{2D, Porous convection.} Coefficient sets in distribution (ID) and out of distribution (OD). Bold: the coefficients that the OD operators move outside the training range; the others keep their ID set.}
  \label{tab:par-porousconvection2d}
  \vspace{4pt}
  \begin{tabular}{lll}
  \toprule
  Parameter & ID & OD \\
  \midrule
  $Ra\,\Delta T$ & $\mathcal{L}[60,500]$ & {\boldmath$\mathcal{L}[48,57]\cup\mathcal{L}[520,600]$} \\
  $\Delta T$ & $\mathcal{U}[0.5,2]$ & $\mathcal{U}[0.5,2]$ \\
  $T_m$ & $\mathcal{U}[-0.5,0.5]$ & $\mathcal{U}[-0.5,0.5]$ \\
  \bottomrule
  \end{tabular}
\end{table}

\paragraph{Flow past a body (Cyl)}
The incompressible flow past a fixed body in a uniform stream, in vorticity form,
\begin{equation}
  \omega_t + \mathbf{u}\cdot\nabla\omega = \frac{1}{Re}\,\Delta\omega,
  \label{eq:prob-body}
\end{equation}
where $Re$ is the Reynolds number based on the chord and the speed of the stream, both equal to one. The stream has
the angle $\alpha$ to the $x$ axis. The body is the image of a circle under the conformal map
\eqref{eq:body-map} of \ref{app:mapped}, a Joukowski transform of the circle $|\zeta - sC_0| = R_0$. The constants are $\Lambda = 1$, $C_0 = -0.03 + 0.046\,i$ and
$R_0 = |\Lambda - C_0| + 0.1$, and the scale $S(s)$ and the shift $z_0(s)$ give the body chord 1, centred at the
origin. The shape parameter $s$ moves the body from the circle of diameter 1 ($s = 0$) to a rounded airfoil
($s = 1$) with a thickness of 12.4\% and a camber of 2\% of the chord. Notice that the Joukowski singular point
$s\Lambda$ lies inside the circle for every $s$, so that the map is smooth and the trailing edge is rounded. The
body has no slip, and the domain extends to a circle of radius 100, on which the flow is the potential flow past the
body; beyond radius 11, a damping layer absorbs the wake. Initial states are the steady flow, computed by selective
frequency damping, plus a small random perturbation, with amplitude in $\mathcal{L}[0.01,0.1]$. In part of the runs,
the flow first develops shedding for 60 time units before the perturbation. Most runs develop vortex shedding, while
thin bodies at small angles stay steady. Reference: Fourier in $\theta$ ($|k|\le127$) and 320 Shen-Legendre
functions in $\xi$ on the mapped ring, ETDRK4 with step $6.25\times10^{-3}$; frames with spacing 0.125. The
coefficient sets are given in Table~\ref{tab:par-body2d}.
\begin{table}[H]
  \centering\small
  \caption{\textbf{2D, Flow past a body.} Coefficient sets in distribution (ID) and out of distribution (OD). Bold: the coefficients that the OD operators move outside the training range; the others keep their ID set.}
  \label{tab:par-body2d}
  \vspace{4pt}
  \begin{tabular}{lll}
  \toprule
  Parameter & ID & OD \\
  \midrule
  $s$ & $\mathcal{U}[0,1]$ & $\mathcal{U}[0,1]$ \\
  $Re$ & $\mathcal{U}[100,300]$ & $\mathcal{U}[100,300]$ \\
  $\alpha$ & $\mathcal{U}[0^\circ,30^\circ]$ & {\boldmath$\mathcal{U}[35^\circ,40^\circ]$} \\
  \bottomrule
  \end{tabular}
\end{table}

\subsubsection{3D problems}

Unless stated, the domain is $\mathbf{x}\in[0,1)^3$ with periodic boundaries. Two steady forcing shapes recur:
the Arnold-Beltrami-Childress (ABC) flow, a three-dimensional array of helical cells, and the Kolmogorov flow, a
single shear mode that pushes $u$ in alternating bands along $y$. A case without forcing is called unforced.

\paragraph{Burgers (Bg3D)}
The forced 3D Burgers equation, without pressure and without a divergence constraint,
\begin{equation}
  \mathbf{u}_t + (\mathbf{u}\cdot\nabla)\mathbf{u} = \nu\Delta\mathbf{u} + \mathbf{f}(\mathbf{x}),
\end{equation}
where $\mathbf{u}$ is the velocity, $\nu$ the viscosity and $\mathbf{f}$ a steady forcing of amplitude $A_f$, one of
\begin{itemize}
  \item unforced (one quarter of the operators): $\mathbf{f}=0$;
  \item ABC: $\mathbf{f}=A_f(\sin Z+\cos Y,\ \sin X+\cos Z,\ \sin Y+\cos X)$;
  \item Kolmogorov: $\mathbf{f}=A_f(\sin Y,0,0)$;
\end{itemize}
with $X=2\pi k_f(x-x_0)$, and likewise $Y$ and $Z$, where $k_f$ is the forcing wavenumber and $x_0,y_0,z_0$ are
random shifts. Initial states
are random fields with $|\mathbf{k}|\le8$, mixing solenoidal and potential parts. Reference: Fourier
pseudo-spectral on $64^3$ with the 2/3 rule, integrating-factor RK4 with step $1/512$; 201 frames with spacing
$1/256$. OD operators move either $\nu$ or $A_f$ outside its range, never both; those that move $A_f$ have
$\nu\in\mathcal{L}[0.02,0.05]$. The coefficient sets are given in Table~\ref{tab:par-burgers3d}.
\begin{table}[H]
  \centering\small
  \caption{\textbf{3D, Burgers.} Coefficient sets in distribution (ID) and out of distribution (OD), one block per case. Bold: the coefficients that the OD operators move outside the training range; the others keep their ID set.}
  \label{tab:par-burgers3d}
  \vspace{4pt}
  \begin{tabular}{llll}
  \toprule
  Case & Parameter & ID & OD \\
  \midrule
  unforced & $\nu$ & $\mathcal{L}[0.012,0.05]$ & {\boldmath$\mathcal{L}(0.05,0.075]$} \\
  \midrule\midrule
  ABC & $\nu$ & $\mathcal{L}[0.012,0.05]$ & {\boldmath$\mathcal{L}(0.05,0.075]$} \\
   & $A_f$ & $\mathcal{L}[0.1,0.5]$ & {\boldmath$\mathcal{L}(0.5,0.75]$} \\
   & $k_f$ & $\{1,2\}$ & $\{1,2\}$ \\
   & $x_0,y_0,z_0$ & $\mathcal{U}[0,1)$ & $\mathcal{U}[0,1)$ \\
  \midrule\midrule
  Kolmogorov & $\nu$ & $\mathcal{L}[0.012,0.05]$ & {\boldmath$\mathcal{L}(0.05,0.075]$} \\
   & $A_f$ & $\mathcal{L}[0.1,0.5]$ & {\boldmath$\mathcal{L}(0.5,0.75]$} \\
   & $k_f$ & $\{1,2\}$ & $\{1,2\}$ \\
   & $x_0,y_0,z_0$ & $\mathcal{U}[0,1)$ & $\mathcal{U}[0,1)$ \\
  \bottomrule
  \end{tabular}
\end{table}

\paragraph{Advection-diffusion (AD3D)}
A scalar is carried by a steady uniform drift plus ABC cells and diffuses,
\begin{equation}
  \begin{gathered}
  c_t + \mathbf{a}\cdot\nabla c = D\Delta c, \\
  \mathbf{a} = \mathbf{U} + \left(A\sin 2\pi z + C\cos 2\pi y,\ B\sin 2\pi x + A\cos 2\pi z,\
  C\sin 2\pi y + B\cos 2\pi x\right),
  \end{gathered}
\end{equation}
where $c$ is the scalar, $\mathbf{U}=(U_x,U_y,U_z)$ the uniform drift, $A,B,C$ the cell amplitudes and $D$ the
diffusivity. Three cases switch the parts of $\mathbf{a}$ on or off: mixed, with drift and cells (60\% of the
operators); drift only, with $A=B=C=0$ (20\%); and cells only, with $\mathbf{U}=0$ (20\%). Initial states are zero-mean random fields with $\max|c|=1$. Reference: Fourier
pseudo-spectral on $96^3$ ($64^3$ for drift only) with the 2/3 rule, integrating-factor RK4 with one step of
$1/1152$ per frame; 401 frames. Each OD operator moves exactly one of $D$, $U_x$ or $A$ outside its range. The coefficient sets are given in Table~\ref{tab:par-advectiondiffusion3d}.
\begin{table}[H]
  \centering\small
  \caption{\textbf{3D, Advection-diffusion.} Coefficient sets in distribution (ID) and out of distribution (OD), one block per case. Bold: the coefficients that the OD operators move outside the training range; the others keep their ID set.}
  \label{tab:par-advectiondiffusion3d}
  \vspace{4pt}
  \begin{tabular}{llll}
  \toprule
  Case & Parameter & ID & OD \\
  \midrule
  mixed & $D$ & $\mathcal{L}[0.004,0.03]$ & {\boldmath$\mathcal{L}[0.00267,0.004)\cup\mathcal{L}(0.03,0.045]$} \\
   & $U_x$ & $\mathcal{U}[-1.25,1.25]$ & {\boldmath$|U_x|\in\mathcal{U}(1.25,1.56]$} \\
   & $U_y,U_z$ & $\mathcal{U}[-1.25,1.25]$ & $\mathcal{U}[-1.25,1.25]$ \\
   & $A$ & $\mathcal{U}[0,1]$ & {\boldmath$\mathcal{U}(1,1.25]$} \\
   & $B,C$ & $\mathcal{U}[0,1]$ & $\mathcal{U}[0,1]$ \\
  \midrule\midrule
  drift only & $D$ & $\mathcal{L}[0.004,0.03]$ & {\boldmath$\mathcal{L}(0.03,0.045]$} \\
   & $U_x$ & $\mathcal{U}[-1.25,1.25]$ & {\boldmath$|U_x|\in\mathcal{U}(1.25,1.56]$} \\
   & $U_y,U_z$ & $\mathcal{U}[-1.25,1.25]$ & $\mathcal{U}[-1.25,1.25]$ \\
  \midrule\midrule
  cells only & $D$ & $\mathcal{L}[0.004,0.03]$ & {\boldmath$\mathcal{L}[0.00267,0.004)\cup\mathcal{L}(0.03,0.045]$} \\
   & $A$ & $\mathcal{U}[0,1]$ & {\boldmath$\mathcal{U}(1,1.25]$} \\
   & $B,C$ & $\mathcal{U}[0,1]$ & $\mathcal{U}[0,1]$ \\
  \bottomrule
  \end{tabular}
\end{table}

\paragraph{Navier-Stokes (NS3D)}
The forced incompressible Navier-Stokes equations,
\begin{equation}
  \mathbf{u}_t + (\mathbf{u}\cdot\nabla)\mathbf{u} = -\nabla p + \nu\Delta\mathbf{u} + A_f\,\mathbf{g}(\mathbf{x}),
  \qquad \nabla\cdot\mathbf{u} = 0,
\end{equation}
where $\mathbf{u}$ is the velocity, $p$ the pressure, $\nu$ the viscosity and $\mathbf{g}$ a steady forcing of unit
rms, one of
\begin{itemize}
  \item unforced: $\mathbf{g}=0$;
  \item Taylor-Green: $\mathbf{g}=2(\sin X\cos Y\cos Z,\ -\cos X\sin Y\cos Z,\ 0)$, an array of counter-rotating
  vortices;
  \item ABC: $\mathbf{g}=(a\sin Z+c\cos Y,\ b\sin X+a\cos Z,\ c\sin Y+b\cos X)$, with $a^2+b^2+c^2=1$;
  \item Kolmogorov: $\mathbf{g}=\sqrt2(\sin Y,0,0)$;
\end{itemize}
with $X=2\pi(x-x_0)$, and likewise $Y$ and $Z$, where $x_0,y_0,z_0$ are random shifts. The amplitude is
$A_f=U_s\,\nu|\mathbf{K}_f|^2$, where $U_s$ is the rms speed of the laminar forced flow and
$|\mathbf{K}_f|^2=3(2\pi)^2$ for Taylor-Green and $(2\pi)^2$ otherwise. In training, the operators split evenly
over the three forcings, with one in ten unforced. Initial states mix a generalized Taylor-Green vortex and a random field with
$|\mathbf{k}|\le4$. Reference: Fourier pseudo-spectral on $64^3$ with the 2/3 rule and Leray projection,
integrating-factor RK4 with nominal step $2.5\times10^{-3}$ and a CFL guard; 401 frames with spacing 0.00375. Forced
OD operators move both $\nu$ and $U_s$ outside their ranges; unforced ones move only $\nu$. The coefficient sets are given in Table~\ref{tab:par-navierstokes3d}.
\begin{table}[H]
  \centering\small
  \caption{\textbf{3D, Navier-Stokes.} Coefficient sets in distribution (ID) and out of distribution (OD), one block per case. Bold: the coefficients that the OD operators move outside the training range; the others keep their ID set.}
  \label{tab:par-navierstokes3d}
  \vspace{4pt}
  \begin{tabular}{llll}
  \toprule
  Case & Parameter & ID & OD \\
  \midrule
  unforced & $\nu$ & $\mathcal{L}[0.01,0.025]$ & {\boldmath$\mathcal{L}[0.009,0.01)\cup\mathcal{L}(0.025,0.031]$} \\
  \midrule\midrule
  Taylor-Green & $\nu$ & $\mathcal{L}[0.01,0.025]$ & {\boldmath$\mathcal{L}[0.009,0.01)\cup\mathcal{L}(0.025,0.031]$} \\
   & $U_s$ & $\mathcal{U}[0.05,0.15]$ & {\boldmath$\mathcal{U}[0.15,0.1875]$} \\
   & $x_0,y_0,z_0$ & $\mathcal{U}[0,1)$ & $\mathcal{U}[0,1)$ \\
  \midrule\midrule
  ABC & $\nu$ & $\mathcal{L}[0.01,0.025]$ & {\boldmath$\mathcal{L}[0.009,0.01)\cup\mathcal{L}(0.025,0.031]$} \\
   & $U_s$ & $\mathcal{U}[0.1,0.3]$ & {\boldmath$\mathcal{U}[0.3,0.375]$} \\
   & $x_0,y_0,z_0$ & $\mathcal{U}[0,1)$ & $\mathcal{U}[0,1)$ \\
   & $(a,b,c)$ & random unit vector & random unit vector \\
  \midrule\midrule
  Kolmogorov & $\nu$ & $\mathcal{L}[0.01,0.025]$ & {\boldmath$\mathcal{L}[0.009,0.01)\cup\mathcal{L}(0.025,0.031]$} \\
   & $U_s$ & $\mathcal{U}[0.1,0.3]$ & {\boldmath$\mathcal{U}[0.3,0.375]$} \\
   & $x_0,y_0,z_0$ & $\mathcal{U}[0,1)$ & $\mathcal{U}[0,1)$ \\
  \bottomrule
  \end{tabular}
\end{table}

\paragraph{Rayleigh-B\'enard, high and low (RB3D)}
Boussinesq convection in free-fall units, on $[0,2)^2$ periodic in $x,y$ and $z\in[0,1]$,
\begin{equation}
  \begin{gathered}
  \mathbf{u}_t + (\mathbf{u}\cdot\nabla)\mathbf{u} = -\nabla p + \sqrt{Pr/Ra}\,\Delta\mathbf{u} + T\mathbf{e}_z,
  \qquad \nabla\cdot\mathbf{u} = 0, \\
  T_t + \mathbf{u}\cdot\nabla T = \frac{1}{\sqrt{Ra\,Pr}}\nabla^2 T,
  \end{gathered}
\end{equation}
with no slip and $T=T_b$ at $z=0$, $T=T_t$ at $z=1$. The symbols are as in 2D, with $Pr=1$. Initial states are
rolls, squares, triads or noise in the temperature with a small random velocity, advanced for 3 (high) or 1.5
(low) time units before storage. Reference: Fourier in $x,y$ ($|k_x|,|k_y|\le21$) and 32 Shen-Legendre functions
in $z$, ETDRK4 with step 0.05; 401 frames with spacing 0.05 (high) and 201 frames with spacing 0.1 (low). The coefficient sets are given in Table~\ref{tab:par-rayleighbenard3d}.
\begin{table}[H]
  \centering\small
  \caption{\textbf{3D, Rayleigh-B\'enard.} Coefficient sets in distribution (ID) and out of distribution (OD), one block per case. Bold: the coefficients that the OD operators move outside the training range; the others keep their ID set.}
  \label{tab:par-rayleighbenard3d}
  \vspace{4pt}
  \begin{tabular}{llll}
  \toprule
  Case & Parameter & ID & OD \\
  \midrule
  high & $Ra\,\Delta T$ & $\mathcal{L}[2.5,6]\times10^{4}$ & {\boldmath$\mathcal{L}[2.0,2.3]\times10^{4}\cup\mathcal{L}[6.5,8]\times10^{4}$} \\
   & $\Delta T$ & $\mathcal{U}[0.8,1.2]$ & $\mathcal{U}[0.8,1.2]$ \\
   & $T_m$ & $\mathcal{U}[-0.5,0.5]$ & $\mathcal{U}[-0.5,0.5]$ \\
  \midrule\midrule
  low & $Ra\,\Delta T$ & $\mathcal{L}[0.4,2.5]\times10^{4}$ & {\boldmath$\mathcal{L}[3.0,3.6]\times10^{3}$} \\
   & $\Delta T$ & $\mathcal{U}[0.8,1.2]$ & $\mathcal{U}[0.8,1.2]$ \\
   & $T_m$ & $\mathcal{U}[-0.5,0.5]$ & $\mathcal{U}[-0.5,0.5]$ \\
  \bottomrule
  \end{tabular}
\end{table}

\paragraph{Channel (Womersley)}
Pulsatile flow through a curved duct, modelled by the unsteady Stokes equations,
\begin{equation}
  Re\,\mathbf{u}_t = -\nabla p + \Delta\mathbf{u}, \qquad \nabla\cdot\mathbf{u} = 0,
  \label{eq:prob-channel}
\end{equation}
with no slip on the wall and the fully developed Womersley profile of the prescribed flow rate at both open ends.
The flow rate is periodic with period $T_c$,
\begin{equation*}
  Q(t)=1+A\left[|h_1|\cos(\omega t+\arg h_1)+|h_2|\cos(2\omega t+\arg h_2)\right], \qquad \omega=2\pi/T_c,
\end{equation*}
with the complex amplitude $h_1$ fixed and $h_2=r|h_1|e^{i(2\arg h_1+\phi)}$, so $r$ sets the sharpness of the
waveform and $\phi$ the phase of its second harmonic. The Womersley number is $\alpha=R_{eq}\sqrt{\omega Re}$, with
$R_{eq}$ the equivalent radius. The wall is a blend $R_\lambda=(1-\lambda)R_{\mathrm{base}}+\lambda R_c$ of the
measured cross-section ($\lambda=0$), the perivascular space of the brain case, and the circle of equal area
($\lambda=1$) on the same curved centreline, rescaled so that every cross-section keeps its area; $\lambda<0$
exaggerates the departure of the measured shape from the circle. Each
trajectory has its own amplitude $A\in\mathcal{U}[0,2]$ and starts at its own time $t_0\in\mathcal{U}[0,T_c)$ of the cycle. Reference: no time
stepping; each harmonic is solved in the frequency domain with a spectral least-squares method on the mapped duct
(polar basis vanishing at the wall in the cross-section, Fourier in angle, Chebyshev along the axis), and the
frames are built analytically; 201 frames over two periods. The coefficient sets are given in Table~\ref{tab:par-channel3d}.
\begin{table}[H]
  \centering\small
  \caption{\textbf{3D, Channel.} Coefficient sets in distribution (ID) and out of distribution (OD). Bold: the coefficients that the OD operators move outside the training range; the others keep their ID set.}
  \label{tab:par-channel3d}
  \vspace{4pt}
  \begin{tabular}{lll}
  \toprule
  Parameter & ID & OD \\
  \midrule
  $\alpha$ & $\mathcal{L}[0.05,10]$ & {\boldmath$\mathcal{L}(10,11]$} \\
  $\lambda$ & $\mathcal{U}[-0.15,1]$ & $\mathcal{U}[-0.15,1]$ \\
  $r$ & $\mathcal{U}[0.1,0.3]$ & $\mathcal{U}[0.1,0.3]$ \\
  $\phi$ & $\mathcal{U}[\pi/2,3\pi/2]$ & $\mathcal{U}[\pi/2,3\pi/2]$ \\
  \bottomrule
  \end{tabular}
\end{table}

\subsection{Experimental data}
\label{app:real-data}

The two experiments of Fig.~\ref{fig:realdata} are given to the frozen models as queries, and no weight is trained
on them. The cylinder wake is read by the 2D model with the encoder fine-tuned on velocity measurements
(\ref{app:inverse-training}), and the brain flow by the 3D model, whose channel family has walls built from the
measured cross-section (\ref{app:synthetic-data}). In both cases the measurements are put in the form of a query as
in the benchmarks (\ref{app:inverse}). Lengths, velocities and times are scaled by the reference quantities of the
family, each measured vector is assigned to the closest of the 11 measurement times of its window, and the
classical refinement uses its exact time. For the cylinder, a fraction of the vectors inside a sampling window is
drawn at each measurement time, and the vectors that are not drawn are used for scoring. For the brain flow, the
split of Boster et al.~\cite{boster2023artificial} is kept, and the cardiac cycle is covered by two half-cycle
windows. The domains enter through the maps of \ref{app:mapped}, and the refinement of the brain flow is the exact
fit of \ref{app:exact-fit}. Table~\ref{tab:real-data} lists the settings. For the cylinder, the refinement fits a single
candidate and keeps the Reynolds number read by OLM, since the sparse and noisy PIV does not constrain it; fitted freely, it rises above the range of OLM's samples without lowering the held-out error.

A few quantities that the benchmarks provide are not given by the experiments, so they are estimated from the
measurements. For the cylinder, the noise level used by the refinement is
\begin{equation}
  \eta = \frac{\big(\langle (\delta^2 u_n)^2 \rangle / 6\big)^{1/2}}{\mathrm{rms}(u)}, \qquad
  \delta^2 u_n = u_{n+1} - 2u_n + u_{n-1},
  \label{eq:real-noise}
\end{equation}
where $u_n$ is a velocity component of the PIV at frame $n$, and the average runs over both components and the
vectors of the sampling window. For white noise of standard deviation $\sigma$, $\delta^2 u_n$ has variance
$6\sigma^2$, so \eqref{eq:real-noise} estimates the noise relative to the signal when the flow changes little between adjacent frames. For the brain flow, the family measures
velocity in units of the mean flow rate, which is not measured, and its frame data contain the rate of change of
the flow rate. Both are taken from the mean measured axial velocity, fitted over the cycle by
\begin{equation}
  g(t) = c_0 + \sum_{k=1}^{2}\big[c_{2k-1}\cos(k\omega t) + c_{2k}\sin(k\omega t)\big], \qquad \omega = 2\pi/T_c,
  \label{eq:real-flow}
\end{equation}
with $T_c$ the cardiac period. The velocities are divided by the mean flow rate $s = c_0\,\pi R_{eq}^2$, with $R_{eq}$ the equivalent
radius in the length unit of the family, and the frame datum of a window starting at $t_s$ is $(T_c/2)\,g'(t_s)/c_0$. The shape parameter $\lambda$
is estimated from points inside the segmented domain. The PTV does not measure $w$, so $w$ enters the encoder as zero and is left out of the misfit
(\ref{app:inverse-cases}). Giving instead the $w$ of the refined solution changes the errors by less than 0.2\%. Finally,
the brain flow is scored as in~\cite{boster2023artificial}. With $\mathbf{u}_i$ the measured in-plane velocity of the
held-out vector $i$ and $\mathbf{e}_i$ the error of the prediction there,
\begin{equation}
  \epsilon_{\mathrm{RMS}} = \left(\frac{\operatorname{mean}_i |\mathbf{e}_i|^2}{\operatorname{mean}_i
  |\mathbf{u}_i|^2}\right)^{1/2}, \qquad
  \epsilon_{\mathrm{med}} = \left(\frac{\operatorname{median}_i |\mathbf{e}_i|^2}{\operatorname{median}_i
  |\mathbf{u}_i|^2}\right)^{1/2}.
  \label{eq:real-error}
\end{equation}
The values given in the text are $\epsilon_{\mathrm{RMS}}$.

\begin{table}[H]
  \centering
  \caption{\textbf{Settings of the experimental queries.} Lengths in $D$, times in $D/V$ for the cylinder.}
  \label{tab:real-data}
  \footnotesize
  \begin{tabular}{lll}
    \toprule
     & \textbf{Cylinder wake} & \textbf{Brain flow} \\
    \midrule
    Measurement & PIV~\cite{sharifi2022benefits}, $\mathrm{Re} = 100$, 400 Hz & PTV~\cite{boster2023artificial}, phase-averaged \\
    Measured & $u, v$ on $56 \times 89$ vectors & $u, v$ on three planes \\
    Model & 2D, velocity encoder, flow past a body & 3D, channel \\
    Windows & one, $T_w = 6.25$ (18.8 PIV frames) & two half cycles \\
    Given & 6.25--75\% of the sampling window, per time & 70\% (9,484 vectors) \\
    Sampling window & $x \le 10$, $|y| \le 2.5$ & whole domain \\
    Scored on & vectors not given, inside and outside the window & 30\% held out (4,065 vectors) \\
    Noise level & $\eta = 8.2\%$, from \eqref{eq:real-noise} & PTV error 1.9 $\mu$m/s (3.7\%)~\cite{boster2023artificial} \\
    Points for $\lambda$ & -- & 20,000 \\
    Time, OLM / rOLM & 40 s / about 2 min & 4.2 min / 5.7 min \\
    \bottomrule
  \end{tabular}
\end{table}

\FloatBarrier
\section{Classical solvers}
\label{app:solvers}

Every problem has one classical solver, which generates the reference data and on which the classical refinement
of every setting is built. In particular, every solver represents the solution by a lifting plus a spectral
expansion,
\begin{equation}
  u(t, \mathbf{x}) = G(t, \mathbf{x}) + \sum_{n} \hat{u}_n(t)\,\psi_n(\mathbf{x}),
  \label{eq:representation}
\end{equation}
where the lifting $G$ carries the boundary data and every function $\psi_n$ of the spatial basis satisfies the
homogeneous boundary conditions. Notice that the periodic and wall conditions then hold exactly, so that the
unknowns reduce to the coefficients $\hat{u}_n(t)$ and to the coefficients $p$ of the equation. The forward solvers
obtain $\hat{u}_n(t)$ by stepping in time from a known state (\ref{app:forward}). The inverse solvers, in contrast,
fit these coefficients to measurements, together with $p$ when it is unknown (\ref{app:inverse-solvers}).

\subsection{Forward solvers}
\label{app:forward}

\subsubsection{General method}
\label{app:forward-general}

The forward solvers project the equation onto the spatial basis by a Galerkin method, which turns it into a
system of ordinary differential equations for the coefficients~\cite{karniadakis2005spectral}. In the periodic
directions, the functions $\psi_n$ are Fourier modes, and the nonlinear terms are computed on the physical grid and
transformed back to the coefficients~\cite[Section~8.7.1]{karniadakis2005spectral}. These products are dealiased,
by truncation with the 2/3 rule (the 1/2 rule for cubic terms) or by padding with the 3/2 rule, so that the modes
outside the basis do not contaminate the retained ones~\cite[Section~6.5.3]{karniadakis2005spectral}. In a
direction with walls, the functions $\psi_n$ are short combinations of Legendre polynomials $L_n$, such as
$\psi_n = L_n + a_n L_{n+1} + b_n L_{n+2}$ for second-order equations, with the coefficients $a_n$ and $b_n$ chosen
so that every $\psi_n$ satisfies the homogeneous wall conditions~\cite{shen1994efficient}. The stream functions
with no-slip walls obey fourth-order equations, and their functions combine $L_n$, $L_{n+2}$ and $L_{n+4}$, so
that the slope also vanishes. The lifting $G$ then
carries the wall values, and the nonlinear terms are integrated by Gauss-Legendre quadrature.

Under this formulation, the coefficients obey
\begin{equation}
  \frac{d\hat{\mathbf{u}}}{dt} = \mathbf{L}(p)\,\hat{\mathbf{u}} + \mathbf{N}(\hat{\mathbf{u}}; p),
  \label{eq:semidiscrete}
\end{equation}
where $\hat{\mathbf{u}}$ collects the coefficients, $\mathbf{L}$ is the linear part and $\mathbf{N}$ the remaining
part, namely the nonlinear terms and the forcing of the boundary data. The linear part carries the highest derivatives, so it would limit the step of an explicit scheme. For this
reason, the solvers use exponential schemes, which integrate $\mathbf{L}$ exactly and $\mathbf{N}$ explicitly,
namely the fourth-order exponential time differencing Runge-Kutta scheme (ETDRK4) or the fourth-order
integrating-factor Runge-Kutta scheme~\cite{cox2002exponential}. The coefficients of ETDRK4 are evaluated by contour
integrals in the complex plane, which avoids the cancellation errors of their direct formulas~\cite{kassam2005fourth}.
With walls, $\mathbf{L}$ is not diagonal in the basis $\psi_n$. However, the solvers diagonalize it in the
eigenbasis of the Galerkin matrices, separately for each wavenumber of the periodic directions, and apply the same
schemes in that basis. Two problems need no time stepping. The 1D advection-diffusion problems with walls,
Eq.~\eqref{eq:prob-ad1d}, are linear, so their solution is advanced by the exact matrix exponential, while the channel is solved in frequency
(\ref{app:mapped}). The resolutions and the steps of each problem are given in \ref{app:problems}.

\subsubsection{Mapped geometries}
\label{app:mapped}

\begin{figure}[H]
  \centering
  \includegraphics[width=\textwidth]{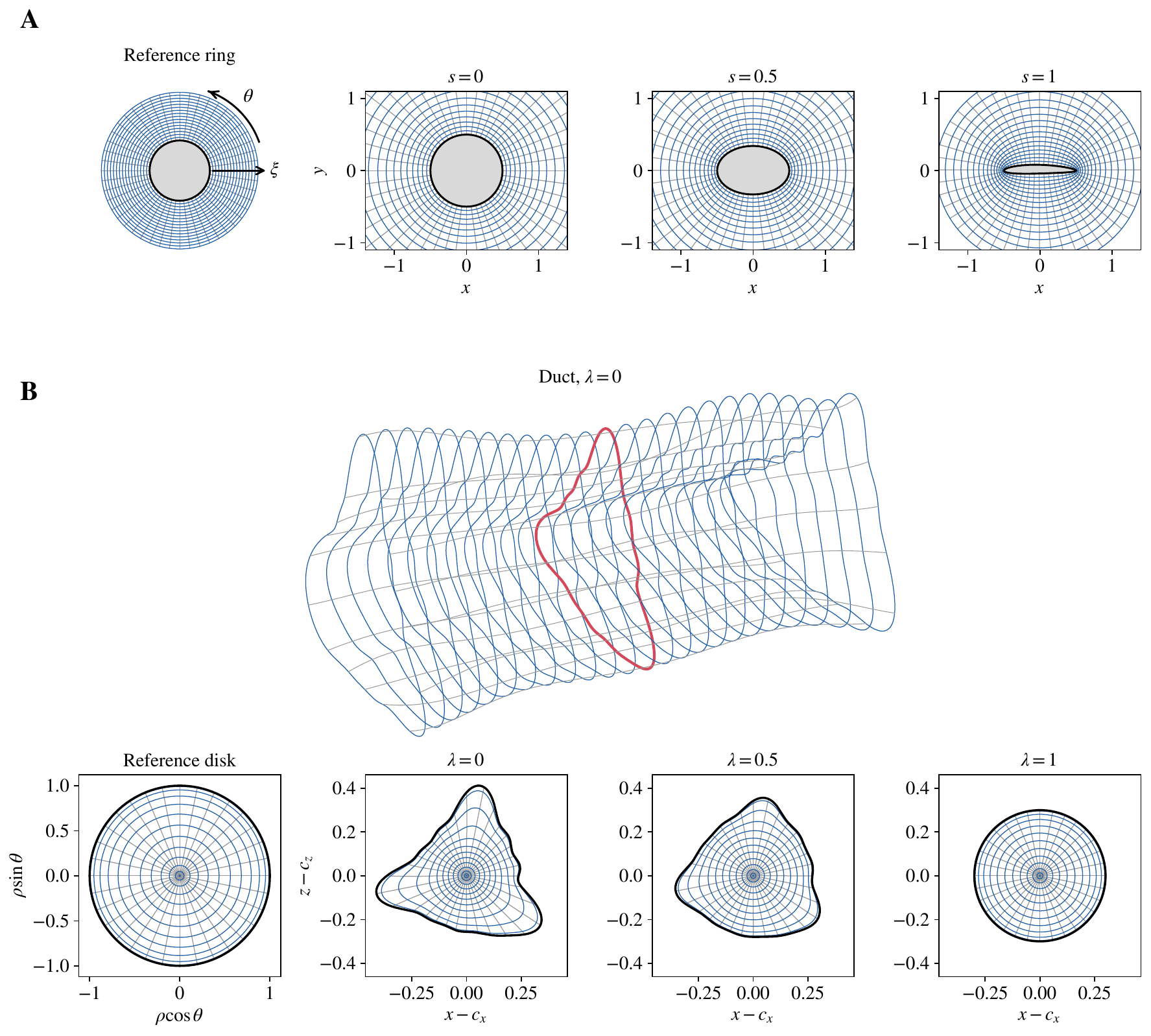}
  \caption{\textbf{Mapped geometries.} (\textbf{A}) Flow past a body: the reference ring, periodic in $\theta$, with the body
  at $\xi = 0$, and its image under the map \eqref{eq:body-map} for $s = 0$, 0.5 and 1. Blue: lines of constant
  $\xi$; grey: lines of constant $\theta$. (\textbf{B}) Channel: the duct for $\lambda = 0$ (red: the cross-section shown
  below), the reference disk of the tube, and the cross-section for $\lambda = 0$, 0.5 and 1, centred at the
  centreline $(c_x, c_z)$. Blue: the circles of constant $\rho$ at the Gauss-Legendre nodes; grey: the rays of
  constant $\theta$; black: the wall.}
  \label{fig:maps}
\end{figure}

Two problems have domains that are not products of intervals, namely the flow past a body and the channel. For
these problems, a map from a reference domain carries the method of \ref{app:forward-general} to the physical
domain, and the metric of the map enters the derivatives~\cite[Section~4.1.3]{karniadakis2005spectral}.
Figure~\ref{fig:maps} shows both maps.

\paragraph{Flow past a body} Equation~\eqref{eq:prob-body} is solved for the stream function. The reference
domain is a ring with coordinates $w = \xi + i\theta$, periodic in $\theta$, and the conformal map
\begin{equation}
  z(w) = S(s)\left(\zeta + \frac{(s\Lambda)^2}{\zeta}\right) - z_0(s), \qquad \zeta = s\,C_0 + R_0\,e^{w},
  \qquad 0 \le \xi \le \xi_{\max}(s),
  \label{eq:body-map}
\end{equation}
sends it to the region outside the body, where $z = x + iy$ is the physical position and the constants are those of
\ref{app:problems}. The inner circle $\xi = 0$ is first mapped to the circle $|\zeta - sC_0| = R_0$, and the
Joukowski transform then turns this circle into the body. Far from the body, $z \approx S R_0 e^{w}$, so the lines of
constant $\xi$ become circles, and $\xi_{\max}(s)$ places the outer one at radius 100. The stream function is
expanded in Fourier modes in $\theta$ and in Shen-Legendre functions of $\rho = 2\xi/\xi_{\max} - 1 \in [-1, 1]$.
Since the map is conformal, it changes the Laplacian only by a factor,
\begin{equation}
  \Delta_z \psi = h\,\Delta_w \psi, \qquad h = \frac{1}{|dz/dw|^2}, \qquad
  \frac{dz}{dw} = S(s)\left(1 - \frac{(s\Lambda)^2}{\zeta^2}\right) R_0\,e^{w},
  \label{eq:body-metric}
\end{equation}
where $\Delta_w = \partial_\xi^2 + \partial_\theta^2$. Notice that $h$ depends on $\theta$ when $s > 0$, so that the
Fourier modes are coupled. To keep the modes
separate in the implicit part, the viscous term with $\max_\theta h$ in place of $h$ is treated implicitly for each
mode by ETDRK4, and the remainder is treated explicitly together with the nonlinear term. The lifting $G$ is the
potential flow past the body, with a thin wall layer that removes its slip velocity, and the damping layer beyond radius 11
damps the difference between the flow and the lifting.

\paragraph{Channel} The unsteady Stokes equations \eqref{eq:prob-channel} are solved on a curved duct. The
reference domain is a straight tube with coordinates $\rho \in [0, 1]$, $\theta \in [0, 2\pi)$ and
$\eta \in [-1, 1]$, and the map sends it to the duct cross-section by cross-section,
\begin{equation}
  x + iz = c(\eta) + R_0\,\rho\,e^{i\theta} + \sum_{m} \rho^{|m| + 8}\, d_m(\eta)\, e^{im\theta},
  \qquad y = Y_0 + \tfrac{1}{2}(\eta + 1)(Y_1 - Y_0),
  \label{eq:channel-map}
\end{equation}
where $c = c_x + i c_z$ is the centreline, $[Y_0, Y_1]$ the extent of the duct along its axis, and $d_m(\eta)$ the
Fourier coefficients of $(R_\lambda(\theta, \eta) - R_0)\,e^{i\theta}$, with $R_\lambda$ the wall of
\ref{app:problems}. At $\rho = 1$, the sum equals $(R_\lambda - R_0)e^{i\theta}$, so the surface $\rho = 1$ lies
exactly on the wall. Near the axis, the map is the scaled disk $R_0\,\rho\,e^{i\theta}$, with
$R_0 = 0.95\,\min R_\lambda$, and every term is a polynomial in $(\rho\cos\theta, \rho\sin\theta)$, so that smooth
fields on the duct remain smooth in the coordinates of the tube. The derivatives in physical space follow from the
Jacobian of \eqref{eq:channel-map}, evaluated at the quadrature nodes. The velocity is expanded in the functions
$(1 - \rho^2)\rho^{|n|} T_j(2\rho^2 - 1)\,e^{in\theta}\,T_b(\eta)$, which vanish on the wall and are regular on the
axis, and the pressure in the same functions without the factor $1 - \rho^2$. Since the flow rate is periodic, the
solution is a sum of the mean and two harmonics, and each harmonic solves one complex Stokes problem, so that no
time stepping is needed. The momentum and continuity equations at Gauss nodes and the conditions on the two end
faces form weighted residual rows, which are solved in the least-squares
sense~\cite[Section~8.5]{karniadakis2005spectral}. The generating solver applies these rows without forming a matrix,
by sum factorization~\cite[Section~4.1.6]{karniadakis2005spectral}, and solves the normal equations by preconditioned
conjugate gradients. The inverse solver instead assembles the normal equations densely and factorizes them
(\ref{app:exact-fit}).

\subsection{Inverse solvers}
\label{app:inverse-solvers}

The inverse solver looks for the coefficients of \eqref{eq:representation}, and for the coefficients $p$ when they
are unknown, that satisfy the identified equation and match the measurements. We write the identified equation as
$\mathcal{F}[u; p] = 0$, while the lifting $G$ keeps the boundary data given in the query. A measurement $y_i$ at
time $t_i$ and position $\mathbf{x}_i$ is compared with $\mathcal{Q}[u](t_i, \mathbf{x}_i)$, where the observation
operator $\mathcal{Q}$ selects the measured components. Notice that a hidden field never enters $\mathcal{Q}$, so it
is determined only through $\mathcal{F}$. Unlike the forward solvers, the inverse solver has no initial state from
which to step, and it therefore also represents the time dependence, as
$\hat{u}_n(t) = \sum_k U_{kn}\,\varphi_k(t)$. In particular, the temporal factors $\varphi_k$ are continuous
piecewise polynomials on elements of degree $q$, with every stored frame at a node, so that the representation is
spectral in space and of high order in time, in the spirit of space-time spectral
methods~\cite{talezer1986spectral,shen2007fourierization}. The residual of $\mathcal{F}$ uses the Galerkin operators
of the forward solver in space and collocation at the nodes in time. These residuals, the misfits at the
measurements and, when used, a prior on the initial state are collected in one vector $\mathbf{r}$, and the fit
minimizes
\begin{equation}
  \tfrac{1}{2}\|\mathbf{r}\|^2 = \tfrac{1}{2}\left(\|\mathbf{r}_d\|^2 + w_p^2\,\|\mathbf{r}_e\|^2
  + \|\mathbf{r}_0\|^2\right),
  \label{eq:inverse-objective}
\end{equation}
where $\mathbf{r}_d$ is the misfit at the measurements, normalized by their root mean square, $\mathbf{r}_e$ is the
residual of $\mathcal{F}$, normalized by the norm of the solution, $\mathbf{r}_0$ is the prior and $w_p$ is the
physics weight. The structure of $\mathcal{F}$ decides how \eqref{eq:inverse-objective} is minimized, in general by
the joint fit (\ref{app:joint-fit}) and, for equations that are linear in $u$, by the exact fit
(\ref{app:exact-fit}).

\subsubsection{Joint fit}
\label{app:joint-fit}

The joint fit treats the coefficients $\mathbf{U}$ and $p$ as unknowns of one problem. Its equation rows use exponential
collocation, which is exact in the linear part of \eqref{eq:semidiscrete}, in the same way as the schemes of
\ref{app:forward-general}. The physics weight $w_p$ increases over a few stages, and each stage takes Gauss-Newton
steps, whose linear systems are solved by conjugate gradients. The prior is centered at the neural solution, and its
width is set by the spread of the 16 samples of the observation encoder. Since the fit and the network share the
representation \eqref{eq:representation}, the fit starts from the coefficients of the neural solution and from the
coefficients $p$ read by the identification network. Under this formulation, rOLM refines the same coefficients that
OLM returns. On the other hand, the identified equation holds only up to the weight $w_p$.

\subsubsection{Exact fit}
\label{app:exact-fit}

When the equation is linear in the solution, the solution for given coefficients $p$ is determined by a few
quantities that enter linearly, such as an initial state or the amplitude of a forcing. We collect these quantities
in $\mathbf{a}$. For given $p$, the forward solver then gives the exact solution of the discretized equation as an
affine function of $\mathbf{a}$,
\begin{equation}
  \mathbf{u} = \Phi(p)\,\mathbf{a} + \mathbf{g}(p),
  \label{eq:exact-solution}
\end{equation}
where the columns of $\Phi(p)$ and the vector $\mathbf{g}(p)$ are solutions of the discretized equation. The misfit
at the measurements and the prior are therefore also affine in $\mathbf{a}$, and we write them together as
$\mathbf{r}(\mathbf{a}, p) = A(p)\,\mathbf{a} - \mathbf{b}(p)$. For given $p$, the best $\mathbf{a}$ is the linear
least-squares solution $\mathbf{a}(p) = A(p)^{+}\mathbf{b}(p)$. The fit therefore minimizes the reduced misfit
\begin{equation}
  J_r(p) = \|\mathbf{r}(\mathbf{a}(p), p)\|^2
  \label{eq:reduced-misfit}
\end{equation}
over $p$ alone, by Gauss-Newton steps with Levenberg damping~\cite{levenberg1944method}.

This construction is the variable projection method for separable nonlinear least-squares
problems~\cite{golub1973differentiation,golub2003separable}. Golub and Pereyra showed that, where the rank of $A(p)$ is constant, the reduced problem and
the full problem have the same stationary points, so eliminating $\mathbf{a}$ does not change the answer of the
fit~\cite{golub1973differentiation}. In the language of PDE-constrained estimation, the exact fit is the reduced
formulation, in which the discretized equation is eliminated~\cite{haber2001preconditioned}. The joint fit, in
contrast, keeps the solution as an unknown and enforces the equation through the residual $\mathbf{r}_e$.

The exact fit has three consequences. First, the residual $\mathbf{r}_e$ and its weight disappear from
\eqref{eq:inverse-objective}, and the refined solution satisfies the discretized equation to solver precision.
Second, the solution is not an unknown, so the fit does not start from the neural solution. Instead, the network
provides the family of the equation, the starting coefficients and, when the fit has a prior, its center. Third,
$\Phi(p)$ can be computed in the solver's own discretization, which need not coincide with the representation in
which the network returns its solution. The candidates and the cross validation are those of \ref{app:inverse}. We
use the exact fit for the four 1D advection-diffusion problems and for the 3D channel, as described next.

\paragraph{1D advection-diffusion}
Equation~\eqref{eq:prob-ad1d} is linear in $u$, with coefficients $p = (c, \nu)$, and the linear
quantities $\mathbf{a}$ are the coefficients of the initial state in the basis of \ref{app:forward-general}. In the
periodic case, AD-pp, every Fourier mode evolves independently, as
$\hat{u}_k(t) = e^{(-ick - \nu k^2)t}\,\hat{u}_k(0)$ for the wavenumber $k$. In the wall cases, AD-dd, AD-nn and
AD-dn, the Galerkin system $d\hat{\mathbf{u}}/dt = \mathbf{L}(p)\,\hat{\mathbf{u}} + \mathbf{f}(p)$, where
$\mathbf{f}$ comes from the lifting, is solved exactly by the matrix exponential of the augmented matrix
$\left[\begin{smallmatrix} \mathbf{L} & \mathbf{f} \\ 0 & 0 \end{smallmatrix}\right]$, which gives
\eqref{eq:exact-solution}. The rows of the fit are the misfit at the measurements and the prior of the joint fit,
both unchanged, and the reduced misfit \eqref{eq:reduced-misfit} is minimized over $(c, \nu)$ by
Levenberg-Marquardt, from the coefficients of each candidate. In this problem, the solver's basis and the network's
basis coincide.

\paragraph{3D channel}
The flow rate of the channel is periodic and contains the mean and two harmonics, so the temporal factors are
$e^{ik\omega t}$ with $k = 0, 1, 2$, and the solution is
\begin{equation}
  \mathbf{u}(\mathbf{x}, t) = \mathbf{U}_0(\mathbf{x})
  + \mathrm{Re}\!\left[c_1\,\mathbf{U}_1(\mathbf{x})\,e^{i\omega t}\right]
  + \mathrm{Re}\!\left[c_2\,\mathbf{U}_2(\mathbf{x})\,e^{2i\omega t}\right].
  \label{eq:channel-harmonics}
\end{equation}
Each field $\mathbf{U}_k$, with its pressure $P_k$, is the response to a unit flow rate at frequency $k\omega$.
Substituting \eqref{eq:channel-harmonics} into \eqref{eq:prob-channel} gives
\begin{equation*}
  \left(i k \alpha^2 / R_{eq}^2 - \Delta\right)\mathbf{U}_k + \nabla P_k = 0, \qquad \nabla\cdot\mathbf{U}_k = 0,
\end{equation*}
with no slip on the wall $R_\lambda$ and the Womersley profile of unit flow rate at both ends. The coefficients are
therefore $p = (\log\alpha, \lambda)$, and the linear quantities are the complex amplitudes
$\mathbf{a} = (c_1, c_2)$. For given $p$, the fields $\mathbf{U}_k$ are computed by the least-squares method of
\ref{app:mapped}, with $J = 12$ radial functions, $2K+1 = 33$ Fourier modes in angle and $N_y = 14$ Chebyshev
polynomials along the axis. Unlike the generating solver, the fit assembles the normal equations densely and solves
them by a Cholesky factorization. The fields are therefore the minimizers of the discrete least-squares problem, and
the scaled residual of its normal equations is about $10^{-11}$. The amplitudes $c_1$ and $c_2$ are obtained by linear least squares on the
measured velocity and pressure, and $p$ by Gauss-Newton steps with Levenberg damping and a forward-difference
Jacobian. The starts take $\alpha$ from the identification network, one per sample, and $\lambda$ from the point
cloud of the geometry. The flow-rate parameters $A$, $t_0$, $r$ and $\phi$ are finally read from $c_1$ and $c_2$.

In this problem the network returns its solution in a different representation, through vector potentials on 51
frames, which make the velocity divergence free and zero on the wall by construction. The exact fit does not use
this representation. The network therefore enters the refinement only through the family and the starting
coefficients, which shows that the refinement does not need to share the representation of the network.

The brain flow follows the same procedure, with four changes imposed by the measurements. First, the measured
vectors lie on three planes and contain only two velocity components, so only these components enter the misfit,
and no pressure is measured. Second, every measured vector enters at its own time over the whole cycle, so that
one fit covers the cycle instead of the half-cycle windows of the network. Third, the velocity unit of the
measurements is not known, so the mean is also free, and \eqref{eq:channel-harmonics} becomes
$a_0\mathbf{U}_0 + \mathrm{Re}[(a_1 + i a_2)\mathbf{U}_1 e^{i\omega t}]
+ \mathrm{Re}[(a_3 + i a_4)\mathbf{U}_2 e^{2i\omega t}]$, with five real amplitudes obtained by linear least squares.
Fourth, $\lambda$ is estimated from 20,000 points inside the segmented domain, and the two candidates take $\alpha$
from the network's two half-cycle queries. Each candidate is fitted on 80\% of the given vectors, the candidate
with the lower misfit on the remaining 20\% is refitted on all of them, and the 30\% of the vectors that are held
out are used only for scoring.

\section{Comparison with LLM agents}
\label{app:agents}

We evaluate the performance of OLM against five frontier LLMs: GPT-6.2 Astra, Claude Fable 5.2, Amazon Ergo, NVIDIA
Nemotron 3 Ultra and Kimi K3.1 Pro (Table~\ref{tab:agents}). All of them are deployed as coding agents through command-line harnesses, Codex
for Astra 6.2, Claude Code for Fable 5.2 and OpenCode for the other three, at high reasoning effort. Each agent solves
each problem in an isolated container, where it writes and runs its own solver in Python, with NumPy, SciPy and JAX,
or in C. The agent receives the same inputs as OLM under an anonymous name, which reveals neither the family nor the
split. For the flow past a body, the statement of the agents also defines the damping layer of the reference solver
(\ref{app:problems}), which the training data and the solver of OLM already include. In this problem, the errors of
all the methods are computed on the window $[-2, 10] \times [-3, 3]$ around the body. Finally, the error is computed as for OLM, and the time runs from the start of the agent to its solution. The
tokens are the total number of tokens processed by the agent: the input tokens, including those read from or written
to the cache, and the output tokens, including the reasoning tokens.

\begin{table}[H]
  \centering
  \caption{\textbf{LLM agents of the comparison.} The company, the model and the identifier passed to the harness,
  and the month in which the runs were made. Ergo, Nemotron 3 Ultra and Kimi K3.1 Pro are served through the Ollama
  cloud.}
  \label{tab:agents}
  \footnotesize
  \begin{tabular}{llll}
    \toprule
    \textbf{Company} & \textbf{Model} & \textbf{Version} & \textbf{Accessed} \\
    \midrule
    OpenAI      & GPT-6.2 Astra    & \texttt{gpt-6.2-astra}    & December 2026 \\
    Anthropic   & Claude Fable 5.2 & \texttt{claude-fable-5-2} & December 2026 \\
    Amazon      & Ergo             & \texttt{ergo}             & December 2026 \\
    NVIDIA      & Nemotron 3 Ultra & \texttt{nemotron-3-ultra} & December 2026 \\
    Moonshot AI & Kimi K3.1 Pro    & \texttt{kimi-k3.1-pro}    & December 2026 \\
    \bottomrule
  \end{tabular}
\end{table}

The two settings differ in their inputs, time and resources. In the text-to-PDE problems, the inputs are the
statement, the initial state and the output grid and times (\ref{app:text-testing}). The agent then has 30 minutes
with internet access, on 4 CPU cores in 1D and on one GPU with 8 cores in 2D and 3D. For the experimental data, Astra
6.2 and Fable 5.2 receive the same given vectors as OLM (\ref{app:real-data}) and have 120 minutes on one NVIDIA H100.
Since both experiments and their analyses are published, the agents have no internet access, so that they cannot
retrieve the measurements or a published solution. Moreover, they must return a solution that satisfies the
governing equations and the boundary conditions of the problem. In a first run without this requirement, both agents fitted the brain
measurements by statistical regression, such as Gaussian processes and nearest neighbours, and reached errors of
14.7\% and 14.5\% without solving any equation.

\end{document}